\documentclass{article}

\usepackage{iclr2027_conference,times}
\iclrfinalcopy

\usepackage[american]{babel}

\usepackage{mathtools} 
\usepackage{booktabs} 
\usepackage{tikz} 
\usepackage{amsmath}
\usepackage[colorinlistoftodos]{todonotes}
\usepackage{amssymb}
\usepackage{xifthen}
\usepackage{subcaption}
\usepackage{graphicx}
\graphicspath{{figures/}}
\usepackage{wrapfig}
\usepackage{needspace}
\usepackage{textcomp}
\usepackage{yhmath}
\usepackage[ruled,vlined]{algorithm2e}
\DontPrintSemicolon
\SetKwComment{Comment}{$\triangleright$\ }{}
\SetCommentSty{textnormal}
\usepackage{bm}
\usepackage{cancel}
\usepackage{xcolor}
\usepackage{pifont}
\usepackage{textcase}
\usepackage{siunitx}
\usepackage{array}
\usepackage{multirow}
\usepackage{gensymb}
\usepackage{tabularx}
\usepackage{extarrows}
\usepackage{colortbl}
\usepackage{tcolorbox}
\usepackage{pgfplots}
\usepackage{pgfplotstable}
\usepackage{adjustbox}
\usepackage{doi}

\usepackage[colorinlistoftodos]{todonotes}
\usepackage[utf8]{inputenc} 
\usepackage[T1]{fontenc}    
\usepackage{csquotes}
\usepackage{hyperref}       
\usepackage{url}            
\usepackage{amsfonts}       
\usepackage{amsthm}         
\newtheorem{definition}{Definition}[section]
\newtheorem{proposition}[definition]{Proposition}

\newtheorem{corollary}[definition]{Corollary}

\newtheorem{assumption}{Assumption}[section]
\usepackage{nicefrac}       
\usepackage{microtype}      
\usepackage{authblk}

\pgfplotsset{compat=newest}
\usetikzlibrary{fadings}
\usetikzlibrary{bayesnet}
\usetikzlibrary{patterns}
\usetikzlibrary{shadows.blur}
\usetikzlibrary{calc}
\usetikzlibrary{shapes, 3d, backgrounds, fit, arrows.meta, positioning, shapes.geometric}
\usepackage{ifthen}
\IfFileExists{style/custom_macros.sty}{
	\usepackage{style/custom_macros}
}{
	\usepackage{../../style/custom_macros}
}

\allowdisplaybreaks

\title{$\mathrm{BOING}$: Optimizing Bayesian Optimization with Information Geometry}

\author{%
  Saksham Kiroriwal$^{1}$, Julius Pfrommer$^{1}$, and J\"{u}rgen Beyerer$^{1,2}$ \\
  $^{1}$Cognitive Industrial Systems, Fraunhofer IOSB, Karlsruhe, Germany \\
  $^{2}$Karlsruhe Institute of Technology (KIT), Karlsruhe, Germany \\
  \texttt{\{saksham.kiroriwal, julius.pfrommer, juergen.beyerer\}@iosb.fraunhofer.de}
}

\begin{document}
\maketitle
\lhead{}
\fancyfoot[L]{Preprint}
\begin{abstract}
As the dimensionality of Bayesian Optimization (BO) increases, maximizing the Acquisition Function (AF) becomes the dominant computational bottleneck, even outweighing the cost of updating the model with new evidence.
Previous methods rely on iterative numerical optimization, such as gradient-based ADAM, L-BFGS, or trust-region optimization.
We introduce BOING, a single-step AF optimizer that exploits the information geometry of the statistical manifold on which the AF is defined.
It performs optimization on the manifold (2-dimensional for Gaussian Processes) instead of the high-dimensional input space.
BOING achieves competitive or superior BO performance on a wide range of benchmark examples and acquisition functions. We report better AF optimization and multifold computation speedups compared to L-BFGS for high-dimensional BO while using similar GPU memory as other iterative methods like L-BFGS or Adam.
\end{abstract}

\begingroup
\setlength{\intextsep}{10pt plus 2pt minus 2pt}
\setlength{\textfloatsep}{10pt plus 2pt minus 2pt}
\setlength{\floatsep}{10pt plus 2pt minus 2pt}
\captionsetup[figure]{skip=6pt}
\section{Introduction}\label{sec:introduction}

Bayesian Optimization (BO) is a popular framework for optimizing black-box functions with expensive evaluations~\citep{frazier2018tutorial, mockus1998application}. It has proven to be effective in hyperparameter tuning~\citep{wu2019hyperparameter} and robotics policy search~\citep{jaquier2020bayesian}. As explained in Section~\ref{sec:preliminaries}, at each iteration $\boiteration$, BO alternates between fitting a surrogate $\surrogatemodel_{\boiteration}$ to the observed data $\observeddata_{\boiteration}$ and optimizing an Acquisition Function (AF) $\acqf(\cdot)$ to select the next input candidate $\cusvector{\inpvars}_{\boiteration+1}$.

\begin{figure}[h]
    \centering
    \begin{adjustbox}{max width=0.8\linewidth,max height=0.3\textheight,center}
        \includegraphics{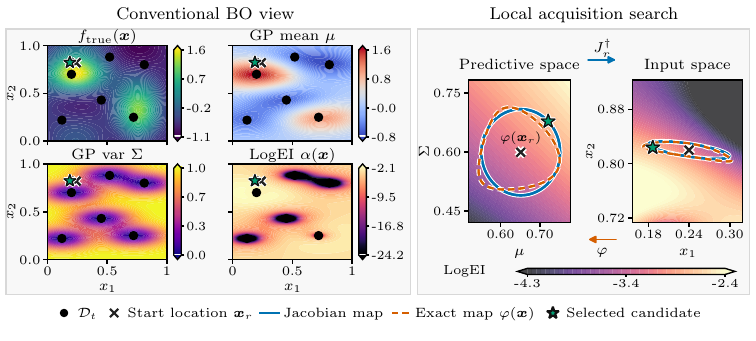}
    \end{adjustbox}
    \caption{Left: objective, Gaussian process (GP) moments and LogEI. Right: LogEI around the input location $\cusvector{\inpvars}_{\numstartinglocations}$ marked with a cross. Blue shows the Fisher ellipse at predictive parameter $\manifoldmap(\cusvector{\inpvars}_{\numstartinglocations})$ and its map $\jacobianmap_{\numstartinglocations}^{\dagger}$ back into input space, where $\jacobianmap_{\numstartinglocations}$ is the local posterior Jacobian at $\cusvector{\inpvars}_{\numstartinglocations}$ and $\dagger$ denotes its pseudoinverse. Orange shows the true posterior map $\manifoldmap$.}
    \label{fig:induced_geometry_2d}
    
\end{figure}

High-dimensional BO (HDBO) can be challenging and proposed solutions include dimensionally scaled lengthscale priors~\citep{hvarfner2024vanilla, xu2024standard}, Random Axis Aligned Subspace Perturbations (RAASP)~\citep{ papenmeier2025understanding} and conformal mappings~\citep{doumont2025we}.~\citet{fitr2026} view HDBO through the lens of information geometry and propose FITR for HDBO, that builds on TuRBO~\citep{eriksson2019scalable}. Conventionally, the AF optimization inside the trust region is done using iterative methods like L-BFGS or Adam~\citep{wilson2018maximizing}. As we report in this work, for high-dimensional problems, AF optimization using L-BFGS or Adam can be computationally expensive and is often a bottleneck in HDBO.

\citet{fitr2026} and~\citet{death2021greed} discuss that many AFs depend on the predictive parameters and not on the input space $\inpvarsset$ directly. The surrogate $\surrogatemodel_{\boiteration}$ maps inputs to the manifold $\manifold$ of predictive distributions. Building on this perspective, we propose $\mathrm{BOING}$ in Section~\ref{sec:local_fisher_constraint_optimization} as a trust-region method that optimizes the AF locally in predictive manifold space and maps the selected step back to input space using the pseudoinverse of the posterior Jacobian. We use the Fisher information matrix as the default constraint and compare it with an input-space Euclidean constraint in Section~\ref{sec:experiments}.

In this work, our main contributions are as follows:
\begin{itemize}
    \item We formulate Trust-Region (TR) BO in input space as a trust-region BO in the predictive manifold (Section~\ref{sec:local_fisher_constraint_optimization}). For scalar Gaussian predictions and a given trust region, we show that AF optimization in the trust region on the manifold reduces to a search over a 1-D simplex. Since the search is over a 1-D simplex, it can be parallelized on a GPU. This speedup allows us to explore a large number of trust regions.
    \item As shown in Section~\ref{sec:experiments}, $\mathrm{BOING}$ is an iteration-free method that results in \emph{multifold} acquisition-optimization speedup while maintaining competitive or superior BO performance over the conventional methods in input space $\inpvarsset$ like L-BFGS or Adam. $\mathrm{BOING}$ is particularly useful for high-dimensional problems where AF optimization is a bottleneck.
    \item We show ablations that explain the performance gains of $\mathrm{BOING}$ and the effect of different trust region constraints on the performance of $\mathrm{BOING}$. Optimizing AF in predictive manifold space is a generic framework that can be applied to any differentiable surrogate and acquisition function to improve the computational efficiency of BO.
\end{itemize}

\section{Related Work}\label{sec:related_work}
\paragraph{High-dimensional BO and local search.}
\citet{hvarfner2024vanilla,xu2024standard,papenmeier2025understanding} independently reported that dimensionally scaled priors for lengthscale initialization can improve high-dimensional GP modeling and acquisition search. RAASP and related coordinate perturbations provide starting locations around observed inputs~\citep{regis2013combining,rashidi2024cylindrical,papenmeier2025understanding} to help avoid vanishing gradients. \citet{eriksson2019scalable} introduced TuRBO, a trust-region-based BO, which restricts acquisition optimization search to a smaller subset of the full search space $\inpvarsset$.
\paragraph{Local methods and AF optimization.}
Triangulation and Voronoi methods construct AF-ranked candidates from the observed input design~\citep{gramacy2022triangulation,wycoff2024voronoi}. GiBO, probability-of-descent BO and BayeSQP guide evaluations using uncertain objective derivatives~\citep{muller2021local,nguyen2022local,brunzema2026bayesqp}. BOING instead searches the chosen AF locally in predictive space.
\paragraph{Using geometry of the input domain.}
\citet{jaquier2020bayesian,jaquier2020high} study BO on manifolds and lower-dimensional nested manifolds. \citet{jaquier2022geometry} construct Riemannian Mat\'{e}rn kernels for domains such as spheres or rotation groups. \citet{pavesi2026information} use information geometry to construct Mat\'{e}rn kernels and acquisition optimizers over the probability simplex.
\paragraph{Acquisition search through predictive moments.}
\citet{death2021greed} analyzed the dependence of AF on the predictive parameters and showed that EI and UCB select from the mean--uncertainty Pareto front, whereas PI does not. \citet{carciaghi2025biobjective} use posterior mean and variance gradients
for Batch-BO. \citet{yu2025gitbo} also proposes using the mean gradient to create a subspace for Thompson sampling. \citet{whiteheadSphericalFrontier} shows that EI and LogEI optimization for the spherical linear GP of~\citet{doumont2025we} reduces to a one-dimensional search over the mean--variance Pareto front on the unconstrained sphere.
\paragraph{Posterior maps and pullback geometry.}
Pulling a metric through a probabilistic model is well established, and~\citet{tosi2014metrics} study expected metrics for Gaussian-process latent variable models. \citet{arvanitidis2021pulling} pull the Fisher--Rao metric of decoder distributions back to a latent space. \citet{rozo2025riemann} study the pullback metric induced by wrapped Gaussian-process latent variable models for manifold-valued data. \citet{amari2016information} develops the Fisher geometry of statistical models, and~\citet{martens2020new} relates natural-gradient to local Kullback--Leibler (KL)-constrained optimization.
\paragraph {Geometry-informed trust regions.}
\citep{kim2022fisher} uses a Fisher ellipsoid and a first-order approximation of the objective function for parameter perturbations. The authors report improved generalization and robustness in neural network training at a computational cost comparable to SAM. The radius remains a hyperparameter. \citet{fitr2026} introduce FITR, which replaces lengthscale-based trust-region weights in TuRBO with Fisher Information Matrix (FIM)-based sensitivities that are location-dependent.

\section{Preliminaries}
\label{sec:preliminaries}
\paragraph{Surrogate Models}
We maximize $\processfunction_{\mathrm{true}}$ on $\inpvarsset\subseteq\mathbb{R}^{\dims{\inpvars}}$ using the observed data $\observeddata_{\boiteration}=\{(\cusvector{\inpvars}_{\numobservation},\obsouts_{\numobservation})\}_{\numobservation=1}^{\Numobservation_{\boiteration}}$, where $\Numobservation_{\boiteration}=|\observeddata_{\boiteration}|$ is the current number of observations.
At each iteration $\boiteration$, the surrogate model $\surrogatemodel_{\boiteration}$ induces a \emph{posterior map} $\manifoldmap_{\boiteration}:\inpvarsset\to\manifold$ where $\manifoldmap_{\boiteration}(\cusvector{\inpvars})
    =\cusvector[bm]{\manifoldparameters}_{\boiteration,\cusvector{\inpvars}}$.
These are the parameters of the latent predictive distribution, whose density is $\probability(\obsouts; \cusvector[bm]{\manifoldparameters}_{\boiteration, \cusvector{\inpvars}})$.
As shown in the manifold view in Figure~\ref{fig:induced_geometry_2d}, the surrogate model can also be interpreted as a smooth map from inputs to a family of probability distributions. Each input $\cusvector{\inpvars} \in \inpvarsset$ is mapped to a point $\cusvector[bm]{\manifoldparameters}_{\boiteration, \cusvector{\inpvars}}$ on the statistical manifold $\manifold$, the chosen family of predictive distributions~\cite{amari2016information}. 
This map is at least $C^1$ differentiable, a mild condition satisfied by Gaussian process (GP) models with a continuously differentiable mean and kernel. For a scalar output $\obsouts\in\mathbb{R}$ at an input location $\cusvector{\inpvars}\in\inpvarsset$, $\surrogatemodel_{\boiteration}$ models $\cusvector[bm]{\manifoldparameters}_{\boiteration, \cusvector{\inpvars}}=(\distmean_{\boiteration, \cusvector{\inpvars}}, \distcov_{\boiteration, \cusvector{\inpvars}})$ and gives $\probability(\processfunction(\cusvector{\inpvars})\vert\observeddata_{\boiteration})=\mathcal{N}(\distmean_{\boiteration, \cusvector{\inpvars}}, \distcov_{\boiteration, \cusvector{\inpvars}})$ with $\manifold=\mathbb{R}\times\mathbb{R}_{+}$~\cite{rasmussen2003gaussian}. $\distmean$ is the latent predictive mean, $\distcov$ is its variance, and $\sqrt{\distcov}$ is its standard deviation throughout the paper.

\paragraph{Acquisition Function (AF)}
An AF $\acqf$ is expected utility at a location $\cusvector{\inpvars} \in \inpvarsset$ and is defined as $\acqf(\cusvector{\inpvars};\cusvector[bm]{\acqfparams}) = \mathbb{E}_{\obsouts}\!\left[\acqfutility\!\left(\obsouts;\cusvector[bm]{\manifoldparameters}_{\boiteration, \cusvector{\inpvars}},\cusvector[bm]{\acqfparams}\right)\right]$,
where $\acqfutility$ is the utility function, $\cusvector[bm]{\acqfparams}$ are respective utility parameters~\cite{frazier2018tutorial}. For AFs that depend on the latent predictive distribution parameterized by $\cusvector[bm]{\manifoldparameters}_{\boiteration, \cusvector{\inpvars}}$, we assume that $\acqf$ depends on $\cusvector{\inpvars}$ only through $\cusvector[bm]{\manifoldparameters}_{\boiteration, \cusvector{\inpvars}}$ as $\acqf(\cusvector{\inpvars};\cusvector[bm]{\acqfparams})=\acqfdistfunctional(\manifoldmap_{\boiteration}(\cusvector{\inpvars});\cusvector[bm]{\acqfparams})$, with $\cusvector[bm]{\acqfparams}$ fixed during inner optimization.\citet{wilson2017reparameterization, wilson2018maximizing} show the reparameterized form of AF where $\acqfdistfunctional(\cusvector[bm]{\manifoldparameters};\cusvector[bm]{\acqfparams}):=\mathbb{E}_{\MCbasesamples}[\acqfutility_{\MCbasesamples}(\cusvector[bm]{\manifoldparameters},\MCbasesamples;\cusvector[bm]{\acqfparams})]$, where $\MCbasesamples\sim\mathcal{N}(0,1)$ and $\acqfutility_{\MCbasesamples}$ is reparmeterized utility. Finite Monte Carlo estimates use fixed base samples during inner optimization; acquisitions requiring joint predictions use the corresponding joint predictive state.
Appendix~\ref{apx:acqf_table} summarizes common AFs and Algorithm~\ref{alg:generic_bo} discusses the generic BO loop where
L-BFGS or Adam are conventional AF optimization method and $\cusvector{\inpvars}_{\boiteration+1} = \arg\max_{\cusvector{\inpvars}\in\inpvarsset}\acqfdistfunctional(\manifoldmap_{\boiteration}(\cusvector{\inpvars}))$.

\paragraph{Fisher Information Matrix (FIM) and Pullback Tensor}
For a parametric distribution family $\probability(\obsouts; \cusvector[bm]{\manifoldparameters})$ with $\cusvector[bm]{\manifoldparameters} \in \manifold$, the FIM $\fishermetric(\cusvector[bm]{\manifoldparameters}) \in \mathbb{R}^{\dims{\manifoldparameters}\times\dims{\manifoldparameters}}$ is the expected outer product of $\nabla_{\cusvector[bm]{\manifoldparameters}} \log \probability(\obsouts; \cusvector[bm]{\manifoldparameters})$ and quantifies the sensitivity of the predictive distribution $\probability(\obsouts; \cusvector[bm]{\manifoldparameters})$ to changes in $\cusvector[bm]{\manifoldparameters}$~\citep{amari2000methods,amari2016information}.
It is defined as $
    \left[\fishermetric(\cusvector[bm]{\manifoldparameters})\right]_{ij} =
    \mathbb{E}_{\probability(\obsouts;\,\cusvector[bm]{\manifoldparameters})}\!\left[
        \frac{\partial \log \probability(\obsouts;\cusvector[bm]{\manifoldparameters})}{\partial \manifoldparameters_i}\,
        \frac{\partial \log \probability(\obsouts;\cusvector[bm]{\manifoldparameters})}{\partial \manifoldparameters_j} \right]$.
The Jacobian at $\cusvector{\inpvars}$ is $\cusvector{\jacobianmap}(\cusvector{\inpvars}) = \partial\cusvector[bm]{\manifoldparameters}_{\cusvector{\inpvars}}/\partial\cusvector{\inpvars} \in \mathbb{R}^{\dims{\manifoldparameters}\times\dims{\inpvars}}$ and the pullback Fisher tensor induced on the input space $\inpvarsset$ by the predictive distribution manifold $\manifold$ through the posterior map $\manifoldmap$ is
\begin{equation}
    \label{eq:pullback_tensor}
    \cusvector{\pullbackFIM}(\cusvector{\inpvars}) = \jacobianmap(\cusvector{\inpvars})^\top\,
    \fishermetric\!\bigl(\manifoldmap(\cusvector{\inpvars})\bigr)\,
    \jacobianmap(\cusvector{\inpvars})
    \;\in\; \mathbb{R}^{\dims{\inpvars}\times\dims{\inpvars}},
\end{equation}

\section{BOING: Trust-region BO in Manifold Space}
\label{sec:local_fisher_constraint_optimization}

We discuss the inner optimization of AF at BO iteration $\boiteration$ and restrict the discussion to a scalar-prediction Gaussian process surrogate. For ease of notation, we drop the index $\boiteration$. Popular TR methods like TuRBO~\citep{eriksson2019scalable} and FITR~\citep{fitr2026} propose trust region BO with $\Numstartinglocations$ TRs where each $\numstartinglocations\in\{1,\dots,\Numstartinglocations\}$ TR is centered at $\cusvector{\inpvars}_{\numstartinglocations}$. The acquisition function is optimized in this TR in the input space. Due to the non-convexity of the AF over the input space, typical AF maximization uses heuristic multistart optimization, where every starting point is iterated until it converges to a local maximum. Trust-region based BO, such as TuRBO~\citep{eriksson2019scalable} and FITR~\citep{fitr2026} optimizes the AF as
\begin{equation}
\underset{\cusvector{\inpvars}_{\numstartinglocations}+\cusvector[bm]{\inputdisplacement}\in\inpvarsset}{\operatorname{maximize}}
\quad\acqf(\cusvector{\inpvars}_{\numstartinglocations}+\cusvector[bm]{\inputdisplacement}),
\qquad
\cusvector[bm]{\inputdisplacement}^{\top}\TRinputmetric_{\numstartinglocations}\cusvector[bm]{\inputdisplacement}\leq\TRlength^2.
\label{eq:input_trust_region_problem}
\end{equation}

TuRBO uses lengthscale scaled identity matrix $\TRinputmetric_{\numstartinglocations}=\cusmatrix{I}_{\dims{\inpvars}}$ with $||\cdot||^{\inf}$ norm. This is called the input Euclidean constraint as $\cusvector[bm]{\inputdisplacement}^{\top}\TRinputmetric_{\numstartinglocations}\cusvector[bm]{\inputdisplacement}=\|\cusvector[bm]{\inputdisplacement}\|_2^2$. Note that the trust region of TuRBO is location invariant and directionally invariant. To account for the local information geometry, FITR uses the Fisher constraint with $\TRinputmetric_{\numstartinglocations}=\cusvector{\pullbackFIM}(\cusvector{\inpvars}_{\numstartinglocations})=\cusvector{\pullbackFIM}_{\numstartinglocations}$.


\subsection{Local Optimization in Predictive Space}
Now we introduce a shift in perspective: As the AF is defined on the statistical manifold, we maximize $\acqf$ directly on the low-dimensional $\manifold$. The optimal step $\cusvector[bm]{\manifoldparameterupdate}_{\numstartinglocations}^{\star}$ at TR center $\cusvector[bm]{\manifoldparameters}_{\numstartinglocations}=\manifoldmap(\cusvector{\inpvars}_{\numstartinglocations})$ in the manifold is now defined in parameter space and mapped back into the input space $\inpvarsset$ using the pseudoinverse of the Jacobian $\jacobianmap_{\numstartinglocations}$ at the trust region center $\cusvector{\inpvars}_{\numstartinglocations}$. The first-order approximation gives
\begin{equation}
\acqf(\cusvector{\inpvars}_{\numstartinglocations}+\cusvector[bm]{\inputdisplacement})
\approx
\acqfdistfunctional(\cusvector[bm]{\manifoldparameters}_{\numstartinglocations}
+\jacobianmap_{\numstartinglocations}\cusvector[bm]{\inputdisplacement}).
\label{eq:local_acquisition_model}
\end{equation}
For the local predictive change $\cusvector[bm]{\manifoldparameterupdate}=\jacobianmap_{\numstartinglocations}\cusvector[bm]{\inputdisplacement}$, $\mathrm{BOING}$ uses the minimum-norm input step $\cusvector[bm]{\inputdisplacement}=\jacobianmap_{\numstartinglocations}^{\dagger}\cusvector[bm]{\manifoldparameterupdate}\in\operatorname{range}(\jacobianmap_{\numstartinglocations}^{\top})$.
The quadratic constraint in~\eqref{eq:input_trust_region_problem} in the input space $\inpvarsset$ can expressed on the tangent space approximation of the manifold $\manifold$ as follows:
\begin{equation}
\cusvector[bm]{\inputdisplacement}^{\top}\TRinputmetric_{\numstartinglocations}\cusvector[bm]{\inputdisplacement}
\approx
\cusvector[bm]{\manifoldparameterupdate}^{\top}\TRpredictivemetric_{\numstartinglocations}\cusvector[bm]{\manifoldparameterupdate}\leq\TRlength^2,
\qquad\text{where}\qquad
\TRpredictivemetric_{\numstartinglocations}
:=(\jacobianmap_{\numstartinglocations}^{\dagger})^{\top}
\TRinputmetric_{\numstartinglocations}\jacobianmap_{\numstartinglocations}^{\dagger}.
\label{eq:constraint_coordinate_translation}
\end{equation}
Using the local posterior approximation in~\eqref{eq:local_acquisition_model} and the constraint in~\eqref{eq:constraint_coordinate_translation} $\mathrm{BOING}$ is defined as:
\begin{tcolorbox}[
        colback=black!3,
        colframe=black!35,
        boxrule=0.5pt,
        arc=1mm,
        left=1.2mm,
        right=1.2mm,
        top=1mm,
        bottom=1mm,
        title={\textbf{BOING: Trust-region BO in the manifold space at BO iteration $\boiteration$}},
        fonttitle=\small]
    \textbf{1. Optimize on the predictive manifold.} For a scalar $\TRlength>0$, each local constrained optimization $\numstartinglocations\in\{1,\ldots,\Numstartinglocations\}$ is defined as
    \begin{equation}
        \label{eq:local_fisher_acquisition_problem}
        \begin{aligned}
            \cusvector[bm]{\manifoldparameterupdate}_{\numstartinglocations}^{\star}(\TRlength)
             & \in
            \operatorname*{arg\,max}_{(\cusvector[bm]{\manifoldparameters}_{\numstartinglocations}+\cusvector[bm]{\manifoldparameterupdate})\in\manifold}
            \acqfdistfunctional(\cusvector[bm]{\manifoldparameters}_{\numstartinglocations}+\cusvector[bm]{\manifoldparameterupdate}), \\
            \text{subject to}\quad
             & \cusvector[bm]{\manifoldparameterupdate}^{\top}
            \TRpredictivemetric_{\numstartinglocations}
            \cusvector[bm]{\manifoldparameterupdate}\leq\TRlength^2,
            \qquad
            \cusvector[bm]{\manifoldparameterupdate}
            \in\operatorname{range}(\jacobianmap_{\numstartinglocations}).
        \end{aligned}
    \end{equation}
    The update
    is defined as $\cusvector[bm]{\manifoldparameters}:=\cusvector[bm]{\manifoldparameters}_{\numstartinglocations}+\cusvector[bm]{\manifoldparameterupdate}$, and at optima
    $\cusvector[bm]{\manifoldparameters}_{\numstartinglocations}^{\star}(\TRlength):=\cusvector[bm]{\manifoldparameters}_{\numstartinglocations}+\cusvector[bm]{\manifoldparameterupdate}_{\numstartinglocations}^{\star}(\TRlength)$.\\

    \textbf{2. Map back to input space.} The updated optimal predictive parameter $\cusvector[bm]{\manifoldparameters}_{\numstartinglocations}^{\star}(\TRlength)$ gives a first-order input displacement as
    \begin{equation}
        \label{eq:theta_update_pullback}
        \cusvector[bm]{\inputdisplacement}_{\numstartinglocations}^{\star}(\TRlength)
        :=
        \jacobianmap_{\numstartinglocations}^{\dagger}
        \cusvector[bm]{\manifoldparameterupdate}_{\numstartinglocations}^{\star}(\TRlength).
    \end{equation}
    \textbf{3. Select the next evaluation.} The next input location $\cusvector{\inpvars}_{\boiteration+1}$ for BO is chosen using the candidate set $\inpvarsset^{\mathrm{cand}}$ as
    \begin{equation}
        \label{eq:local_candidate_set}
        \begin{aligned}
            \cusvector{\inpvars}_{\boiteration+1}\in
            \operatorname*{arg\,max}_{\cusvector{\inpvars}\in\inpvarsset^{\mathrm{cand}}}
            \acqf(\cusvector{\inpvars}),\quad\text{where}\quad
            \inpvarsset^{\mathrm{cand}}
            :=\bigcup_{\numstartinglocations=1}^{\Numstartinglocations}
            \big\{\cusvector{\inpvars}_{\numstartinglocations},
            \cusvector{\inpvars}_{\numstartinglocations}
            +\cusvector[bm]{\inputdisplacement}_{\numstartinglocations}^{\star}(\TRlength)\big\}.
        \end{aligned}
    \end{equation}
\end{tcolorbox}
Candidate coordinates outside their input bounds are clipped to the corresponding bounds before AF evaluation.
For $\dims{\inpvars}>2$, the pseudoinverse $\jacobianmap^{\dagger}_{\numstartinglocations}$ ensures that the input displacement $\cusvector{\inputdisplacement}$ is orthogonal to $\operatorname{null}(\jacobianmap_{\numstartinglocations})$, hence avoiding perturbations that do not change the predictive parameters to first order. Figure~\ref{fig:induced_geometry_2d} compares the input curve obtained by applying $\jacobianmap_{\numstartinglocations}^{\dagger}$ in~\eqref{eq:theta_update_pullback} to displacements on the Fisher ellipse with the input contour obtained from the posterior map $\manifoldmap$ under the Fisher constraint.

Conventionally, AF optimization using iterative methods like L-BFGS~\citep{liu1989limited} or Adam~\citep{kingma2014adam} requires multiple posterior and gradient evaluations of the learned model $\surrogatemodel$. For a fixed GP at iteration $\boiteration$, the training-covariance factorization is cached and reused for posterior queries~\citep{rasmussen2003gaussian}. BoTorch~\citep{balandat2020botorch} can batch independent restarts on a GPU. However, successive optimizer updates depend on earlier values and gradients, so these evaluations remain sequential over the optimization iterations. Since BOING candidates are not generated iteratively, all posterior evaluations can be performed in a batch on a GPU, and repeated gradient evaluations are not required.

\subsection{Solving the local optimization on the predictive manifold}
\label{sec:local_opt}
Equations~\ref{eq:theta_update_pullback} and~\eqref{eq:local_candidate_set} are trivial to solve. However,~\eqref{eq:local_fisher_acquisition_problem} is not. We consider $\TRpredictivemetric_{\numstartinglocations}\succ0$, as holds for both tested constraints under full row rank (Appendix~\ref{apx:constraint_choices}). We propose Assumptions~\ref{ass:monotonicity_acqf} and~\ref{ass:starting_jacobian_rank} that help us solve the constrained local optimization on the manifold.
\begin{assumption}[Local Coordinatewise Monotonicity]
    \label{ass:monotonicity_acqf}
    At each TR center in the predictive parameter space $\cusvector[bm]{\manifoldparameters}_{\numstartinglocations}$, there exists $\TRlength^{\mathrm{loc}}_{\numstartinglocations}>0$ such that
    \[
    \left\{\cusvector[bm]{\manifoldparameters}_{\numstartinglocations}
    +\cusvector[bm]{\manifoldparameterupdate}\;:\;
    \cusvector[bm]{\manifoldparameterupdate}^{\top}
    \TRpredictivemetric_{\numstartinglocations}\cusvector[bm]{\manifoldparameterupdate}
    <(\TRlength^{\mathrm{loc}}_{\numstartinglocations})^2\right\}
    \subseteq\manifold.
    \]
    Throughout this neighborhood $\acqfdistfunctional$ is $\mathcal{C}^1$ and
    $(\partial_{\manifoldparameters_i}\acqfdistfunctional)
    (\cusvector[bm]{\manifoldparameters}_{\numstartinglocations}
    +\cusvector[bm]{\manifoldparameterupdate})>0$ for every
    $i\in\{1,\ldots,\dims{\manifoldparameters}\}$.
\end{assumption}

\begin{assumption}[Full Row Rank of Jacobian]
    \label{ass:starting_jacobian_rank}
    At each starting location $\cusvector{\inpvars}_{\numstartinglocations}$, the $\operatorname{rank}(\jacobianmap_{\numstartinglocations})=\dims{\manifoldparameters}$.
\end{assumption}


\begin{proposition}[Maximum Lies on the Trust-Region Boundary]
    \label{prop:local_fisher_boundary}
    For a given constraint $\TRpredictivemetric_{\numstartinglocations}\succ0$, $0<\TRlength<\TRlength^{\mathrm{loc}}_{\numstartinglocations}$, and under Assumptions~\ref{ass:monotonicity_acqf} and~\ref{ass:starting_jacobian_rank}, the inequality constraint becomes an equality constraint such that
    \begin{equation}
        \label{eq:local_fisher_boundary}
        \bigl(\cusvector[bm]{\manifoldparameterupdate}_{\numstartinglocations}^{\star}(\TRlength)\bigr)^\top
        \TRpredictivemetric_{\numstartinglocations}
        \cusvector[bm]{\manifoldparameterupdate}_{\numstartinglocations}^{\star}(\TRlength)
        =\TRlength^2.
    \end{equation}
\end{proposition}
Proposition~\ref{prop:local_fisher_boundary}, discussed in detail in Appendix~\ref{apx:local_fisher_boundary}, converts the inequality constraint in~\eqref{eq:local_fisher_acquisition_problem} into an equality constraint at the solution. This is important because the constraint is active under the stated local assumptions, and we need to search only for optima on the constraint boundary rather than in the interior. The shift from inequality to an equality constraint makes the optimization for one $\TRlength$ easier; however, we still need to sweep over the many radii.
\vspace{-0.7em}

\paragraph{An implicit optimality condition.}
Since the constraint is active by Proposition~\ref{prop:local_fisher_boundary}, Karush-Kuhn-Tucker (KKT) conditions give the necessary condition for the solution of~\eqref{eq:local_fisher_acquisition_problem}, with multiplier $\lagrangiandual_{\numstartinglocations}^{\star}(\TRlength)$:
\begin{equation}
    \label{eq:nonlinear_fisher_kkt}
    \begin{aligned}
        \nabla_{\cusvector[bm]{\manifoldparameters}}
        \acqfdistfunctional\!\left(
        \cusvector[bm]{\manifoldparameters}^{\star}_{\numstartinglocations}(\TRlength)
        \right)
         & =
        2\lagrangiandual_{\numstartinglocations}^{\star}(\TRlength)
        \TRpredictivemetric_{\numstartinglocations}
        \cusvector[bm]{\manifoldparameterupdate}^{\star}_{\numstartinglocations}(\TRlength),
        \qquad
        \lagrangiandual_{\numstartinglocations}^{\star}(\TRlength)>0,\quad\text{hence}
        \\
        \cusvector[bm]{\manifoldparameterupdate}^{\star}_{\numstartinglocations}(\TRlength)
         & =
        \frac{
            \TRlength\,
            \TRpredictivemetric_{\numstartinglocations}^{-1}
            \nabla_{\cusvector[bm]{\manifoldparameters}}
            \acqfdistfunctional\!\left(
            \cusvector[bm]{\manifoldparameters}^{\star}_{\numstartinglocations}(\TRlength)
            \right)}
        {\sqrt{
                \left[
                    \nabla_{\cusvector[bm]{\manifoldparameters}}
                    \acqfdistfunctional\!\left(
                    \cusvector[bm]{\manifoldparameters}^{\star}_{\numstartinglocations}(\TRlength)
                    \right)\right]^{\top}
                \TRpredictivemetric_{\numstartinglocations}^{-1}
                \nabla_{\cusvector[bm]{\manifoldparameters}}
                \acqfdistfunctional\!\left(
                \cusvector[bm]{\manifoldparameters}^{\star}_{\numstartinglocations}(\TRlength)
                \right)}}.
    \end{aligned}
\end{equation}
The gradient
$\nabla_{\cusvector[bm]{\manifoldparameters}}
\acqfdistfunctional\!\left(\cusvector[bm]{\manifoldparameters}^{\star}_{\numstartinglocations}(\TRlength)\right)$
is evaluated at the unknown optimal predictive parameter $\cusvector[bm]{\manifoldparameters}^{\star}_{\numstartinglocations}(\TRlength)$, so~\eqref{eq:nonlinear_fisher_kkt} remains implicit. Appendix~\ref{apx:nonlinear_fisher_kkt} gives the complete KKT conditions and derivation. For comparison, Fisher SAM~\citep{kim2022fisher} linearises the nonlinear objective function at the starting location $\cusvector[bm]{\manifoldparameters}_{\numstartinglocations}$ using a first-order approximation~\citep[Eqs.~8--10]{kim2022fisher} as shown in Appendix~\ref{apx:linearized_fisher_lagrangian}. BOING evaluates the nonlinear AF on the predictive grid in~\eqref{eq:simplex_opt_formulation}, while reusing the starting Jacobian for the map back to input space in~\eqref{eq:theta_update_pullback}.


\subsection{Simplex Search for AF Optimization}
\label{sec:BOING}
For a given constraint radius $\TRlength$, we solve~\eqref{eq:local_fisher_acquisition_problem} by searching the constraint boundary using the optimality condition in~\eqref{eq:nonlinear_fisher_kkt}.
For a scalar GP used in sequential BO, a predictive parameter is $\cusvector[bm]{\manifoldparameters}=(\distmean,\distcov)^\top \in\mathbb{R}\times\mathbb{R}_{+}$.
By Proposition~\ref{prop:local_fisher_boundary} and Assumption~\ref{ass:monotonicity_acqf}, the constrained maximizer lies on the part of the constraint ellipse with non-negative outward normal
\(
\cusvector[bm]{\manifoldparameters}^{\star}_{\numstartinglocations}(\TRlength)
\in
\left\{
\cusvector[bm]{\manifoldparameters}_{\numstartinglocations}
+\cusvector[bm]{\manifoldparameterupdate}
\;\middle|\;
\TRpredictivemetric_{\numstartinglocations}\cusvector[bm]{\manifoldparameterupdate}\in\mathbb{R}_{\geq0}^{2},\quad
\cusvector[bm]{\manifoldparameterupdate}^{\top}
\TRpredictivemetric_{\numstartinglocations}
\cusvector[bm]{\manifoldparameterupdate}=\TRlength^2
\right\}.
\)

Since both components of the acquisition gradient are positive throughout the local neighborhood, the normalized gradient for every predictive state in the neighborhood lies on the one-dimensional simplex~\citep{boyd2004convex} defined as
\begin{equation}
    \label{eq:normalized_predictive_normal}
    \frac{
        \nabla_{\cusvector[bm]{\manifoldparameters}}
        \acqfdistfunctional\!\left(
        \cusvector[bm]{\manifoldparameters}
        \right)}
    {\left\|
        \nabla_{\cusvector[bm]{\manifoldparameters}}
        \acqfdistfunctional\!\left(
        \cusvector[bm]{\manifoldparameters}
        \right)\right\|_1} \in
    \left\{
    \cusvector[bm]{\Sweepweight}=\begin{bmatrix}\sweepweight\\1-\sweepweight\end{bmatrix}
    :\sweepweight\in[0,1]
    \right\}.
\end{equation}

The KKT condition~\eqref{eq:nonlinear_fisher_kkt} makes the gradient at a
constrained maximum parallel to the outward ellipse normal. As discussed in Appendix~\ref{apx:scalar_boundary_search}, searching the boundary points with positive normal directions using $\sweepweight$, the maximizer for each local maximization in~\eqref{eq:local_fisher_acquisition_problem} can be found using
\begin{tcolorbox}[
        colback=black!3,
        colframe=black!35,
        boxrule=0.5pt,
        arc=1mm,
        left=1.2mm,
        right=1.2mm,
        top=1mm,
        bottom=1mm,
        title={\textbf{1-D Simplex formulation of local quadratic trust-region problem in Equation~\ref{eq:local_fisher_acquisition_problem}}},
        fonttitle=\small]
    \begin{align}
        \label{eq:simplex_opt_formulation}
        \cusvector[bm]{\manifoldparameterupdate}^{\star}_{\numstartinglocations}(\TRlength)
        :=
        \cusvector[bm]{\manifoldparameterupdate}_{\numstartinglocations}
        \left(\TRlength,
        \sweepweight^\star_{\numstartinglocations}(\TRlength)\right)
                                         & \quad\text{where}\quad
        \sweepweight^\star_{\numstartinglocations}(\TRlength)
        \in
        \operatorname*{arg\,max}_{\sweepweight\in[0,1]}
        \acqfdistfunctional\!\left(
        \cusvector[bm]{\manifoldparameters}_{\numstartinglocations}
        (\TRlength,\sweepweight)\right); &                        & \\
        \label{eq:simplex_predictive_parameterization}
        \cusvector[bm]{\manifoldparameters}_{\numstartinglocations}
        (\TRlength,\sweepweight)
        :=
        \cusvector[bm]{\manifoldparameters}_{\numstartinglocations}
        +\cusvector[bm]{\manifoldparameterupdate}_{\numstartinglocations}
        (\TRlength,\sweepweight),        & \quad\text{where}\quad
        \cusvector[bm]{\manifoldparameterupdate}_{\numstartinglocations}
        (\TRlength,\sweepweight)
        =
        \frac{\TRlength\,
            \TRpredictivemetric_{\numstartinglocations}^{-1}
            \cusvector[bm]{\Sweepweight}}
        {\sqrt{
                \cusvector[bm]{\Sweepweight}^{\top}
                \TRpredictivemetric_{\numstartinglocations}^{-1}
        \cusvector[bm]{\Sweepweight}}}.  &                        &
    \end{align}
\end{tcolorbox}

The Fisher constraint gives the positive-quarter search shown in Figure~\ref{fig:sweep_search}. We discuss two constraints in this work: the Fisher constraint and the identity matrix constraint. Appendix~\ref{apx:boundary_screening} gives analytical updates for the two.

\begingroup
\setlength{\intextsep}{5pt}
\setlength{\columnsep}{10pt}
\par\Needspace{2.2in}
\begin{wrapfigure}{r}{0.46\textwidth}
    \centering
    \includegraphics[width=\linewidth]{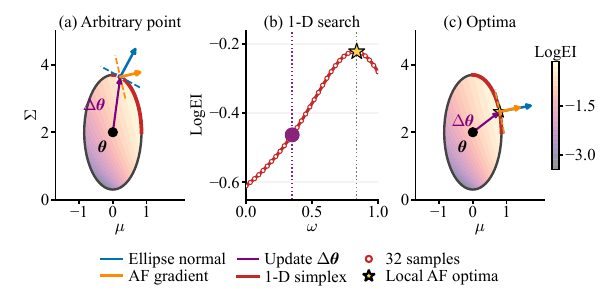}
    \caption{Approximate $\NumSweepPoints=32$-point search for LogEI $\acqfdistfunctional$
        at $(\distmean_{\numstartinglocations},\distcov_{\numstartinglocations})=(0,2)$ and $\TRlength=0.6$.
        At the true optimum, the constraint normal (blue) is parallel to the AF gradient; the grid approximates this alignment.}
    \label{fig:sweep_search}
\end{wrapfigure}

Since the search space in $\eqref{eq:simplex_opt_formulation}$ for a given TR constraint radius $\TRlength$ is 1-D, we can approximate it by simple grid search with $\NumSweepPoints$ samples over $[0,1]$, as shown in Figure~\ref{fig:sweep_search}, parallelizable on a GPU.
\vspace{-1em}
\paragraph{Starting locations and radii.}
The choice of starting locations $\cusvector{\inpvars}_{\numstartinglocations}$ and radius $\TRlength$ determines the local neighborhoods searched by BOING. Using the insights from FITR~\citep{fitr2026} and RAASP~\citep{papenmeier2025understanding}, we use a 1:1 ratio of local perturbations around the best-observed locations and uniformly sampled points from $\inpvarsset$.

For analytic EI, LogEI, and UCB with a positive exploration weight, Assumption~\ref{ass:monotonicity_acqf} follows directly. However, for AFs such as GIBBON~\citep{moss2021gibbon} and MES~\citep{wang2017maxvalue}, we cannot prove the assumption and evaluate this locally motivated search empirically in Section~\ref{sec:experiments}. Even when monotonicity holds,~\eqref{eq:theta_update_pullback} maps the predictive update defined by~\eqref{eq:simplex_predictive_parameterization} back to input space only to first order. Figure~\ref{fig:induced_geometry_2d} shows the difference between this Jacobian approximation and the true posterior.

\par\WFclear
\Needspace{3.2in}
\begin{wrapfigure}{r}{0.50\textwidth}
    \centering
    \includegraphics[width=\linewidth]{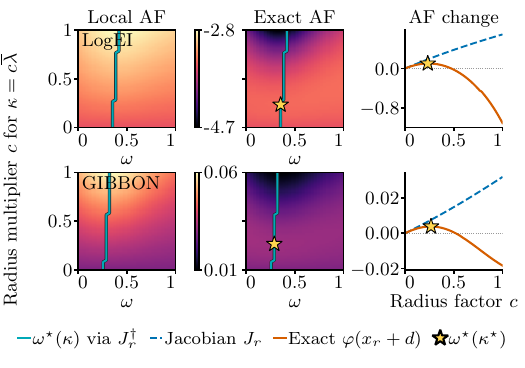}
    \caption{LogEI (top) and GIBBON (bottom). Left/middle: AF values under the Jacobian and exact posterior maps. Teal shows the optimal $\sweepweight$ for each respective radius multiplier $\multipleconst$. Right: AF change from the starting location.}
    \label{fig:radius_pullback_diagnostic_approx}
\end{wrapfigure}
\par
Equations~\ref{eq:simplex_opt_formulation} and~\ref{eq:simplex_predictive_parameterization} provide the optimal step $\cusvector[bm]{\manifoldparameterupdate}^{\star}_{\numstartinglocations}(\TRlength)$ for a given radius $\TRlength$. However, selecting the optimal TR constraint radius is non-trivial. We propose a search over the radius $\TRlength:=\multipleconst\overline{\lengthscale}$, that is dependent on the mean lengthscale $\overline{\lengthscale}:=\operatorname
    {mean}(\cusvector[bm]{\lengthscale})$ of the $\surrogatemodel_
    {\boiteration}$,  with a radius multiplier
$\multipleconst\in\RadiusMultiplierGridSet\subseteq[0,1]$. Inspired by TuRBO, we propose a lengthscale proportional radius search. A small radius restricts exploration, while the approximation becomes less accurate for large radius.
Since $\TRlength=\multipleconst\overline
    {\lengthscale}$, we can also pose the search for optimal radius as a
search over $\RadiusMultiplierGridSet$ for $\multipleconst^{\star}$; as
shown in Figure~\ref{fig:induced_geometry_2d}.
\vspace{-1em}
\paragraph{Searching over the radius.}
Equations~\eqref{eq:simplex_opt_formulation}--\eqref{eq:simplex_predictive_parameterization} give one predictive update for each fixed radius. Figure~\ref{fig:radius_pullback_diagnostic_approx} shows AFs around the starting location $\cusvector[bm]{\inpvars}$ using both the Jacobian map and the true posterior map. Since the Jacobian map is affine, it might appear that the maximum radius multiplier $\multipleconst$ is the optimal choice. However, the exact AF value can differ from the Jacobian approximation. The "AF change" plot shows how the true AF value differs from the Jacobian approximation as the radius grows. The best AF value occurs at an intermediate radius, although the predicted first-order optimum keeps increasing and is projected to be at the boundary, as shown by the blue curve in~\ref{fig:radius_pullback_diagnostic_approx}.

\par\WFclear
\endgroup
Since the optimization of~\eqref{eq:simplex_opt_formulation} and~\eqref{eq:simplex_predictive_parameterization} is on a 1-D simplex and the predictive constraint is 2-dimensional, each local optimization is computationally cheap. We propose evaluating $\NumMultipleConst$ radii multipliers with each $\multipleconst$ in $[0,\dots,1]$. Figure~\ref{fig:radius_pullback_diagnostic_approx} shows the search over the $\SweepGridSet\times\RadiusMultiplierGridSet$ for two AFs, along with the resulting changes in AF relative to the starting location.
\vspace{-0.7em}

\paragraph{Candidate selection and parallel evaluation.}
As shown in Algorithm~\ref{alg:BOING}, for each starting location $\cusvector{\inpvars}_{\numstartinglocations}$, BOING first computes its predictive state and posterior Jacobian $\jacobianmap_{\numstartinglocations}$. For each radius multiplier $\multipleconst\in\RadiusMultiplierGridSet$, it evaluates the finite simplex grid $\SweepGridSet$ and retains the coefficient $\sweepweight^{\star}_{\numstartinglocations}$ that gives the largest approximate AF using~\eqref{eq:simplex_opt_formulation}. The corresponding predictive update is mapped back to input space using~\eqref{eq:theta_update_pullback}, producing one candidate for each starting-location--radius pair. All searches over $\sweepweight$, radii, and starting locations are conditionally independent given the fitted GP and can therefore be evaluated in parallel as GPU batches. Finally, BOING evaluates the true AF values at the mapped candidates $\inpvarsset^{\mathrm{cand}}$ using the true GP posterior. Maximizer $\cusvector{\inpvars}_{\boiteration+1}$ is then selected from the mapped candidates $\inpvarsset^{\mathrm{cand}}$ according to~\eqref{eq:local_candidate_set}. Appendix~\ref{apx:boundary_screening} discusses it in detail.
\begin{algorithm}[t]
    \caption{BOING with a quadratic constraint for a scalar GP at BO iteration $\boiteration$: ideal coordinate form}
    \label{alg:BOING}
    \linespread{1.05}\selectfont
    \KwIn{GP $\surrogatemodel_{\boiteration}$; AF $\acqfdistfunctional$; Input space $\inpvarsset$; $\NumSweepPoints$; Starting locations $\{\cusvector{\inpvars}_{\numstartinglocations}\}_{\numstartinglocations=1}^{\Numstartinglocations}\subseteq\inpvarsset$ (Appendix~\ref{apx:BOING_configs});
    Radius multipliers $\RadiusMultiplierGridSet\subset[0,1]$ with $\vert\RadiusMultiplierGridSet\vert=\NumMultipleConst$ (Appendix~\ref{apx:BOING_configs})}
    \KwOut{Next input location $\cusvector{\inpvars}_{\boiteration+1}$}
    $\inpvarsset^{\mathrm{cand}}\leftarrow\{\cusvector{\inpvars}_{\numstartinglocations}\}_{\numstartinglocations=1}^{\Numstartinglocations}$\;
    $\SweepGridSet\leftarrow\operatorname{linspace}(0,1,\NumSweepPoints),\quad\NumSweepPoints\geq2$\;
    \ForEach(\Comment*[f]{GPU parallelizable}){$\numstartinglocations\in\{1,\ldots,\Numstartinglocations\}$}{
        $\cusvector[bm]{\manifoldparameters}_{\numstartinglocations}
            \leftarrow\manifoldmap_{\boiteration}(\cusvector{\inpvars}_{\numstartinglocations})$\;
        $\jacobianmap_{\numstartinglocations}
            \leftarrow\frac{\partial\cusvector[bm]{\manifoldparameters}_{\numstartinglocations}}
            {\partial\cusvector{\inpvars}_{\numstartinglocations}^{\top}}$\Comment*[r]{two batched backward passes}
        $\TRpredictivemetric_{\numstartinglocations}\leftarrow\fishermetric_{\numstartinglocations}$ (Fisher) or $(\jacobianmap_{\numstartinglocations}\jacobianmap_{\numstartinglocations}^{\top})^{-1}$ (Identity matrix)\;
    }
    \ForEach(\Comment*[f]{parallel on GPU}){$(\numstartinglocations,\multipleconst)\in
        \{1,\ldots,\Numstartinglocations\}\times\RadiusMultiplierGridSet$}{
    $\TRlength_{\boiteration}(\multipleconst)
        \leftarrow\multipleconst\overline{\lengthscale}_{\boiteration}$\Comment*[r]{Equation~\eqref{eq:sweep_radius_calibration}}
    $\sweepweight^{\star}_{\numstartinglocations,\multipleconst}
        \leftarrow\operatorname*{arg\,max}_{\sweepweight\in\SweepGridSet}
        \acqfdistfunctional\!\left(
        \cusvector[bm]{\manifoldparameters}_{\numstartinglocations}
        (\TRlength_{\boiteration}(\multipleconst),\sweepweight)\right)$\Comment*[r]{Equation~\eqref{eq:simplex_opt_formulation}}
    $\cusvector[bm]{\inputdisplacement}^{\star}_{\numstartinglocations,\multipleconst}
        \leftarrow\jacobianmap_{\numstartinglocations}^{\dagger}
        \cusvector[bm]{\manifoldparameterupdate}_{\numstartinglocations}
        (\TRlength_{\boiteration}(\multipleconst),
        \sweepweight^{\star}_{\numstartinglocations,\multipleconst})$\;
    $\cusvector{\inpvars}^{\star}_{\numstartinglocations,\multipleconst}
        \leftarrow\cusvector{\inpvars}_{\numstartinglocations}
        +\cusvector[bm]{\inputdisplacement}^{\star}_{\numstartinglocations,\multipleconst}$\Comment*[r]{Equation~\eqref{eq:theta_update_pullback}}
    }
    $\inpvarsset^{\mathrm{cand}}\leftarrow\inpvarsset^{\mathrm{cand}}
        \cup\Big(\displaystyle\bigcup_{\numstartinglocations=1}^{\Numstartinglocations}
        \{\cusvector{\inpvars}_{\numstartinglocations,\multipleconst}^{\star}\;\forall\;\multipleconst\in\RadiusMultiplierGridSet\}\Big)$\Comment*[r]{Equation~\eqref{eq:local_candidate_set}}
    \Return $\operatorname*{arg\,max}_{\cusvector{\inpvars}\in\inpvarsset^{\mathrm{cand}}}
        \acqfdistfunctional\!\left(\manifoldmap_{\boiteration}(\cusvector{\inpvars})\right)$\Comment*[r]{Posterior and AF evaluated in a GPU batch}
\end{algorithm}
\vspace{-0.5em}

\section{Experiments}
\label{sec:experiments}
We compare AF optimization with Adam~\citep{kingma2014adam}, L-BFGS~\citep{liu1989limited} (default optimization method for BoTorch), FisherSAM (FSAM)~\citep{kim2022fisher}, uniform random search (Uniform)~\cite{kim2025bayesian}, and $\mathrm{BOING}$ (ours). 
BoTorch~\citep{balandat2020botorch} was used.

Each run starts from $20$ Sobol observations and evaluates one new input per BO iteration. We normalize all inputs to the unit cube and standardize outputs before training. 
We show results for  LogEI~\citep{ament2023unexpected}, GIBBON~\citep{moss2021gibbon} and MES~\citep{wang2017maxvalue}.
We run 15 independent trials per configuration. Adam, FSAM, and L-BFGS use ten restarts. They use the same starting-location distribution as $\mathrm{BOING\text{-}H}$, based on BoTorch's default RAASP perturbation~\citep{balandat2020botorch}, and select the starting locations from 512 initial candidates. Uniform uses $100(\boiteration+1)$ samples from $\inpvarsset$, following~\cite{kim2025bayesian}. We show two variants $\mathrm{BOING\text{-}L}$ and $\mathrm{BOING\text{-}H}$. As explained in Appendix~\ref{apx:BOING_configs}, they differ only in the way the starting locations are created. 
We also conduct an ablation study on the effect of starting locations and different constraints, such as FIM and the identity matrix. We also compare $\mathrm{BOING}$ against iterative methods with the same computation budget, restricted to one-step updates but using as many starting locations as $\mathrm{BOING}$. We show the results for BO performance, AF value gain, exploration-exploitation behavior, and computation time.

\begin{figure}[h]
    \centering
    \includegraphics[width=\linewidth]{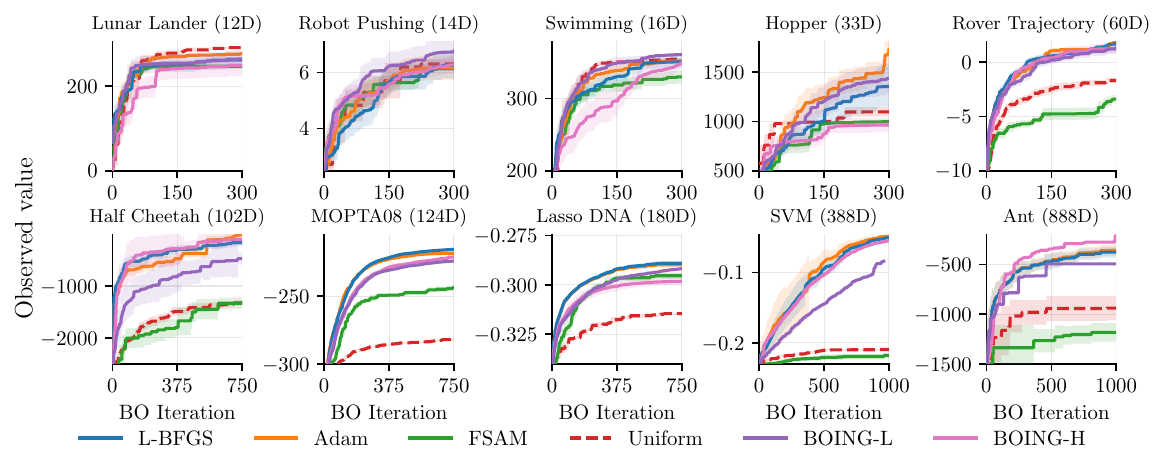}
    \caption{BO using LogEI~\citep{ament2023unexpected} with mean and standard error. Higher is better.}
    \label{fig:bo_performance_logei}
\end{figure}

\begin{figure}[h]
    \centering
    \includegraphics[width=\linewidth]{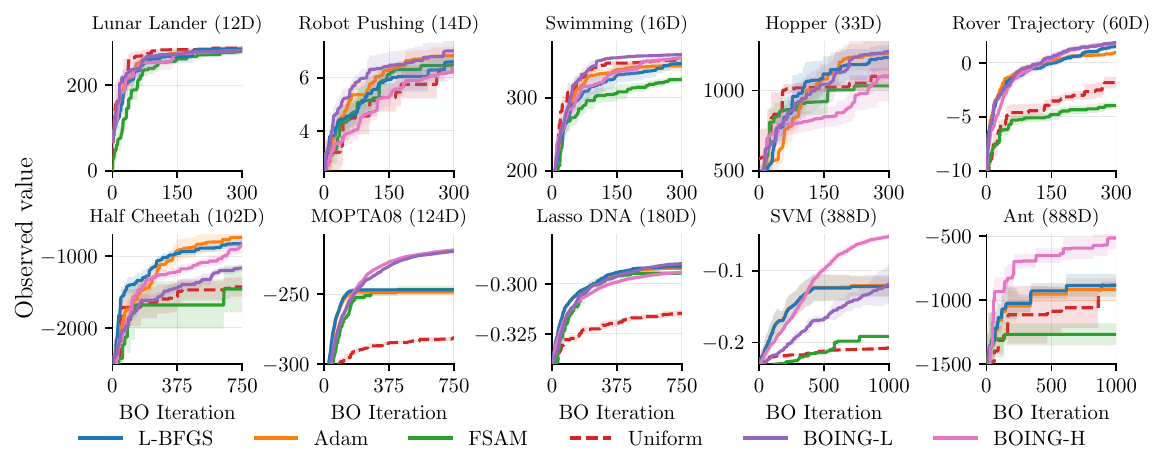}
    \caption{BO using Gibbon~\citep{moss2021gibbon} with mean and standard error. Higher is better.}
    \label{fig:bo_performance_gibbon}
\end{figure}

\begin{figure}[!htbp]
    \centering
    \includegraphics[width=\linewidth]{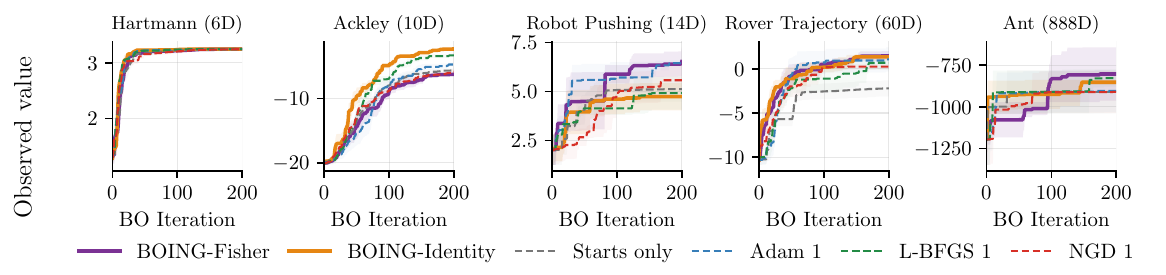}
    \caption{BO performance using MES~\citep{wang2017maxvalue} with same computation budget for BOING, L-BFGS-1, Adam-1 and NGD-1. Iterative methods like L-BFGS, Adam, and NGD are restricted to only one-step updates and use the same starting locations as BOING.}
    \label{fig:bo_performance_mes}
    \vspace{-1.0em}
\end{figure}

\subsection*{Discussion}
\vspace{-0.7em}

Figures~\ref{fig:bo_performance_logei}--\ref{fig:bo_performance_mes} show that $\mathrm{BOING}$ performs as well as, or in some benchmarks even better than, conventionally used iterative optimization methods.

\noindent\textbf{Contribution of starting locations.}
Figure~\ref{fig:local_gain_overview} in Appendix~\ref{apx:ablation_setup} shows that the AF value after one BOING step is significantly better than the original starting locations. This shows that the improvement in the BO performance does not stem only from the starting locations. Appendix~\ref{apx:selected_starting_locations} also shows the chosen optimal starting locations during BO. In general, $\mathrm{BOING-L}$, which works well on low-dimensional problems, favors RAASP samples. For high dimensional problems, $\mathrm{BOING-H}$ favors a balance between uniform and RAASP samples, which also aligns with the finding of AF gain in HDBO in Figures~\ref{fig:ablation_logei_af}--\ref{fig:ablation_mes_af} and superior BO performance in Figures~\ref{fig:bo_performance_logei}--\ref{fig:bo_performance_mes}.

\noindent\textbf{Uniform search.}
Uniform search by~\citep{kim2025bayesian} is competitive on lower-dimensional problems, but its growing sample budget becomes costly in higher dimensions.

\begingroup
\setlength{\intextsep}{5pt}
\setlength{\columnsep}{10pt}
\par
\begin{wrapfigure}{R}{0.4\textwidth}
    \centering
    \includegraphics[width=\linewidth]{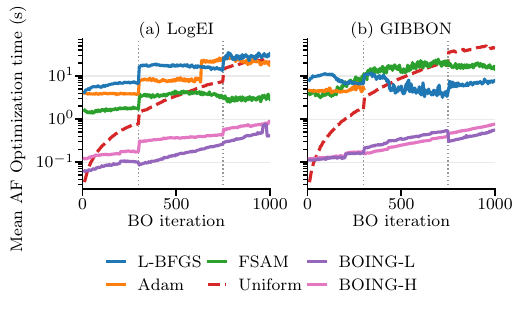}
    \caption{Mean AF optimization time over different benchmarks.}
    \label{fig:af_opt_time}
\end{wrapfigure}

\noindent\textbf{Constraint choice for BOING.}
The identity matrix is translation-invariant Euclidean, while the Fisher constraint accounts for direction-dependent changes in the predictive distribution. The experiments suggest that Fisher's local geometry can improve BO performance, particularly for GIBBON and MES. Its benefit is clearer for higher-dimensional GIBBON and MES, as shown in Table~\ref{tab:constraint_bo_summary} and Figures~\ref{fig:ablation_logei_best}--\ref{fig:ablation_mes_best}. For analytic LogEI, the Euclidean constraint often performs comparably to Fisher.

\noindent\textbf{Comparison to iterative methods with the same budget.}
In Figure~\ref{fig:bo_performance_mes}, $\mathrm{BOING}$ performs better than or as well as Adam-1, L-BFGS-1, and NGD-1, where iterative methods are limited to a single update step and use the same starting locations as $\mathrm{BOING}$. Figure~\ref{fig:one_step_af_gain} shows that $\mathrm{BOING}$ The benefit of the predictive-space search is clearest for GIBBON and MES, while the LogEI results are mixed. Figures~\ref{fig:ablation_logei_af}--\ref{fig:ablation_mes_af} show the AF values during BO. We observe acquisition values approaching zero for GIBBON and MES, particularly for Adam 1, L-BFGS 1, and NGD 1 in some simulation environments. Together with the AF gains over the starting locations, this suggests that BOING can explore and optimize the acquisition function better in these settings under the same one-update budget. 

We also compare BOING with L-BFGS and Adam, where the gradient-based iterative methods run until convergence and use the same number of starting locations as BOING. Appendix~\ref{apx:matched_restarts} shows that BOING still achieves not only competitive BO performance, but also a slower decay of AF values. In addition, BOING is almost 2 orders of magnitude faster than L-BFGS and Adam. The results show that optimizing the manifold space is efficient and performant.

\noindent\textbf{Does the local monotonicity assumption limit the method.}
Although local monotonicity cannot always be guaranteed for GIBBON and MES, in practice BOING outperforms L-BFGS and Adam in both BO performance and AF gain. This is a novel finding.

\noindent\textbf{Grid search vs Newton's method.}
We also compare the BO performance and computation time if we replace grid search on the 1-D simplex with Newton's method. As shown in Appendix~\ref{apx:newton_ablation}, Newton's method adds significant computation time and does not yield significant BO performance.

\noindent\textbf{Number of starting locations.}
Appendix~\ref{apx:starting_locations_ablation} shows no significant change in BO performance between $\Numstartinglocations=\frac{\numobservation}{2}$ and $\Numstartinglocations=\frac{\numobservation}{4}$ for $\mathrm{BOING}$.

\noindent\textbf{Search over the simplex coefficient and radius.}
A simplex coefficient $\sweepweight$ closer to $1.0$ means a direction towards the mean gradient. In the later stage of BO, BOING chooses the mean gradient direction more. Suggesting a shift towards exploitation in the later stages. (Figure~\ref{fig:selected_weight_distributions}). Figure~\ref{fig:radius_selection_distributions}--\ref{fig:radius_selection_mes} shows that the largest radius multiplier is selected most often, while smaller multipliers contribute to local explorations throughout BO. $\mathrm{BOING}$ is more exploitative  for the larger TR radii $\TRlength$

\noindent\textbf{AF value gain.}
We observe acquisition values approaching zero for GIBBON and MES, particularly for Adam-1, L-BFGS-1 and NGD-1 in some simulation environments (Figures~\ref{fig:ablation_logei_af}--\ref{fig:ablation_mes_af}). However, the decrease is slower in BOING. Together with the AF gains, this suggests that BOING can explore and optimize the acquisition function better under the same one-update budget (Appendix~\ref{apx:one_step_ablation}).

\par\WFclear
\endgroup

\noindent\textbf{Time and memory.}
BOING reuses the posterior Jacobian across directions and radii and can provide multi-fold speedup in AF optimization, as shown in Table~\ref{tab:main_runtime_speedup}, Figures~\ref{fig:af_opt_time_loegi} and~\ref{fig:af_opt_time_gibbon}. The peak memory usage for $\mathrm{BOING}$ is of the same order (Tables~\ref{tab:memory_allocated} and~\ref{tab:memory_reserved}). The one-update comparison is in Appendix~\ref{apx:one_step_ablation}.
The control summary at the start of Appendix~\ref{apx:ablation_study} lists the ablations, their controls and the respective evidence, including the 32-restart iterative comparison in Appendix~\ref{apx:matched_restarts}.

\vspace{-1em}
\section{Conclusion}
\label{sec:conclusion}
We propose BOING to solve local trust-region acquisition problems in predictive space and map the selected steps back to input space.
The low-dimensional searches reuse the posterior Jacobian and can be evaluated in parallel on a GPU.
BOING achieves competitive or superior BO performance on a wide range of benchmark examples and acquisition functions. We show substantial acquisition function optimization (AF) speedups over iterative optimization methods like L-BFGS and Adam. The ablations show that BOING can optimize the AF better and better balance exploration and exploitation while using the same amount of GPU memory as other iterative optimization methods.
Future work could extend the method to knowledge gradient or parallel BO.

\subsection*{AI Use Statement}
We used generative AI tools only for writing assistance and polishing the manuscript for clarity and readability.
We did not use generative AI tools to develop the method, formulate mathematical claims, produce proofs, design or run experiments, implement the method, analyze data, or interpret results. The authors reviewed and edited all AI-assisted text and take responsibility of this work.

\section{Acknowledgment}
The research in this paper was supported by the Deutsche Forschungsgemeinschaft (DFG, German Research Foundation) - 459291153 (FOR5399).

\endgroup

\bibliographystyle{iclr2027_conference}
\bibliography{style/references}

\clearpage
\appendix
\addtocontents{toc}{\protect\setcounter{tocdepth}{2}}
\begingroup
\renewcommand{\contentsname}{Appendix contents}
\setcounter{tocdepth}{-1}
\tableofcontents
\endgroup
\newpage\section{Gaussian Process}\label{apx:gaussian_process}
A Gaussian process (GP) is a distribution over functions, where we place a prior on the unknown objective and update our belief using the noisy observations~\cite{rasmussen2003gaussian}.

We model the latent function as
\[
    \processfunction \sim \GP\!\big(\gpmean(\cdot), \gpkernel(\cdot,\cdot')\big),
\]
where $\gpmean(\cdot)$ is the prior mean and $\gpkernel(\cdot,\cdot')$ is the covariance kernel. At a fixed BO iteration, write $\Numobservation=|\observeddata_{\boiteration}|$. For observed input-output pairs $\observeddata_{\boiteration}=\{(\cusvector{\inpvars}_{\numobservation},\obsouts_{\numobservation})\}_{\numobservation=1}^{\Numobservation}$, we use the independent Gaussian observation model
\[
    \obsouts_{\numobservation}=\processfunction(\cusvector{\inpvars}_{\numobservation})+\noise_{\numobservation},\qquad
    \noise_{\numobservation}\sim\mathcal{N}(0,\noisevar).
\]
Given $\observeddata_{\boiteration}$, the latent predictive distribution at an input location $\cusvector{\inpvars}$ is Gaussian
\[
    \probability(\processfunction(\cusvector{\inpvars})\mid\observeddata_{\boiteration})
    =\mathcal{N}\!\left(\distmean_{\boiteration}(\cusvector{\inpvars}),\,\distcov_{\boiteration}(\cusvector{\inpvars})\right),
\]
where $\cusmatrix{\Inpvars}$ and $\cusvector{\obsouts}$ collect the observed inputs and outputs. The latent posterior mean and variance follow from Gaussian conditioning~\cite{rasmussen2003gaussian}
\begin{align}
    \distmean_{\boiteration}(\cusvector{\inpvars})
     & =
    \gpmean(\cusvector{\inpvars})
    +\gpkernel(\cusvector{\inpvars},\cusmatrix{\Inpvars})
    \left(\gpkernel(\cusmatrix{\Inpvars},\cusmatrix{\Inpvars})+\noisevar\mathbf{I}\right)^{-1}
    \left(\cusvector{\obsouts}-\gpmean(\cusmatrix{\Inpvars})\right), \\
    \distcov_{\boiteration}(\cusvector{\inpvars})
     & =
    \gpkernel(\cusvector{\inpvars},\cusvector{\inpvars})
    -\gpkernel(\cusvector{\inpvars},\cusmatrix{\Inpvars})
    \left(\gpkernel(\cusmatrix{\Inpvars},\cusmatrix{\Inpvars})+\noisevar\mathbf{I}\right)^{-1}
    \gpkernel(\cusmatrix{\Inpvars},\cusvector{\inpvars}).
\end{align}
The variance of a future noisy observation is $\distcov_{\boiteration}(\cusvector{\inpvars})+\noisevar$.

\section{Acquisition Functions and Optimizers}\label{apx:acqf_table}
Table~\ref{tab:acqf_analytic} shows some closed-form AF for a scalar Gaussian predictive, where $z=(\distmean_{\boiteration,\cusvector{\inpvars}}-\obsouts^{\incumbentobs})/\distcov_{\boiteration,\cusvector{\inpvars}}^{1/2}$, $\probabilitycdf_{\scriptscriptstyle\mathcal{N}}$ is the Cumulative Distribution Function (CDF) and $\probabilitypdf_{\scriptscriptstyle\mathcal{N}}$ is Probability Density Function (PDF) of normal distribution. For sequential GIBBON, the posterior maximum-value samples and homoscedastic observation-noise variance are fixed during AF optimization. Here $\obsouts^{\incumbentobs}$ is the best observed output and $\kappa_{\mathrm{UCB}}>0$ is the UCB exploration weight. LogEI evaluates the logarithm of EI using the stable formulation of~\citet{ament2023unexpected}.

\begin{table}[hb]
    \centering
    \caption{Analytic acquisitions for a scalar Gaussian predictive~\citep{jones1998efficient,mockus1998application,srinivas2012information}.}
    \label{tab:acqf_analytic}
    
    \small
    \begingroup
    \renewcommand{\tabularxcolumn}[1]{>{\centering\arraybackslash}m{#1}}
    \setlength{\tabcolsep}{2pt}
    \renewcommand{\arraystretch}{1.45}
    \begin{tabularx}{0.7\linewidth}{@{} >{\centering\arraybackslash}m{1.75cm} X @{}}
        \toprule
        \textbf{Acquisition} & \textbf{Closed-form $\acqfdistfunctional(\distmean_{\boiteration,\cusvector{\inpvars}},\distcov_{\boiteration,\cusvector{\inpvars}};\cusvector[bm]{\acqfparams})$}                                                                                \\
        \midrule\addlinespace[0.15em]
        EI                   & $\bigl(\distmean_{\boiteration,\cusvector{\inpvars}}-\obsouts^{\incumbentobs}\bigr)\,\probabilitycdf_{\scriptscriptstyle\mathcal{N}}(z) + \distcov_{\boiteration,\cusvector{\inpvars}}^{1/2}\,\probabilitypdf_{\scriptscriptstyle\mathcal{N}}(z)$ \\
        \addlinespace[0.35em]
        PI                   & $\probabilitycdf_{\scriptscriptstyle\mathcal{N}}(z)$                                                                                                                                                                                              \\
        \addlinespace[0.35em]
        UCB                  & $\distmean_{\boiteration,\cusvector{\inpvars}} + \sqrt{\kappa_{\mathrm{UCB}}}\,\distcov_{\boiteration,\cusvector{\inpvars}}^{1/2}$                                                                                                                \\
        \bottomrule
    \end{tabularx}
    \endgroup
\end{table}

\subsection{Sequential BO with a Choice of AF Optimizer}
\label{apx:generic_bo_loop}

Algorithm~\ref{alg:generic_bo} gives the sequential BO loop~\citep{garnett_bayesoptbook_2023,frazier2018tutorial}.
The AF optimizer $\operatorname{AFOptimize}$ is any suitable optimization algorithm such as L-BFGS, or Adam~\citep{kingma2014adam} or Fisher-SAM~\citep{kim2022fisher} as mentioned in Algorithm~\ref{alg:fisher_sam_acq}, or our method BOING
(Algorithm~\ref{alg:BOING}).

\begin{algorithm}[H]
    \caption{Sequential BO with a selectable AF optimizer}
    \label{alg:generic_bo}
    \KwIn{Objective $\processfunction_{\mathrm{true}}$; domain $\inpvarsset$;
        initial data $\observeddata_{0}$; BO budget $\Boiteration$; AF $\acqfdistfunctional$; Optimization method $\operatorname{AFOptimize}$}
    \KwOut{Best observed output $\obsouts^{\incumbentobs}$}
    \For{$\boiteration=0,\ldots,\Boiteration-1$}{
    Fit surrogate $\surrogatemodel_{\boiteration}$ using $\observeddata_{\boiteration}$\;
    $\cusvector[bm]{\acqfparams}_{\boiteration}\leftarrow\operatorname{ConfigureAF}(\surrogatemodel_{\boiteration},\observeddata_{\boiteration})$\;
    $\cusvector{\inpvars}_{\boiteration+1}\leftarrow
        \operatorname{AFOptimize}(\acqfdistfunctional(\cdot;\cusvector[bm]{\acqfparams}_{\boiteration}),\surrogatemodel_{\boiteration},\inpvarsset)\;$
    \Comment{which approximately solves
    $\cusvector{\inpvars}_{\boiteration+1}
        =\operatorname*{arg\,max}_{\cusvector{\inpvars}\in\inpvarsset}
        \acqfdistfunctional(\manifoldmap_{\boiteration}(\cusvector{\inpvars});\cusvector[bm]{\acqfparams}_{\boiteration})$}
    $\obsouts_{\boiteration+1}\leftarrow\processfunction_{\mathrm{true}}(\cusvector{\inpvars}_{\boiteration+1})$\;
    $\observeddata_{\boiteration+1}\leftarrow\observeddata_{\boiteration}
        \cup\{(\cusvector{\inpvars}_{\boiteration+1},\obsouts_{\boiteration+1})\}$\;
    }
    \Return $\obsouts^{\incumbentobs}=\max\{\obsouts:(\cusvector{\inpvars},\obsouts)\in\observeddata_{\Boiteration}\}$
\end{algorithm}

\subsection{Fisher-SAM Acquisition Optimization}
\label{apx:fisher_sam_acq}

Fisher SAM~\citep{kim2022fisher} and BOING (our method) both use a local Fisher ellipsoid to constrain the update of the objective function decision variable, $\cusvector{\inpvars}$ for Fisher SAM and $\cusvector[bm]{\manifoldparameters}$ for BOING. However as an approximation, Fisher SAM uses first-order approximation of the objective function to obtain an optimal update direction~\citep[Eqs.~8--10]{kim2022fisher}. The iterative optimization process is repeated until the stopping criteria is met~\citep[Alg.~1]{kim2022fisher}.

BOING shows that each local non-convex optimization under the stated assumptions of AF on the manifold can be reduced to a 1-D simplex search, which we approximate with a finite sweep. Also, BOING does not require sequential gradient steps for AF optimization, and its candidate scores can be evaluated in parallel using batched computation on GPU.

Algorithm~\ref{alg:fisher_sam_acq} adapts Fisher SAM~\citep{kim2022fisher} to input-space AF optimization using the loss $-\acqf$ and a fixed fitted surrogate. At each BO iteration $\boiteration$, it runs an iterative optimization of the AF until the inner optimization budget $\Optimizeriteration$ is finished or a stopping criteria is met.
Here $\operatorname{diag}$ means the diagonal entries retained as a diagonal matrix and $\TRregularization>0$ is the regularization parameter. $\operatorname{GradientUpdate}$ means the gradient-ascent update routine like in Adam or SGD or momentum based gradient update~\cite{kingma2014adam}. In the implementation, the perturbation is held fixed for the outer gradient.


\begin{algorithm}[H]
    \caption{Fisher-SAM-inspired AF optimization at BO iteration $\boiteration$ from $\Numstartinglocations$ starting locations}
    \label{alg:fisher_sam_acq}
    \KwIn{Surrogate $\surrogatemodel_{\boiteration}$, AF $\acqf$; Input space $\inpvarsset$; starting locations $\{\cusvector{\inpvars}_{\numstartinglocations}^{\mathrm{start}}\}_{\numstartinglocations=1}^{\Numstartinglocations}\subseteq\inpvarsset$; radius $\TRlength\geq0$; optimizer budget $\Optimizeriteration$ per starting location; $\operatorname{GradientUpdate}$ routine}
    \KwOut{Next input location $\cusvector{\inpvars}_{\boiteration+1}$}
    $\inpvarsset_{\boiteration}^{\mathrm{cand}}\leftarrow\varnothing$\;
    \For{$\numstartinglocations\in{1,\dots,\Numstartinglocations}$}{
    $\cusvector{\inpvars}\leftarrow\cusvector{\inpvars}_{\numstartinglocations}^{\mathrm{start}}$; reset the $\operatorname{GradientUpdate}$ state\;
    $\optimizeriteration\leftarrow0$\;
    \While{$\optimizeriteration<\Optimizeriteration$ and stopping criteria is not met}{
    Evaluate the diagonal and trace of $\cusvector{\pullbackFIM}_{\boiteration}(\cusvector{\inpvars})$ using~\eqref{eq:pullback_tensor}\;
    $\cusvector{\pullbackFIM}_{\boiteration}(\cusvector{\inpvars})\leftarrow
        \operatorname{diag}(\cusvector{\pullbackFIM}_{\boiteration}(\cusvector{\inpvars}))
        +\left(\dfrac{\mathrm{tr}(\cusvector{\pullbackFIM}_{\boiteration}(\cusvector{\inpvars}))}{\dims{\inpvars}}
        +\TRregularization\right)\cusmatrix{I}$\;
    $\cusvector[bm]{\inputdisplacement}\leftarrow\cusvector{0}$\;
    \If{$\TRlength>0$ and $\nabla_{\cusvector{\inpvars}}\acqf(\cusvector{\inpvars})\neq\cusvector{0}$}{
        $\cusvector[bm]{\inputdisplacement}\leftarrow
            -\dfrac{\TRlength\,[\cusvector{\pullbackFIM}_{\boiteration}(\cusvector{\inpvars})]^{-1}
                \nabla_{\cusvector{\inpvars}}\acqf(\cusvector{\inpvars})}
            {\sqrt{[\nabla_{\cusvector{\inpvars}}\acqf(\cusvector{\inpvars})]^\top
                    [\cusvector{\pullbackFIM}_{\boiteration}(\cusvector{\inpvars})]^{-1}
                    \nabla_{\cusvector{\inpvars}}\acqf(\cusvector{\inpvars})}}$\;
    }
    $\cusvector{\inpvars}^{\mathrm{pert}}\leftarrow
        \cusvector{\inpvars}
        +\cusvector[bm]{\inputdisplacement}$\;
    $\cusvector{\inpvars}\leftarrow
        \operatorname{GradientUpdate}\!\left(\cusvector{\inpvars},
        \nabla_{\cusvector{\inpvars}}\acqf(\cusvector{\inpvars}^{\mathrm{pert}})\right)$\;
        $\optimizeriteration\leftarrow\optimizeriteration+1$\;
    }
    $\inpvarsset_{\boiteration}^{\mathrm{cand}}\leftarrow\inpvarsset_{\boiteration}^{\mathrm{cand}}\cup\{\cusvector{\inpvars}\}$\;
    }
    \Return $\operatorname*{arg\,max}_{\cusvector{\inpvars}\in\inpvarsset_{\boiteration}^{\mathrm{cand}}}\acqf(\cusvector{\inpvars})$\;
\end{algorithm}

\clearpage
\section{Geometric Background and Optimization Derivations}
\subsection{Quadratic Constraints in Predictive Coordinates}
\label{apx:constraint_choices}

For a given model $\surrogatemodel$ and starting location $\cusvector{\inpvars}_{\numstartinglocations}$, let $\jacobianmap_{\numstartinglocations}$ have full row rank. We use the pseudoinverse $\cusvector[bm]{\inputdisplacement}=\jacobianmap_{\numstartinglocations}^{\dagger}\cusvector[bm]{\manifoldparameterupdate}$.
We require $\TRinputmetric_{\numstartinglocations}$ to be positive definite on this subspace, equivalently $\TRpredictivemetric_{\numstartinglocations}\succ0$.

\paragraph{Fisher constraint.}
For $\TRinputmetric_{\numstartinglocations}=\cusvector{\pullbackFIM}_{\numstartinglocations}
=\jacobianmap_{\numstartinglocations}^{\top}\fishermetric_{\numstartinglocations}\jacobianmap_{\numstartinglocations}$,
full row rank gives $\TRpredictivemetric_{\numstartinglocations}=\fishermetric_{\numstartinglocations}$ and
\begin{equation}
\cusvector[bm]{\inputdisplacement}^{\top}\cusvector{\pullbackFIM}_{\numstartinglocations}\cusvector[bm]{\inputdisplacement}
=\cusvector[bm]{\manifoldparameterupdate}^{\top}\fishermetric_{\numstartinglocations}\cusvector[bm]{\manifoldparameterupdate}.
\label{eq:full_fisher_coordinate_equivalence}
\end{equation}
This is the full-Fisher geometry underlying FITR~\citep[Eq.~10]{fitr2026}.

\paragraph{Input Euclidean constraint.}
For $\TRinputmetric_{\numstartinglocations}=\cusmatrix{I}_{\dims{\inpvars}}$, the lift gives
\begin{equation}
\TRpredictivemetric_{\numstartinglocations}
=(\jacobianmap_{\numstartinglocations}\jacobianmap_{\numstartinglocations}^{\top})^{-1},
\qquad
\|\cusvector[bm]{\inputdisplacement}\|_2^2
=\cusvector[bm]{\manifoldparameterupdate}^{\top}
\TRpredictivemetric_{\numstartinglocations}
\cusvector[bm]{\manifoldparameterupdate}.
\label{eq:input_euclidean_predictive_constraint}
\end{equation}
The Identity variant is therefore Euclidean in input space. Its input metric is location invariant, while its predictive representation depends on the starting Jacobian. Appendices~\ref{apx:scalar_boundary_search} and~\ref{apx:boundary_screening} give the analytical form for simplex update using a univariate GP.

\subsection{Gaussian Predictive Distribution}
\label{apx:proof_gaussian}
The scalar Gaussian specialization used by BOING is recalled from~\citet{amari2016information}.

\begin{corollary}[Pullback FIM for a Gaussian Predictive Distribution]
    \label{cor:gaussian}
    Let the posterior map be continuously differentiable and suppose the predictive distribution is univariate Gaussian,
    $\probability(\processfunction(\cusvector{\inpvars}) \vert \observeddata_{\boiteration})
        = \mathcal{N}\!\bigl(\distmean_{\boiteration, \cusvector{\inpvars}},
        \distcov_{\boiteration,\cusvector{\inpvars}}\bigr)$,
    where $\distmean_{\boiteration, \cusvector{\inpvars}} \in \mathbb{R}$ is the posterior
    mean and $\distcov_{\boiteration,\cusvector{\inpvars}} > 0$ is the posterior variance,
    parameterized by
    $\cusvector[bm]{\manifoldparameters}_{\boiteration,\cusvector{\inpvars}}
        = \bigl(\distmean_{\boiteration, \cusvector{\inpvars}},\distcov_{\boiteration,\cusvector{\inpvars}}\bigr) \in \manifold = \mathbb{R} \times \mathbb{R}_{+}$.
    The Fisher--Rao metric at this point on the predictive distribution manifold is
    \begin{equation}
        \label{eq:fim_gaussian}
        \fishermetric\!\bigl(\cusvector[bm]{\manifoldparameters}_{\boiteration,\cusvector{\inpvars}}\bigr)
        = \mathrm{diag}\!\left(
        \distcov_{\boiteration,\cusvector{\inpvars}}^{-1},\;
        \tfrac{1}{2}\,\distcov_{\boiteration,\cusvector{\inpvars}}^{-2}
        \right),
    \end{equation}
    and the pullback tensor~\eqref{eq:pullback_tensor} reduces to
    \begin{equation}
        \label{eq:pullback_gaussian}
        \cusvector{\pullbackFIM}_{\boiteration}(\cusvector{\inpvars})
        = \frac{\nabla\distmean_{\boiteration, \cusvector{\inpvars}}\,
            \nabla\distmean_{\boiteration, \cusvector{\inpvars}}^\top}
        {\distcov_{\boiteration,\cusvector{\inpvars}}}
        + \frac{\nabla\distcov_{\boiteration,\cusvector{\inpvars}}\,
            \nabla\distcov_{\boiteration,\cusvector{\inpvars}}^\top}
        {2\,\distcov_{\boiteration,\cusvector{\inpvars}}^{2}},
    \end{equation}
    where $\nabla$ denotes the gradient with respect to $\cusvector{\inpvars}$.
\end{corollary}
The first term, $\nabla\distmean_{\boiteration, \cusvector{\inpvars}}\nabla\distmean_{\boiteration, \cusvector{\inpvars}}^\top /\distcov_{\boiteration, \cusvector{\inpvars}}$, is large where the posterior mean changes rapidly relative to uncertainty, so it captures the local exploitation geometry. The second term, $\nabla\distcov_{\boiteration, \cusvector{\inpvars}}\nabla\distcov_{\boiteration, \cusvector{\inpvars}}^\top /(2\distcov_{\boiteration, \cusvector{\inpvars}}^{2})$, is large where the posterior variance changes rapidly, so it captures the local exploration geometry.

Equation~\eqref{eq:fim_gaussian} follows from the Gaussian score moments. Substitution in~\eqref{eq:pullback_tensor} gives~\eqref{eq:pullback_gaussian}.

\subsection{Maximum Lies on the Trust-Region Boundary}
\label{apx:local_fisher_boundary}

For a given starting location and a radius satisfying Proposition~\ref{prop:local_fisher_boundary}, the local problem in~\eqref{eq:local_fisher_acquisition_problem} can be written over input displacements as
\[
    \underset{\cusvector[bm]{\inputdisplacement}\in
      \operatorname{range}(\jacobianmap_{\numstartinglocations}^{\top})}
      {\operatorname{maximize}}\quad
    \acqfdistfunctional\!\left(
      \cusvector[bm]{\manifoldparameters}_{\numstartinglocations}
      +\jacobianmap_{\numstartinglocations}
       \cusvector[bm]{\inputdisplacement}\right),
    \qquad
    \cusvector[bm]{\inputdisplacement}^{\top}
      \TRinputmetric_{\numstartinglocations}
      \cusvector[bm]{\inputdisplacement}
    \leq\TRlength^2.
\]
\begin{proof}
The predictive ellipsoid is compact and lies in the valid neighborhood from Assumption~\ref{ass:monotonicity_acqf}, so a maximum exists.
Suppose that $\cusvector[bm]{\inputdisplacement}_{\numstartinglocations}^{\star}(\TRlength)$ lies in the relative interior of the trust region. Then there exists an $\epsilon$-ball, with $\epsilon>0$, around it in $\operatorname{range}(\jacobianmap_{\numstartinglocations}^{\top})$ that remains feasible. 
Full row rank makes the restriction of $\jacobianmap_{\numstartinglocations}$ to $\operatorname{range}(\jacobianmap_{\numstartinglocations}^{\top})$ a bijection onto the predictive space. The image of this ball therefore contains a predictive neighbourhood around the current predictive update.
Assumption~\ref{ass:monotonicity_acqf} gives a sufficiently small positive predictive increment in this neighbourhood and therefore a feasible displacement $\cusvector[bm]{\inputdisplacement}'$ with
\[
    \acqfdistfunctional\!\left(
      \cusvector[bm]{\manifoldparameters}_{\numstartinglocations}
      +\jacobianmap_{\numstartinglocations}
       \cusvector[bm]{\inputdisplacement}'\right)
    >
    \acqfdistfunctional\!\left(
      \cusvector[bm]{\manifoldparameters}_{\numstartinglocations}
      +\jacobianmap_{\numstartinglocations}
       \cusvector[bm]{\inputdisplacement}_{\numstartinglocations}^{\star}(\TRlength)\right).
\]
This contradicts that $\cusvector[bm]{\inputdisplacement}_{\numstartinglocations}^{\star}(\TRlength)$ is optimal. Hence the optima must lie on the boundary of the quadratic constraint as
\[
    \bigl(\cusvector[bm]{\inputdisplacement}_{\numstartinglocations}^{\star}(\TRlength)\bigr)^\top
    \TRinputmetric_{\numstartinglocations}
    \cusvector[bm]{\inputdisplacement}_{\numstartinglocations}^{\star}(\TRlength)
    =\TRlength^2.
\]
\end{proof}

\subsection{KKT Characterization of the Nonlinear Trust-Region Problem}
\label{apx:nonlinear_fisher_kkt}

For a given starting predictive parameter
$\cusvector[bm]{\manifoldparameters}_{\numstartinglocations}$ and
a radius satisfying Proposition~\ref{prop:local_fisher_boundary},
Assumption~\ref{ass:monotonicity_acqf} keeps this ellipsoid inside
$\manifold$.
Assumption~\ref{ass:starting_jacobian_rank} makes
$\operatorname{range}(\jacobianmap_{\numstartinglocations})$
the full predictive parameter space. The Lagrangian of the nonlinear local
problem is
\begin{equation}
    \mathcal{L}\!\left(
      \cusvector[bm]{\manifoldparameterupdate},\lagrangiandual\right)=
      \acqfdistfunctional\!\left(
      \cusvector[bm]{\manifoldparameters}_{\numstartinglocations}
      +\cusvector[bm]{\manifoldparameterupdate}\right)-
      \lagrangiandual\!\left(
      \cusvector[bm]{\manifoldparameterupdate}^{\top}
      \TRpredictivemetric_{\numstartinglocations}
      \cusvector[bm]{\manifoldparameterupdate}
      -\TRlength^2\right).
    \label{eq:apx_nonlinear_fisher_lagrangian}
\end{equation}
Since $\TRpredictivemetric_{\numstartinglocations}\succ0$ and
$\TRlength>0$, the gradient of the active constraint is nonzero. Every
constrained maximizer therefore satisfies the KKT conditions~\citep{boyd2004convex}
\begin{align}
    &\nabla_{\cusvector[bm]{\manifoldparameters}}
      \acqfdistfunctional\!\left(
      \cusvector[bm]{\manifoldparameters}^{\star}_{\numstartinglocations}
      (\TRlength)\right)
      -2\lagrangiandual_{\numstartinglocations}^{\star}(\TRlength)
      \TRpredictivemetric_{\numstartinglocations}
      \cusvector[bm]{\manifoldparameterupdate}^{\star}_{\numstartinglocations}
      (\TRlength)
      =\cusvector{0},
      &&\text{stationarity},
      \label{eq:apx_nonlinear_kkt_stationarity}\\
    &\left(
      \cusvector[bm]{\manifoldparameterupdate}^{\star}_{\numstartinglocations}
      (\TRlength)\right)^{\top}
      \TRpredictivemetric_{\numstartinglocations}
      \cusvector[bm]{\manifoldparameterupdate}^{\star}_{\numstartinglocations}
      (\TRlength)-\TRlength^2\leq0,
      &&\text{primal feasibility},
      \label{eq:apx_nonlinear_kkt_primal}\\
    &\lagrangiandual_{\numstartinglocations}^{\star}(\TRlength)
      \geq0,
      &&\text{dual feasibility},
      \label{eq:apx_nonlinear_kkt_dual}\\
    &\lagrangiandual_{\numstartinglocations}^{\star}(\TRlength)
      \left[
      \left(
      \cusvector[bm]{\manifoldparameterupdate}^{\star}_{\numstartinglocations}
      (\TRlength)\right)^{\top}
      \TRpredictivemetric_{\numstartinglocations}
      \cusvector[bm]{\manifoldparameterupdate}^{\star}_{\numstartinglocations}
      (\TRlength)-\TRlength^2
      \right]=0,
      &&\text{complementary slackness}.
      \label{eq:apx_nonlinear_kkt_slackness}
\end{align}
Proposition~\ref{prop:local_fisher_boundary} makes the primal constraint active.
Assumption~\ref{ass:monotonicity_acqf} makes the predictive acquisition
gradient nonzero. Stationarity then gives
$\lagrangiandual_{\numstartinglocations}^{\star}(\TRlength)>0$
and
\begin{align}
    \cusvector[bm]{\manifoldparameterupdate}^{\star}_{\numstartinglocations}
    (\TRlength)
    &=
    \frac{1}{
      2\lagrangiandual_{\numstartinglocations}^{\star}(\TRlength)}
    \TRpredictivemetric_{\numstartinglocations}^{-1}
    \nabla_{\cusvector[bm]{\manifoldparameters}}
    \acqfdistfunctional\!\left(
      \cusvector[bm]{\manifoldparameters}^{\star}_{\numstartinglocations}
      (\TRlength)\right),
    \label{eq:apx_nonlinear_stationary_update}\\
    \lagrangiandual_{\numstartinglocations}^{\star}(\TRlength)
    &=
    \frac{1}{2\TRlength}
    \sqrt{
      \left[
      \nabla_{\cusvector[bm]{\manifoldparameters}}
      \acqfdistfunctional\!\left(
      \cusvector[bm]{\manifoldparameters}^{\star}_{\numstartinglocations}
      (\TRlength)\right)\right]^{\top}
      \TRpredictivemetric_{\numstartinglocations}^{-1}
      \nabla_{\cusvector[bm]{\manifoldparameters}}
      \acqfdistfunctional\!\left(
      \cusvector[bm]{\manifoldparameters}^{\star}_{\numstartinglocations}
      (\TRlength)\right)}.
    \label{eq:apx_nonlinear_optimal_multiplier}
\end{align}
Substitution gives~\eqref{eq:nonlinear_fisher_kkt}.
The gradient on the right is evaluated at the unknown optimum. This is an
implicit necessary condition for the nonlinear problem, rather than a
closed-form solution obtained from the starting gradient.

\subsection{Linearized Acquisition Alternative}
\label{apx:linearized_fisher_lagrangian}

For a given starting predictive parameter
$\cusvector[bm]{\manifoldparameters}_{\numstartinglocations}=\manifoldmap_{\boiteration}(\cusvector{\inpvars}_{\numstartinglocations})$, Assumption~\ref{ass:monotonicity_acqf} ensures that its predictive acquisition gradient is nonzero. The first-order
approximation of the objective function in~\eqref{eq:local_fisher_acquisition_problem}
is 
\begin{equation}
\label{eq:linearized_problem}
\acqfdistfunctional\!\left(
      \cusvector[bm]{\manifoldparameters}_{\numstartinglocations}
      +\cusvector[bm]{\manifoldparameterupdate}\right)\approx
      \acqfdistfunctional\!\left(
      \cusvector[bm]{\manifoldparameters}_{\numstartinglocations}
      \right)
      +
      \left[
      \nabla_{\cusvector[bm]{\manifoldparameters}}
      \acqfdistfunctional\!\left(
      \cusvector[bm]{\manifoldparameters}_{\numstartinglocations}
      \right)\right]^{\top}
      \cusvector[bm]{\manifoldparameterupdate}.   
\end{equation}
Assumption~\ref{ass:starting_jacobian_rank} makes the reachable predictive
space full, so the range constraint does not change this linearized problem.
Replacing the AF in~\eqref{eq:apx_nonlinear_fisher_lagrangian} by~\eqref{eq:linearized_problem} and differentiating
with respect to $\cusvector[bm]{\manifoldparameterupdate}$ gives the stationarity condition
\begin{equation}
    \nabla_{\cusvector[bm]{\manifoldparameters}}
    \acqfdistfunctional\!\left(
      \cusvector[bm]{\manifoldparameters}_{\numstartinglocations}
    \right)
    -2\lagrangiandual
    \TRpredictivemetric_{\numstartinglocations}
    \cusvector[bm]{\manifoldparameterupdate}
    =\cusvector{0},
    \label{eq:apx_linearized_stationarity}
\end{equation}
For $\lagrangiandual>0$, the maximizing update of the Lagrangian is
\begin{equation}
    \cusvector[bm]{\manifoldparameterupdate}
    =\frac{1}{2\lagrangiandual}
    \TRpredictivemetric_{\numstartinglocations}^{-1}
    \nabla_{\cusvector[bm]{\manifoldparameters}}
    \acqfdistfunctional\!\left(
      \cusvector[bm]{\manifoldparameters}_{\numstartinglocations}
    \right).
    \label{eq:apx_linearized_stationary_update}
\end{equation}
Substituting~\eqref{eq:apx_linearized_stationary_update} into the active constraint gives the optimal update for the linearized problem as
\begin{equation}
    \cusvector[bm]{\manifoldparameterupdate}_{\mathrm{lin}}^\star(\TRlength)
    =
    \frac{
      \TRlength\,
      \TRpredictivemetric_{\numstartinglocations}^{-1}
      \nabla_{\cusvector[bm]{\manifoldparameters}}
      \acqfdistfunctional\!\left(
      \cusvector[bm]{\manifoldparameters}_{\numstartinglocations}
      \right)}{
      \sqrt{
      \left[
      \nabla_{\cusvector[bm]{\manifoldparameters}}
      \acqfdistfunctional\!\left(
      \cusvector[bm]{\manifoldparameters}_{\numstartinglocations}
      \right)\right]^{\top}
      \TRpredictivemetric_{\numstartinglocations}^{-1}
      \nabla_{\cusvector[bm]{\manifoldparameters}}
      \acqfdistfunctional\!\left(
      \cusvector[bm]{\manifoldparameters}_{\numstartinglocations}
      \right)}}.
    \label{eq:apx_linearized_optimal_update}
\end{equation}
Equation~\eqref{eq:apx_linearized_optimal_update} is the normalized
steepest-ascent direction for a quadratic norm~\citep[Sec.~9.4.1]{boyd2004convex}.
For $\TRpredictivemetric_{\numstartinglocations}=\fishermetric_{\numstartinglocations}$, the same linearization and Lagrangian calculation is used by Fisher
SAM~\citep[Eqs.~8--10]{kim2022fisher}. It uses the gradient at the starting
predictive parameter and is not used by the proposed simplex sweep.

\subsection{Geometric Derivation of the Simplex Update}
\label{apx:scalar_boundary_search}

For a given starting predictive state
$\cusvector[bm]{\manifoldparameters}=(\distmean,\distcov)^\top \in \manifold$, we use a symmetric constraint matrix $\TRpredictivemetric\succ0$ under the conditions of Proposition~\ref{prop:local_fisher_boundary}.
For the ease of notation we avoid the indices $(\boiteration,\numstartinglocations)$.
Equation~\eqref{eq:normalized_predictive_normal} places every normalized
acquisition gradient in the monotonic neighbourhood $0<\TRlength<\TRlength^{\mathrm{loc}}$ on the 1-D simplex. At an optimum, the KKT conditions~\eqref{eq:nonlinear_fisher_kkt}
show that the gradient is parallel to the normal of the constraint. Since the optimum in~\eqref{eq:nonlinear_fisher_kkt} is rather implicit and we are able to show that the normalized gradient at the optimum lies somewhere on the 1-D simplex, a simple search over the $\sweepweight\in[0,1]$ and finding the maxima of $\acqfdistfunctional(\cusvector[bm]{\manifoldparameters} + \cusvector[bm]{\manifoldparameterupdate}(\TRlength, \sweepweight))$ as mentioned in~\eqref{eq:simplex_opt_formulation} and~\eqref{eq:simplex_predictive_parameterization} can give us the optimal $\cusvector[bm]{\manifoldparameterupdate}^{\star}$.

The update $\cusvector[bm]{\manifoldparameterupdate}(\TRlength, \sweepweight)$ from the center $\cusvector[bm]{\manifoldparameters}$ such that $\cusvector[bm]{\manifoldparameterupdate}(\TRlength, \sweepweight)$ is on the ellipse $\cusvector[bm]{\manifoldparameterupdate}^{\top}\TRpredictivemetric\cusvector[bm]{\manifoldparameterupdate}-\TRlength^2=0$ can be calculated by finding the normal direction for each $\sweepweight\in[0,1]$ and finding the corresponding boundary point.
The constraint normal is $\nabla_{\cusvector[bm]{\manifoldparameterupdate}}
    \left(
        \cusvector[bm]{\manifoldparameterupdate}^{\top}
        \TRpredictivemetric
        \cusvector[bm]{\manifoldparameterupdate}-\TRlength^2
    \right)
    =
    2\TRpredictivemetric\cusvector[bm]{\manifoldparameterupdate}$. Requiring it to
point along the chosen direction gives
\begin{equation}
    \label{eq:apx_chosen_normal_direction}
    \begin{aligned}
        \TRpredictivemetric\cusvector[bm]{\manifoldparameterupdate}
        &=\ellipsenormalscale
        \begin{bmatrix}\sweepweight\\1-\sweepweight\end{bmatrix},
        \qquad\ellipsenormalscale>0,\\
        \cusvector[bm]{\manifoldparameterupdate}
        &=\ellipsenormalscale\TRpredictivemetric^{-1}
        \begin{bmatrix}\sweepweight\\1-\sweepweight\end{bmatrix}.
    \end{aligned}
\end{equation}
Here $\ellipsenormalscale$ is a positive proportionality constant for the given radius.
Substituting~\eqref{eq:apx_chosen_normal_direction} into the constraint equation yields
\begin{align}
  \label{eq:apx_ellipse_constant}
    \TRlength^2
        &=\ellipsenormalscale^2
        \begin{bmatrix}\sweepweight&1-\sweepweight\end{bmatrix}
        \TRpredictivemetric^{-1}
        \begin{bmatrix}\sweepweight\\1-\sweepweight\end{bmatrix},\\
    \implies\ellipsenormalscale
    &=\frac{\TRlength}{\sqrt{
        \begin{bmatrix}\sweepweight&1-\sweepweight\end{bmatrix}
        \TRpredictivemetric^{-1}
        \begin{bmatrix}\sweepweight\\1-\sweepweight\end{bmatrix}}}.
\end{align}
Substituting~\eqref{eq:apx_ellipse_constant} into~\eqref{eq:apx_chosen_normal_direction} gives the update in~\eqref{eq:simplex_predictive_parameterization}.
Since $\TRpredictivemetric$ is positive definite, the denominator is strictly positive for every
$\sweepweight\in[0,1]$. Equation~\ref{eq:simplex_predictive_parameterization} gives the unique boundary point for the chosen constraint normal. Equivalently it can also be explained using support function where~\eqref{eq:simplex_predictive_parameterization} is the point maximizing
$[\sweepweight,1-\sweepweight]\cusvector[bm]{\manifoldparameterupdate}$ with the constraint ellipse as the boundary~\citep[Example~3.7]{boyd2004convex}. The AF $\acqfdistfunctional$ is then evaluated at these points and the maximizing update from~\eqref{eq:simplex_opt_formulation} and~\eqref{eq:simplex_predictive_parameterization} is the optimizer for $\acqfdistfunctional$ as well; without linearizing the AF within the ellipse constraint. A finite grid approximates this continuous search.

\clearpage
\section{Implementation Details}
\subsection{$\mathrm{BOING\text{-}L}$ and $\mathrm{BOING\text{-}H}$}
\label{apx:BOING_configs}

The starting locations in Algorithm~\ref{alg:BOING} combine perturbations around so far top performing observed inputs and uniformly sampled inputs. We propose $\mathrm{BOING\text{-}L}$ and $\mathrm{BOING\text{-}H}$, which differ in the way perturbed starting locations as created. We use a $50\%-50\%$ mix of the pertrubed location and uniformly sampled locations from $\inpvarsset$, as proposed by RAASP~\citep{papenmeier2025understanding,eriksson2019scalable}. The leading $1$ in the starting-location count in Table~\ref{tab:BOING_settings} is the best observed input so far.

$\mathrm{BOING\text{-}H}$ uses BoTorch's default RAASP perturbation~\citep{balandat2020botorch}. Adam, FSAM, and L-BFGS draw initial candidates from this same starting-location distribution and select their restart points from that pool. However we propose a different perturbation configuration for $\mathrm{BOING\text{-}L}$ since the perturbations used in $\mathrm{BOING\text{-}H}$ are very small, it can lead to suboptimal behaviour in low input dimensions $\dims{\inpvars}$. The implementation uses $\NumSweepPoints$ uniformly spaced coefficients $\sweepweight\in[0,1]$ to approximate the local search in~\eqref{eq:simplex_opt_formulation}; numerical coordinate details are given in Appendix~\ref{apx:boundary_screening}.

\begin{table}[htbp]
    \centering
    \small
    \caption{Starting-location and search settings for $\mathrm{BOING\text{-}L}$ and $\mathrm{BOING\text{-}H}$. Each radius is the multiplier times the mean fitted lengthscale, as in~\eqref{eq:sweep_radius_calibration}.}
    \label{tab:BOING_settings}
    \renewcommand{\arraystretch}{1.18}
    \begin{tabularx}{\textwidth}{
        >{\raggedright\arraybackslash}p{0.45\textwidth}
        >{\raggedright\arraybackslash}X
        >{\raggedright\arraybackslash}X}
        \toprule
        Setting & $\mathrm{BOING\text{-}L}$ & $\mathrm{BOING\text{-}H}$\\
        \midrule
        Number of starting locations $\Numstartinglocations$ at BO iteration $\boiteration$
            & $1+\min(256,\allowbreak\max(16,\allowbreak\lceil|\observeddata_{\boiteration}|/4\rceil))$ & $1+\min(256,\allowbreak\max(16,\allowbreak\lceil|\observeddata_{\boiteration}|/4\rceil))$\\
        Pertrubed to uniform mixing & $50\%-50\%$ &$50\%-50\%$\\
        Top performing input locations  & Best $20\%$ & Best $5\%$\\
        Coordinate perturbation rule & $20\%\text{ of }\dims{\inpvars}$ & $\min(20/\dims{\inpvars},1)$\\
        Perturbation scale & $0.5\lengthscale_j$ (lengthscale of the selected dimension) & $0.001$\\
        Radius multipliers $\multipleconst\in\RadiusMultiplierGridSet$
            & $(0.05,\,0.1,\,0.2,\,0.3,\allowbreak\,0.4,\,0.5,\,0.8,\allowbreak\,1.0)$
            & $(0.05,\,0.1,\,0.2,\,0.3,\allowbreak\,0.4,\,0.5,\,0.8,\allowbreak\,1.0)$\\
        Number of search points on 1-D simplex $\NumSweepPoints$ & 32 &32\\
        Maximum batch size for posterior evaluation & 512 & 512\\
        \bottomrule
    \end{tabularx}
\end{table}

\subsection{BOING Algorithm for a Univariate GP: Implementation}
\label{apx:boundary_screening}

Algorithm~\ref{alg:BOING} uses the finite grids $\RadiusMultiplierGridSet$ and $\SweepGridSet$ given in Table~\ref{tab:BOING_settings}. For each radius multiplier $\multipleconst$, the constraint radius is
\begin{equation}
    \label{eq:sweep_radius_calibration}
    \TRlength_{\boiteration}(\multipleconst)
    :=\multipleconst\overline{\lengthscale}_{\boiteration},
    \qquad \multipleconst\in\RadiusMultiplierGridSet.
\end{equation}
For the univariate Gaussian predictive parameter $\cusvector[bm]{\manifoldparameters}_{\numstartinglocations}=(\distmean_{\numstartinglocations},\distcov_{\numstartinglocations})^\top$, we use the generic update in~\eqref{eq:simplex_predictive_parameterization}. The two choices of $\TRpredictivemetric_{\numstartinglocations}$ are given in Appendix~\ref{apx:constraint_choices}.

\paragraph{Fisher constraint.}
For $\TRpredictivemetric_{\numstartinglocations}=\fishermetric_{\numstartinglocations}=\operatorname{diag}(\distcov_{\numstartinglocations}^{-1},(2\distcov_{\numstartinglocations}^{2})^{-1})$, substitution into~\eqref{eq:simplex_predictive_parameterization} gives the predictive update in variance coordinates,
\begin{equation}
    \label{eq:expanded_gaussian_predictive_update}
    \cusvector[bm]{\manifoldparameterupdate}_{\numstartinglocations}
    (\TRlength,\sweepweight)
    =
    \frac{\TRlength}
    {\sqrt{
        \distcov_{\numstartinglocations}\sweepweight^2
        +2\distcov_{\numstartinglocations}^{2}(1-\sweepweight)^2}}
    \begin{bmatrix}
        \distcov_{\numstartinglocations}\sweepweight\\
        2\distcov_{\numstartinglocations}^{2}(1-\sweepweight)
    \end{bmatrix}.
\end{equation}
The update uses only $\distcov_{\numstartinglocations}$, $\TRlength$, and $\sweepweight$, without forming a Fisher matrix.

\paragraph{Input Euclidean constraint.}
For $\TRinputmetric_{\numstartinglocations}=\cusmatrix{I}_{\dims{\inpvars}}$, the predictive matrix is $\TRpredictivemetric_{\numstartinglocations}=(\jacobianmap_{\numstartinglocations}\jacobianmap_{\numstartinglocations}^{\top})^{-1}$. Substitution into~\eqref{eq:simplex_predictive_parameterization} and~\eqref{eq:theta_update_pullback} gives the input step
\begin{equation}
    \label{eq:expanded_euclidean_input_update}
    \cusvector[bm]{\inputdisplacement}_{\numstartinglocations}(\TRlength,\sweepweight)
    =\frac{\TRlength\,\jacobianmap_{\numstartinglocations}^{\top}\cusvector[bm]{\Sweepweight}}
    {\sqrt{\cusvector[bm]{\Sweepweight}^{\top}\jacobianmap_{\numstartinglocations}\jacobianmap_{\numstartinglocations}^{\top}\cusvector[bm]{\Sweepweight}}},
    \qquad \cusvector[bm]{\Sweepweight}=(\sweepweight,1-\sweepweight)^{\top}.
\end{equation}

\paragraph{Candidate selection.}
In the ideal coordinate scheme of Algorithm~\ref{alg:BOING}, each $\sweepweight$ directly gives the updated predictive parameter in~\eqref{eq:simplex_predictive_parameterization}. We evaluate $\acqfdistfunctional$ directly at the $\NumSweepPoints$ predictive parameters and~\eqref{eq:simplex_opt_formulation} can then be approximated by a grid search as
\begin{equation}
    \label{eq:implementation_predictive_argmax}
    \sweepweight^{\star}_{\numstartinglocations,\multipleconst}
    \in\operatorname*{arg\,max}_{
        \sweepweight\in\SweepGridSet}
    \acqfdistfunctional\!\left(
        \cusvector[bm]{\manifoldparameters}_{\numstartinglocations}
        \!\left(\TRlength_{\boiteration}(\multipleconst),
        \sweepweight\right)
    \right).
\end{equation}
For LogEI and GIBBON, this evaluates the AF on the two-dimensional predictive manifold using grid search on 1-D line and does not require a GP posterior evaluation for every grid point. This reduces the optimization of AF in $\dims{\inpvars}$ space to 1-D space for a given constraint radius $\TRlength$. However, we still need sweep over many radii.

In this formulation, only the best sampled predictive update at each radius from each location $\numstartinglocations$ is retained for AF evaluation using the expensive model posterior. Under Assumption~\ref{ass:starting_jacobian_rank}, the pseudoinverse used in~\eqref{eq:theta_update_pullback} is
\begin{align}
    \jacobianmap_{\numstartinglocations}^{\dagger}
    &=\jacobianmap_{\numstartinglocations}^{\top}
      (\jacobianmap_{\numstartinglocations}
       \jacobianmap_{\numstartinglocations}^{\top})^{-1},
       \notag\\
    \jacobianmap_{\numstartinglocations}
    \jacobianmap_{\numstartinglocations}^{\top}
    &=
    \begin{bmatrix}
        \|\nabla_{\cusvector{\inpvars}}\distmean_{\numstartinglocations}\|_2^2
        &
        \nabla_{\cusvector{\inpvars}}\distmean_{\numstartinglocations}^{\top}
        \nabla_{\cusvector{\inpvars}}\distcov_{\numstartinglocations}\\
        \nabla_{\cusvector{\inpvars}}\distcov_{\numstartinglocations}^{\top}
        \nabla_{\cusvector{\inpvars}}\distmean_{\numstartinglocations}
        &
        \|\nabla_{\cusvector{\inpvars}}\distcov_{\numstartinglocations}\|_2^2
    \end{bmatrix}.
    \label{eq:expanded_jacobian_pseudoinverse}
\end{align}
Using this expanded form in~\eqref{eq:theta_update_pullback}, the input displacement is obtained from the maximizing predictive update. The candidate set in~\eqref{eq:local_candidate_set} includes the original starts and the retained input candidates over all radii. The GP posterior is evaluated at $\inpvarsset^{\mathrm{cand}}$ in GPU batches, and the next input is selected using the final argmax in~\eqref{eq:local_candidate_set}.

The implementation uses normalized mean and standard-deviation gradients, giving a generally nonuniform grid of the theoretical normal weight $\sweepweight$. MES evaluates the full candidate grid. Jitter can be added to the matrix solves for numerical stability.

The pseudoinverse gives a local first-order realization of the selected predictive update. The exact posterior evaluation in~\eqref{eq:local_candidate_set} scores the retained candidates using the true GP posterior. If a candidate is outside the bounds of $\inpvarsset$, the respective dimensions are clipped to their input bounds. Figure~\ref{fig:radius_pullback_diagnostic_approx} illustrates this effect without clipping: a larger predicted AF need not give a larger AF at the mapped input using true posterior map $\manifoldmap_{\boiteration}$.

\subsection{Time and Memory Usage Comparison}
\label{apx:main_runtime_comparison}

\begin{table}[!htbp]
    \centering
    \footnotesize
    \setlength{\tabcolsep}{3pt}
    \caption{Mean AF optimization time per BO iteration (seconds) / total BO time (minutes); lower is better. The final column gives the speedup factor of $\mathrm{BOING}$ over L-BFGS ($\times$, higher is better).
    }
    \label{tab:main_runtime_speedup}
    \begin{tabular}{@{}ccccccc@{}}
        \toprule
        Problem      & Adam             & L-BFGS           & FisherSAM        & Uniform         & $\mathrm{BOING}$        & \shortstack{$\mathrm{BOING}$ speedup \\over L-BFGS}\\
        \midrule
        \rowcolor{black!5}
        \multicolumn{7}{c}{\textit{LogEI}}                                                                                                                       \\
        LunarLander  & $1.90\,/\,36$    & $2.35\,/\,39$    & $0.84\,/\,31$    & $0.20\,/\,28$   & $\mathbf{0.09\,/\,27}$  & $\mathbf{26\,/\,1.4}$                \\
        RobotPushing & $1.91\,/\,42$    & $3.08\,/\,48$    & $0.83\,/\,37$    & $0.22\,/\,34$   & $\mathbf{0.12\,/\,33}$  & $\mathbf{26\,/\,1.5}$                \\
        Swimming     & $2.69\,/\,53$    & $2.34\,/\,51$    & $1.06\,/\,45$    & $0.21\,/\,41$   & $\mathbf{0.13\,/\,40}$  & $\mathbf{18\,/\,1.3}$                \\
        Hopper       & $3.97\,/\,89$    & $4.95\,/\,94$    & $1.15\,/\,75$    & $0.25\,/\,71$   & $\mathbf{0.13\,/\,70}$  & $\mathbf{38\,/\,1.3}$                \\
        Rover        & $6.64\,/\,113$   & $3.75\,/\,99$    & $1.03\,/\,85$    & $0.30\,/\,81$   & $\mathbf{0.15\,/\,81}$  & $\mathbf{25\,/\,1.2}$                \\
        HalfCheetah  & $6.32\,/\,885$   & $6.31\,/\,885$   & $3.17\,/\,846$   & $1.21\,/\,822$  & $\mathbf{0.24\,/\,809}$ & $\mathbf{27\,/\,1.1}$                \\
        MOPTA08      & $7.36\,/\,231$   & $7.73\,/\,236$   & $3.57\,/\,184$   & $1.40\,/\,157$  & $\mathbf{0.23\,/\,142}$ & $\mathbf{34\,/\,1.7}$                \\
        LassoDNA     & $17.94\,/\,523$  & $15.39\,/\,491$  & $4.95\,/\,360$   & $3.80\,/\,346$  & $\mathbf{0.40\,/\,303}$ & $\mathbf{39\,/\,1.6}$                \\
        SVM          & $18.91\,/\,391$  & $14.31\,/\,315$  & $4.87\,/\,157$   & $7.95\,/\,209$  & $\mathbf{0.41\,/\,83}$  & $\mathbf{35\,/\,3.8}$                \\
        Ant          & $83.93\,/\,1680$ & $70.34\,/\,1453$ & $1.80\,/\,311$   & $9.33\,/\,436$  & $\mathbf{0.55\,/\,290}$ & $\mathbf{129\,/\,5.0}$               \\
        \midrule
        \rowcolor{black!5}
        \multicolumn{7}{c}{\textit{GIBBON}}                                                                                                                      \\
        LunarLander  & $4.68\,/\,53$    & $3.34\,/\,47$    & $7.57\,/\,68$    & $0.42\,/\,32$   & $\mathbf{0.11\,/\,30}$  & $\mathbf{30\,/\,1.5}$                \\
        RobotPushing & $3.64\,/\,56$    & $3.95\,/\,57$    & $1.87\,/\,47$    & $0.52\,/\,40$   & $\mathbf{0.13\,/\,38}$  & $\mathbf{32\,/\,1.5}$                \\
        Swimming     & $4.12\,/\,66$    & $3.70\,/\,64$    & $8.64\,/\,89$    & $0.42\,/\,47$   & $\mathbf{0.13\,/\,46}$  & $\mathbf{28\,/\,1.4}$                \\
        Hopper       & $5.35\,/\,90$    & $6.37\,/\,95$    & $17.58\,/\,151$  & $0.57\,/\,66$   & $\mathbf{0.12\,/\,64}$  & $\mathbf{51\,/\,1.5}$                \\
        Rover        & $8.01\,/\,115$   & $7.06\,/\,110$   & $3.79\,/\,94$    & $0.76\,/\,79$   & $\mathbf{0.14\,/\,76}$  & $\mathbf{50\,/\,1.5}$                \\
        HalfCheetah  & $9.10\,/\,919$   & $9.68\,/\,926$   & $5.21\,/\,870$   & $4.80\,/\,865$  & $\mathbf{0.25\,/\,808}$ & $\mathbf{39\,/\,1.2}$                \\
        MOPTA08      & $2.32\,/\,188$   & $4.03\,/\,210$   & $65.37\,/\,976$  & $5.33\,/\,226$  & $\mathbf{0.23\,/\,162}$ & $\mathbf{18\,/\,1.3}$                \\
        LassoDNA     & $25.27\,/\,537$  & $24.28\,/\,524$  & $24.67\,/\,529$  & $5.08\,/\,284$  & $\mathbf{0.16\,/\,223}$ & $\mathbf{156\,/\,2.4}$               \\
        SVM          & $10.68\,/\,261$  & $10.30\,/\,255$  & $58.84\,/\,1064$ & $17.25\,/\,371$ & $\mathbf{0.24\,/\,87}$  & $\mathbf{43\,/\,2.9}$                \\
        Ant          & $49.95\,/\,976$  & $48.14\,/\,945$  & $2.78\,/\,189$   & $20.09\,/\,478$ & $\mathbf{0.39\,/\,150}$ & $\mathbf{123\,/\,6.3}$               \\
        \bottomrule
    \end{tabular}
\end{table}

Timing results are reported over 15 independent trials per configuration. Table~\ref{tab:main_runtime_acq_times} gives the mean and sample standard deviation of the computation time for AF optimization for one BO iteration. Table~\ref{tab:main_runtime_adjusted_times} adds the same minimum model-fitting and benchmark-evaluation time for each problem and AF to the recorded AF time of every run. The timing tables use $\mathrm{BOING\text{-}L}$ for the first five problems and $\mathrm{BOING\text{-}H}$ for the others, reported under $\mathrm{BOING}$.
\paragraph{Memory usage.}
Tables~\ref{tab:memory_allocated} and~\ref{tab:memory_reserved} report the mean and sample standard deviation of each run's maximum recorded BO-iteration peak. Counters reset before GP fitting and are read after objective evaluation. Allocated memory covers live PyTorch tensors; reserved memory also includes reusable allocator blocks~\citep{pytorchCudaMemory}. These process counters exclude other jobs' allocations. Their measurement window spans all BO phases rather than AF optimization alone. We use the same BOING variants as in the timing tables.

\begin{figure}[p]
    \centering
    \includegraphics[width=0.9\linewidth]{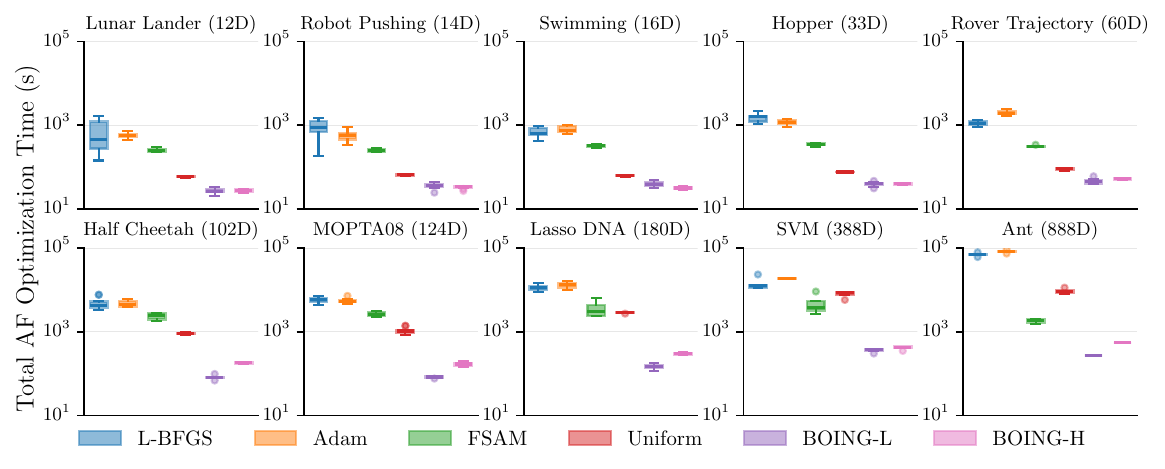}
    \caption{Total AF optimization time per BO run with LogEI.}
    \label{fig:af_total_time_logei}
\end{figure}

\begin{figure}[h]
    \centering
    \includegraphics[width=\linewidth]{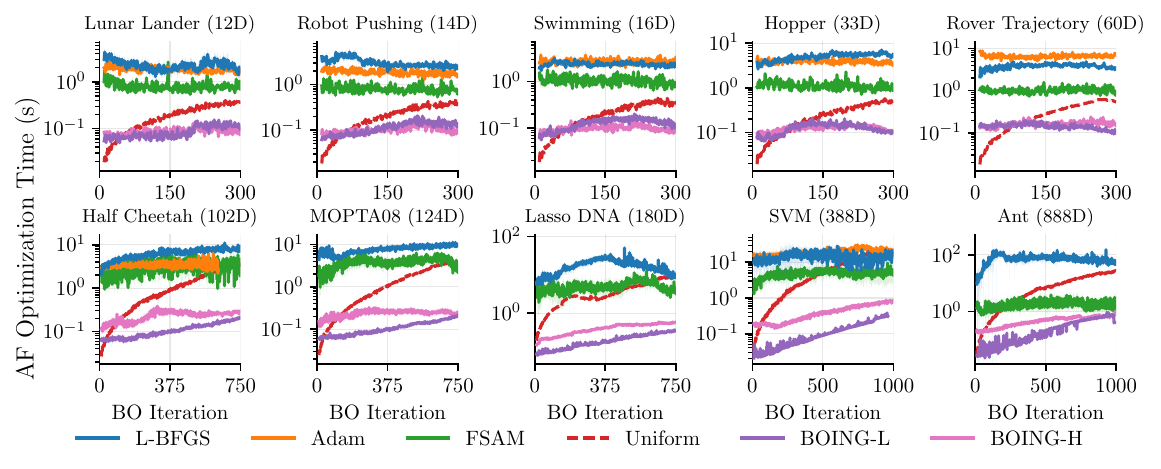}
    \caption{LogEI AF optimization time (seconds) during BO for different benchmarks. Lower is better.}
    \label{fig:af_opt_time_loegi}
\end{figure}

\begin{figure}[p]
    \centering
    \includegraphics[width=0.9\linewidth]{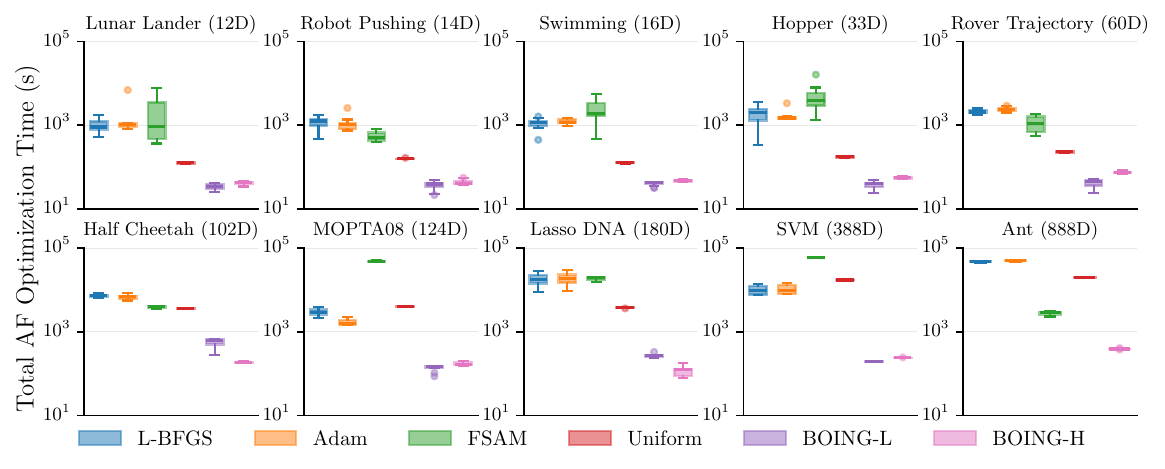}
    \caption{Total AF optimization time per BO run with GIBBON.}
    \label{fig:af_total_time_gibbon}
\end{figure}

\begin{figure}[h]
    \centering
    \includegraphics[width=\linewidth]{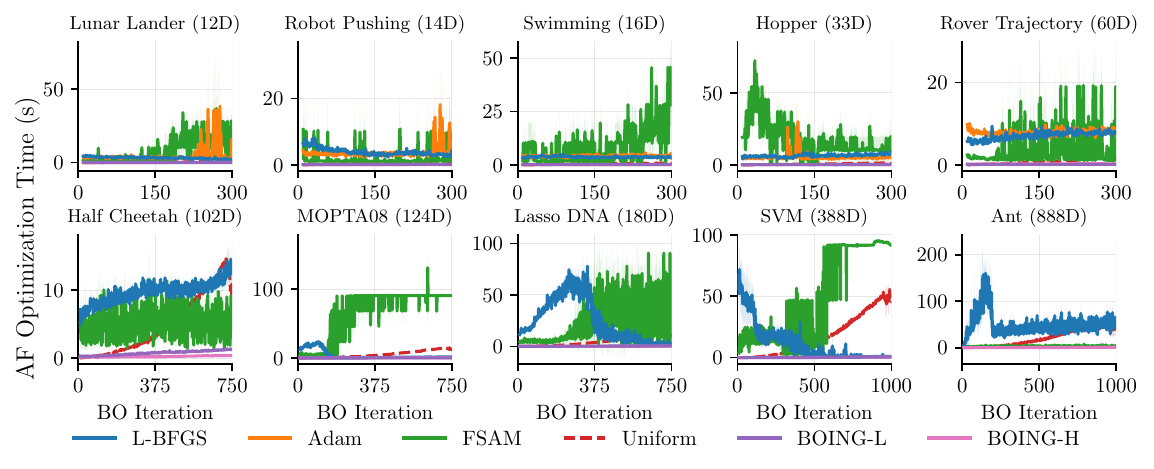}
    \caption{Gibbon AF optimization time (seconds) during BO for different benchmarks. Lower is better.}
    \label{fig:af_opt_time_gibbon}
\end{figure}

\begin{table}[p]
    \centering
    \footnotesize
    \setlength{\tabcolsep}{4pt}
    \caption{AF optimization time in seconds per BO iteration, reported as mean and sample standard deviation across runs.}
    \label{tab:main_runtime_acq_times}
    \begin{tabular}{cccccc}
        \toprule
        Problem & Adam & L-BFGS & FisherSAM & Uniform random & $\mathrm{BOING}$\\
        \midrule
        \rowcolor{black!5}
        \multicolumn{6}{c}{\textit{LogEI}}\\
        LunarLander & $1.896\pm0.271$ & $2.353\pm1.711$ & $0.843\pm0.076$ & $0.195\pm0.007$ & $\mathbf{0.091\pm0.011}$\\
        RobotPushing & $1.908\pm0.525$ & $3.077\pm1.347$ & $0.831\pm0.076$ & $0.215\pm0.012$ & $\mathbf{0.119\pm0.015}$\\
        Swimming & $2.693\pm0.461$ & $2.341\pm0.559$ & $1.063\pm0.080$ & $0.206\pm0.009$ & $\mathbf{0.132\pm0.017}$\\
        Hopper & $3.968\pm0.507$ & $4.948\pm1.016$ & $1.151\pm0.089$ & $0.254\pm0.004$ & $\mathbf{0.129\pm0.013}$\\
        Rover & $6.643\pm0.791$ & $3.747\pm0.497$ & $1.027\pm0.043$ & $0.302\pm0.015$ & $\mathbf{0.150\pm0.019}$\\
        HalfCheetah & $6.322\pm1.054$ & $6.312\pm1.828$ & $3.173\pm0.679$ & $1.214\pm0.058$ & $\mathbf{0.238\pm0.010}$\\
        MOPTA08 & $7.355\pm0.831$ & $7.730\pm1.105$ & $3.574\pm0.558$ & $1.404\pm0.228$ & $\mathbf{0.227\pm0.028}$\\
        LassoDNA & $17.937\pm3.131$ & $15.389\pm2.701$ & $4.948\pm2.592$ & $3.803\pm0.110$ & $\mathbf{0.398\pm0.021}$\\
        SVM & $18.913\pm0.442$ & $14.314\pm5.181$ & $4.873\pm2.929$ & $7.945\pm1.450$ & $\mathbf{0.414\pm0.038}$\\
        Ant & $83.931\pm7.250$ & $70.337\pm6.500$ & $1.796\pm0.273$ & $9.334\pm1.414$ & $\mathbf{0.545\pm0.326}$\\
        \midrule
        \rowcolor{black!5}
        \multicolumn{6}{c}{\textit{GIBBON}}\\
        LunarLander & $4.684\pm5.085$ & $3.338\pm1.045$ & $7.574\pm8.342$ & $0.418\pm0.023$ & $\mathbf{0.113\pm0.018}$\\
        RobotPushing & $3.639\pm1.506$ & $3.952\pm1.074$ & $1.868\pm0.552$ & $0.524\pm0.016$ & $\mathbf{0.125\pm0.028}$\\
        Swimming & $4.120\pm0.531$ & $3.695\pm0.914$ & $8.636\pm5.967$ & $0.422\pm0.018$ & $\mathbf{0.134\pm0.014}$\\
        Hopper & $5.345\pm1.615$ & $6.373\pm2.905$ & $17.577\pm14.438$ & $0.572\pm0.021$ & $\mathbf{0.124\pm0.022}$\\
        Rover & $8.010\pm0.860$ & $7.064\pm0.794$ & $3.789\pm1.691$ & $0.756\pm0.027$ & $\mathbf{0.141\pm0.030}$\\
        HalfCheetah & $9.103\pm1.241$ & $9.680\pm0.775$ & $5.205\pm0.446$ & $4.795\pm0.042$ & $\mathbf{0.249\pm0.007}$\\
        MOPTA08 & $2.318\pm0.424$ & $4.028\pm0.729$ & $65.369\pm1.857$ & $5.326\pm0.074$ & $\mathbf{0.228\pm0.017}$\\
        LassoDNA & $25.273\pm8.236$ & $24.280\pm7.963$ & $24.671\pm3.972$ & $5.079\pm0.150$ & $\mathbf{0.156\pm0.039}$\\
        SVM & $10.679\pm2.987$ & $10.301\pm2.885$ & $58.840\pm4.78$ & $17.253\pm0.145$ & $\mathbf{0.237\pm0.004}$\\
        Ant & $49.954\pm3.344$ & $48.139\pm2.545$ & $2.776\pm0.421$ & $20.089\pm0.841$ & $\mathbf{0.390\pm0.013}$\\
        \bottomrule
    \end{tabular}
\end{table}
\begin{table}[p]
    \centering
    \footnotesize
    \setlength{\tabcolsep}{4pt}
    \caption{Total BO time in minutes. Budgets are 300 iterations for the first five problems, 750 for HalfCheetah, MOPTA08, and LassoDNA, and 1,000 for SVM and Ant.}
    \label{tab:main_runtime_adjusted_times}
    \begin{tabular}{cccccc}
        \toprule
        Problem & Adam & L-BFGS & FisherSAM & Uniform random & $\mathrm{BOING}$\\
        \midrule
        \rowcolor{black!5}
        \multicolumn{6}{c}{\textit{LogEI}}\\
        LunarLander & $36.3\pm1.4$ & $38.6\pm8.6$ & $31.0\pm0.4$ & $27.8\pm0.0$ & $\mathbf{27.3\pm0.1}$\\
        RobotPushing & $42.2\pm2.6$ & $48.0\pm6.7$ & $36.8\pm0.4$ & $33.7\pm0.1$ & $\mathbf{33.2\pm0.1}$\\
        Swimming & $53.1\pm2.3$ & $51.4\pm2.8$ & $45.0\pm0.4$ & $40.7\pm0.0$ & $\mathbf{40.3\pm0.1}$\\
        Hopper & $89.1\pm2.5$ & $94.0\pm5.1$ & $75.0\pm0.4$ & $70.5\pm0.0$ & $\mathbf{69.9\pm0.1}$\\
        Rover & $113.0\pm4.0$ & $98.5\pm2.5$ & $84.9\pm0.2$ & $81.3\pm0.1$ & $\mathbf{80.5\pm0.1}$\\
        HalfCheetah & $885.4\pm13.2$ & $885.2\pm22.8$ & $846.0\pm8.5$ & $821.5\pm0.7$ & $\mathbf{809.3\pm0.1}$\\
        MOPTA08 & $231.2\pm10.4$ & $235.9\pm13.8$ & $183.9\pm7.0$ & $156.8\pm2.9$ & $\mathbf{142.1\pm0.3}$\\
        LassoDNA & $522.5\pm39.1$ & $490.6\pm33.8$ & $360.1\pm32.4$ & $345.8\pm1.4$ & $\mathbf{303.2\pm0.3}$\\
        SVM & $391.4\pm7.4$ & $314.8\pm86.3$ & $157.4\pm48.8$ & $208.6\pm24.2$ & $\mathbf{83.1\pm0.6}$\\
        Ant & $1679.5\pm120.8$ & $1452.9\pm108.3$ & $310.6\pm4.5$ & $436.2\pm23.6$ & $\mathbf{289.7\pm0.5}$\\
        \midrule
        \rowcolor{black!5}
        \multicolumn{6}{c}{\textit{GIBBON}}\\
        LunarLander & $53.2\pm25.4$ & $46.5\pm5.2$ & $67.6\pm41.7$ & $31.9\pm0.1$ & $\mathbf{30.3\pm0.1}$\\
        RobotPushing & $55.8\pm7.5$ & $57.3\pm5.4$ & $46.9\pm2.8$ & $40.2\pm0.1$ & $\mathbf{38.2\pm0.1}$\\
        Swimming & $65.9\pm2.7$ & $63.8\pm4.6$ & $88.5\pm29.8$ & $47.4\pm0.1$ & $\mathbf{46.0\pm0.1}$\\
        Hopper & $89.8\pm8.1$ & $94.9\pm14.5$ & $151.0\pm72.2$ & $65.9\pm0.1$ & $\mathbf{63.7\pm0.1}$\\
        Rover & $115.1\pm4.3$ & $110.4\pm4.0$ & $94.0\pm8.5$ & $78.8\pm0.1$ & $\mathbf{75.8\pm0.1}$\\
        HalfCheetah & $918.9\pm15.5$ & $926.1\pm9.7$ & $870.2\pm5.6$ & $865.0\pm0.5$ & $\mathbf{808.2\pm0.1}$\\
        MOPTA08 & $188.3\pm5.3$ & $209.7\pm9.1$ & $976.4\pm23.2$ & $225.9\pm0.9$ & $\mathbf{162.2\pm0.2}$\\
        LassoDNA & $536.6\pm102.9$ & $524.2\pm99.5$ & $529.1\pm49.6$ & $284.2\pm1.9$ & $\mathbf{222.6\pm0.5}$\\
        SVM & $261.2\pm49.8$ & $254.9\pm48.1$ & $1063.9\pm47.7$ & $370.8\pm2.4$ & $\mathbf{87.2\pm0.1}$\\
        Ant & $975.6\pm55.7$ & $945.3\pm42.4$ & $189.3\pm7.0$ & $477.8\pm14.0$ & $\mathbf{149.5\pm0.2}$\\
        \bottomrule
    \end{tabular}
\end{table}

\begin{table}[p]
    \centering
    \footnotesize
    \captionsetup{font=small,skip=4pt}
    \setlength{\tabcolsep}{3pt}
    \caption{Peak allocated GPU memory (MiB), mean $\pm$ sample standard deviation of run-level peaks.}
    \label{tab:memory_allocated}
    \begin{tabular*}{\linewidth}{@{\extracolsep{\fill}}ccccc@{}}
        \toprule
        Problem & Adam & L-BFGS & FisherSAM & BOING\\
        \midrule
        \rowcolor{black!5}
        \multicolumn{5}{c}{\textit{LogEI}}\\
        LunarLander & $142\pm1$ & $142\pm0$ & $143\pm1$ & $220\pm0$\\
        RobotPushing & $154\pm1$ & $154\pm1$ & $155\pm1$ & $231\pm1$\\
        Swimming & $162\pm0$ & $162\pm0$ & $163\pm1$ & $242\pm1$\\
        Hopper & $250\pm1$ & $251\pm3$ & $250\pm1$ & $341\pm2$\\
        Rover & $388\pm1$ & $389\pm2$ & $388\pm1$ & $498\pm1$\\
        HalfCheetah & $1615\pm11$ & $1615\pm11$ & $2005\pm14$ & $1905\pm7$\\
        MOPTA08 & $1866\pm9$ & $1866\pm9$ & $2278\pm9$ & $2154\pm10$\\
        LassoDNA & $2781\pm347$ & $2784\pm348$ & $2966\pm4$ & $3059\pm164$\\
        SVM & $8080\pm26$ & $7709\pm539$ & $8100\pm23$ & $8313\pm255$\\
        Ant & $15483\pm362$ & $15499\pm362$ & $15060\pm681$ & $16324\pm782$\\
        \midrule
        \rowcolor{black!5}
        \multicolumn{5}{c}{\textit{GIBBON}}\\
        LunarLander & $149\pm0$ & $149\pm1$ & $149\pm0$ & $172\pm1$\\
        RobotPushing & $161\pm0$ & $160\pm1$ & $160\pm0$ & $184\pm0$\\
        Swimming & $170\pm0$ & $170\pm0$ & $170\pm1$ & $193\pm0$\\
        Hopper & $254\pm0$ & $255\pm2$ & $255\pm1$ & $285\pm1$\\
        Rover & $390\pm1$ & $397\pm3$ & $390\pm0$ & $433\pm1$\\
        HalfCheetah & $2409\pm260$ & $2409\pm260$ & $2029\pm16$ & $2052\pm4$\\
        MOPTA08 & $2251\pm15$ & $2251\pm15$ & $2319\pm3$ & $2326\pm13$\\
        LassoDNA & $2752\pm162$ & $2751\pm162$ & $2987\pm5$ & $2930\pm9$\\
        SVM & $7840\pm430$ & $7837\pm430$ & $8112\pm\text{320}$ & $8303\pm20$\\
        Ant & $16601\pm704$ & $16596\pm704$ & $15247\pm306$ & $18494\pm580$\\
        \bottomrule
    \end{tabular*}
\end{table}

\begin{table}[p]
    \centering
    \footnotesize
    \captionsetup{font=small,skip=4pt}
    \setlength{\tabcolsep}{3pt}
    \caption{Peak reserved GPU memory (MiB), mean $\pm$ sample standard deviation of run-level peaks.}
    \label{tab:memory_reserved}
    \begin{tabular*}{\linewidth}{@{\extracolsep{\fill}}ccccc@{}}
        \toprule
        Problem & Adam & L-BFGS & FisherSAM & BOING\\
        \midrule
        \rowcolor{black!5}
        \multicolumn{5}{c}{\textit{LogEI}}\\
        LunarLander & $210\pm2$ & $210\pm2$ & $211\pm2$ & $284\pm0$\\
        RobotPushing & $220\pm3$ & $219\pm1$ & $220\pm3$ & $294\pm2$\\
        Swimming & $231\pm2$ & $232\pm2$ & $233\pm3$ & $326\pm0$\\
        Hopper & $341\pm2$ & $340\pm2$ & $343\pm1$ & $434\pm1$\\
        Rover & $507\pm2$ & $509\pm3$ & $515\pm2$ & $635\pm2$\\
        HalfCheetah & $2199\pm14$ & $2199\pm14$ & $2722\pm32$ & $2628\pm26$\\
        MOPTA08 & $2524\pm15$ & $2524\pm15$ & $3090\pm22$ & $3011\pm98$\\
        LassoDNA & $3719\pm496$ & $3718\pm496$ & $3918\pm7$ & $4076\pm216$\\
        SVM & $10758\pm300$ & $10356\pm543$ & $10431\pm22$ & $10952\pm298$\\
        Ant & $19880\pm880$ & $19874\pm880$ & $16599\pm840$ & $20682\pm854$\\
        \midrule
        \rowcolor{black!5}
        \multicolumn{5}{c}{\textit{GIBBON}}\\
        LunarLander & $243\pm2$ & $242\pm2$ & $242\pm2$ & $258\pm2$\\
        RobotPushing & $251\pm2$ & $251\pm2$ & $251\pm3$ & $268\pm2$\\
        Swimming & $261\pm2$ & $261\pm2$ & $261\pm3$ & $276\pm1$\\
        Hopper & $390\pm2$ & $389\pm2$ & $390\pm2$ & $405\pm1$\\
        Rover & $552\pm2$ & $562\pm6$ & $554\pm2$ & $578\pm3$\\
        HalfCheetah & $3393\pm342$ & $3393\pm342$ & $2805\pm9$ & $2774\pm14$\\
        MOPTA08 & $3085\pm14$ & $3085\pm14$ & $3187\pm21$ & $3106\pm25$\\
        LassoDNA & $3683\pm237$ & $3677\pm236$ & $4011\pm44$ & $3831\pm19$\\
        SVM & $10190\pm270$ & $10172\pm269$ & $10508\pm\text{120}$ & $10579\pm8$\\
        Ant & $20840\pm749$ & $20805\pm748$ & $16836\pm401$ & $20708\pm355$\\
        \bottomrule
    \end{tabular*}
\end{table}

\clearpage
\section{Ablation Study}
\label{apx:ablation_study}
\label{apx:ablation_setup}

\makeatletter
\setlength{\@fptop}{0pt}
\setlength{\@fpsep}{12pt}
\setlength{\@fpbot}{0pt plus 1fil}
\makeatother

We use the same 32-start uniform/RAASP policy, 20 initial observations, and 200 adaptive evaluations. AF gain is measured against the best starting location under the posterior at that iteration. Tables report mean and standard deviation across trials.
The control summary below lists the controls and their scope. Appendix~\ref{apx:matched_restarts} also compares iterative Adam and L-BFGS-B using 32 restarts.

\begin{table}[!htbp]
\centering
\small
\caption*{Conducted ablations to show the coverage over different controls.}
\begin{tabularx}{\linewidth}{@{}p{0.30\linewidth}X@{}}
\toprule
Ablation & Control and evidence\\
\midrule
Contribution beyond starts & Starts-only versus BOING; AF gain over each run's best start (Figure~\ref{fig:local_gain_overview}).\\
Constraint choice & Fisher versus input Identity with the same predictive search (Table~\ref{tab:constraint_bo_summary}, Figures~\ref{fig:ablation_logei_best}--\ref{fig:ablation_mes_best}).\\
One-update iterative controls & Adam-1, L-BFGS-1 and NGD-1 with 32 starts (Figure~\ref{fig:one_step_af_gain}, Figures~\ref{fig:ablation_logei_best}--\ref{fig:ablation_mes_best}).\\
More iterative updates & Adam and L-BFGS-B with 32 starts and a 200-iteration cap (Tables~\ref{tab:matched_restart_bo}--\ref{tab:matched_restart_time}).\\
Same posterior and AF & 45 saved GP fits with identical starts and AF state (Appendix~\ref{apx:matched_restarts}).\\
Direction search & Grid versus Newton on the same simplex (Table~\ref{tab:newton_bo_summary}, Figure~\ref{fig:newton_selection_time}).\\
Starting configurations & n2/n4 presets jointly vary starting budget, radius calibration and candidate handling (Figure~\ref{fig:starting_configuration_comparison}).\\
Selected sources and steps & Recorded starting sources, simplex coefficients and radii (Figures~\ref{fig:starting_source_composition}--\ref{fig:radius_selection_mes}).\\
\bottomrule
\end{tabularx}
\end{table}

\subsection{AF Value Gain over Starting Locations}
\label{apx:local_search_ablation}

\begin{figure}[!htbp]
\centering
\includegraphics[width=0.9\linewidth]{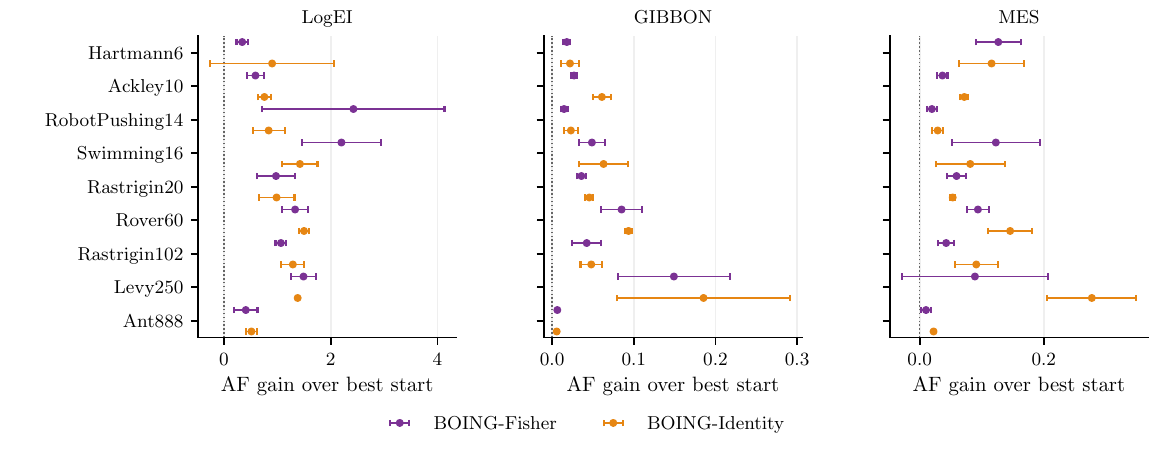}
\caption{AF value gain over the best starting location. Points and bars show mean and standard deviation across trial-wise mean gains.}
\label{fig:local_gain_overview}
\end{figure}

Figure~\ref{fig:local_gain_overview} shows positive mean AF gain after one $\mathrm{BOING}$ step with both constraints. The local predictive-space search therefore contributes beyond selecting from the starting locations alone.

\subsection{AF Value Gain in Comparison to Other Methods with Equal Budget}
\label{apx:one_step_ablation}

\begin{figure}[!htbp]
\centering
\includegraphics[width=0.9\linewidth]{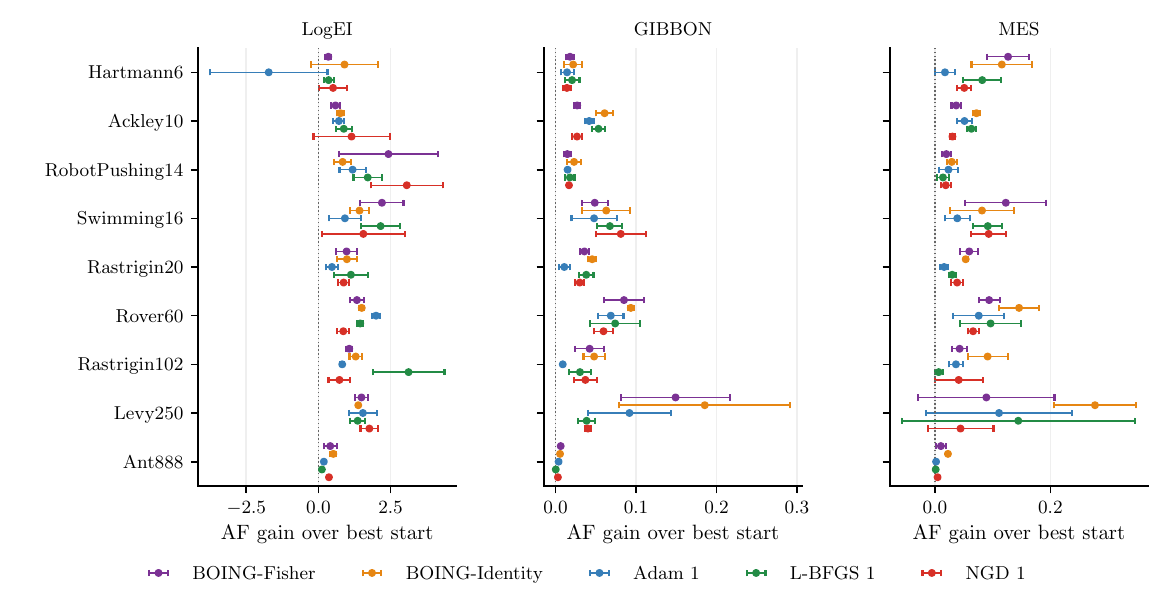}
\caption{AF (LogEI, GIBBON and MES) value gain for $\mathrm{BOING}$ and other same budget methods Adam-1, L-BFGS-1 and NGD-1.}
\label{fig:one_step_af_gain}
\end{figure}

\begin{figure}[p]
\centering
\includegraphics[width=\linewidth]{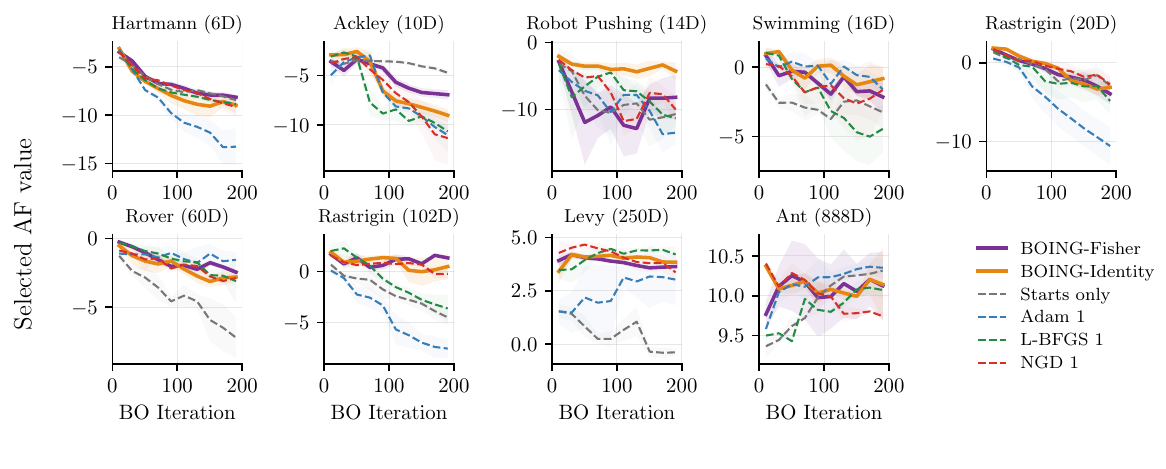}
\caption{Selected LogEI mean values with standard error during BO.}
\label{fig:ablation_logei_af}
\end{figure}

\begin{figure}[p]
\centering
\includegraphics[width=\linewidth]{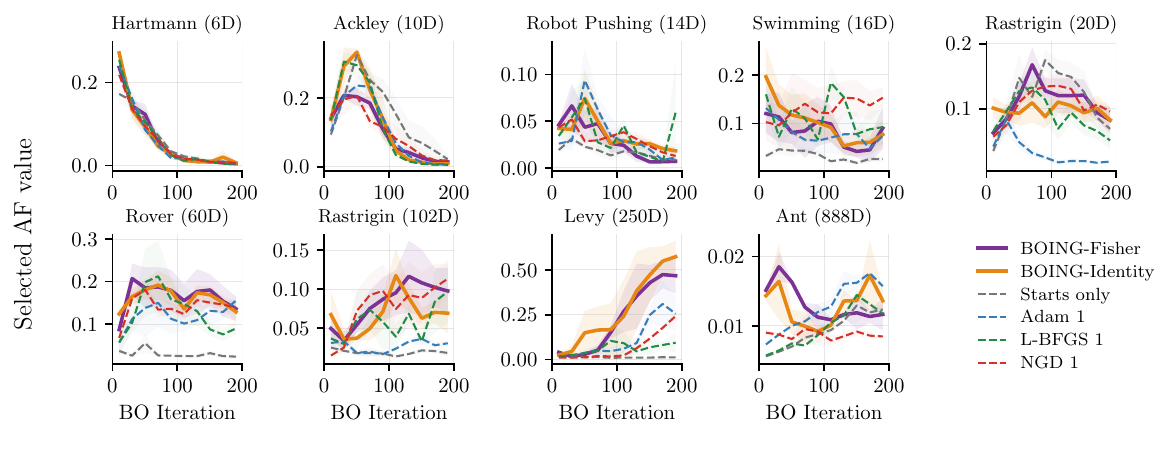}
\caption{Selected GIBBON mean values with standard error during BO.}
\label{fig:ablation_gibbon_af}
\end{figure}

\begin{figure}[p]
\centering
\includegraphics[width=\linewidth]{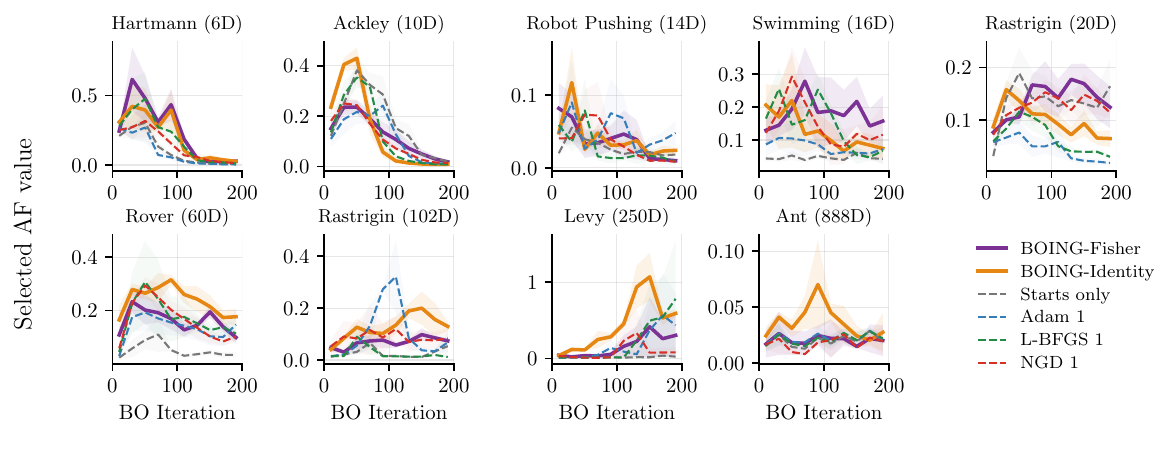}
\caption{Selected MES mean values with standard error during BO.}
\label{fig:ablation_mes_af}
\end{figure}

The equal-budget comparison uses 32 starts and one update per method. Figure~\ref{fig:one_step_af_gain} compares one $\mathrm{BOING}$ search with Adam 1, L-BFGS 1, and NGD 1. The benefit of the predictive-space search is clearest for GIBBON and MES. Figures~\ref{fig:ablation_logei_af}--\ref{fig:ablation_mes_af} show the AF values during BO. We observe acquisition values approaching zero for GIBBON and MES, particularly for Adam 1, L-BFGS 1 and NGD 1 in some simulation environments. However, the decrease is slower in $\mathrm{BOING}$. Together with the AF gains over the starting locations, this suggests that $\mathrm{BOING}$ can explore and optimize the acquisition function better in these settings under the same one-update budget.

Adam-1 uses learning rate $0.025$ without line search. L-BFGS-1 uses BoTorch's bounded L-BFGS-B solver with one outer iteration and its built-in line search. NGD-1 tests the eight radius multipliers in Table~\ref{tab:BOING_settings}, scaled by the mean fitted lengthscale, along one normalized natural-gradient direction and retains the best AF value including the original start. It uses no backtracking. The comparison matches starts and outer updates; AF evaluation counts and wall-clock times differ.

\clearpage

\clearpage

\subsection{Fisher vs Identity}
\label{apx:geometry_ablation}

\begin{table}[!htbp]
\centering
\footnotesize
\setlength{\tabcolsep}{2.4pt}
\caption{Final BO output with Fisher and input Identity constraints after 200 adaptive evaluations, reported as mean $\pm$ standard deviation. Higher is better.}
\label{tab:constraint_bo_summary}
\small
\renewcommand{\arraystretch}{1.06}
\begin{tabular}{lrr}
\toprule
Problem & Fisher & Identity\\
\midrule
\multicolumn{3}{l}{\textit{LogEI}}\\
Hartmann6 & \boldmath $3.25\,\pm\,0.07$\unboldmath & $3.23\,\pm\,0.08$\\
Ackley10 & $-7.20\,\pm\,1.64$ & \boldmath $-6.19\,\pm\,1.10$\unboldmath\\
RobotPushing14 & \boldmath $5.33\,\pm\,1.39$\unboldmath & $4.16\,\pm\,2.61$\\
Swimming16 & $310\,\pm\,37.0$ & \boldmath $358\,\pm\,5.25$\unboldmath\\
Rastrigin20 & $-181\,\pm\,20.1$ & \boldmath $-167\,\pm\,29.7$\unboldmath\\
Rover60 & $0.39\,\pm\,0.50$ & \boldmath $1.80\,\pm\,0.39$\unboldmath\\
Rastrigin102 & $-1318\,\pm\,35.4$ & \boldmath $-1304\,\pm\,130$\unboldmath\\
Levy250 & $-525\,\pm\,298$ & \boldmath $-326\,\pm\,94.0$\unboldmath\\
Ant888 & \boldmath $-385\,\pm\,97.5$\unboldmath & $-419\,\pm\,167$\\
\midrule
\multicolumn{3}{l}{\textit{GIBBON}}\\
Hartmann6 & $3.23\,\pm\,0.08$ & \boldmath $3.23\,\pm\,0.08$\unboldmath\\
Ackley10 & $-5.70\,\pm\,0.24$ & \boldmath $-4.90\,\pm\,1.26$\unboldmath\\
RobotPushing14 & $6.54\,\pm\,0.45$ & \boldmath $6.80\,\pm\,1.28$\unboldmath\\
Swimming16 & $331\,\pm\,34.9$ & \boldmath $356\,\pm\,4.52$\unboldmath\\
Rastrigin20 & \boldmath $-167\,\pm\,36.2$\unboldmath & $-177\,\pm\,38.6$\\
Rover60 & $0.09\,\pm\,0.80$ & \boldmath $0.66\,\pm\,0.27$\unboldmath\\
Rastrigin102 & \boldmath $-1237\,\pm\,123$\unboldmath & $-1324\,\pm\,152$\\
Levy250 & \boldmath $-854\,\pm\,440$\unboldmath & $-1138\,\pm\,531$\\
Ant888 & \boldmath $-599\,\pm\,54.6$\unboldmath & $-1074\,\pm\,44.3$\\
\midrule
\multicolumn{3}{l}{\textit{MES}}\\
Hartmann6 & \boldmath $3.25\,\pm\,0.06$\unboldmath & $3.25\,\pm\,0.07$\\
Ackley10 & $-6.22\,\pm\,0.64$ & \boldmath $-2.26\,\pm\,0.56$\unboldmath\\
RobotPushing14 & \boldmath $6.52\,\pm\,1.26$\unboldmath & $4.73\,\pm\,1.20$\\
Swimming16 & \boldmath $357\,\pm\,3.60$\unboldmath & $356\,\pm\,2.99$\\
Rastrigin20 & \boldmath $-152\,\pm\,17.2$\unboldmath & $-175\,\pm\,16.8$\\
Rover60 & \boldmath $1.49\,\pm\,0.90$\unboldmath & $1.38\,\pm\,0.53$\\
Rastrigin102 & \boldmath $-1271\,\pm\,167$\unboldmath & $-1327\,\pm\,168$\\
Levy250 & $-1251\,\pm\,1258$ & \boldmath $-408\,\pm\,83.3$\unboldmath\\
Ant888 & \boldmath $-803\,\pm\,225$\unboldmath & $-853\,\pm\,20.5$\\
\bottomrule
\end{tabular}

\end{table}

The experiments suggest that the Fisher constraint, adapted to the local information geometry, can improve BO performance for GIBBON and MES, for which we do not assume global monotonicity (Table~\ref{tab:constraint_bo_summary}). It accounts for direction-dependent changes in the predictive distribution. The benefit is clearest for higher-dimensional GIBBON. However, MES shows no uniform preference between the constraints. On the other hand, the translation-invariant Euclidean constraint often performs comparably to Fisher for analytic LogEI, where local monotonicity can be proved. Local monotonicity benefits $\mathrm{BOING}$ by reducing the direction search at each radius to the one-dimensional simplex under either constraint. We use Fisher as the default and input Identity as a simpler alternative, particularly for LogEI.

\begin{figure}[p]
\centering
\includegraphics[width=\linewidth]{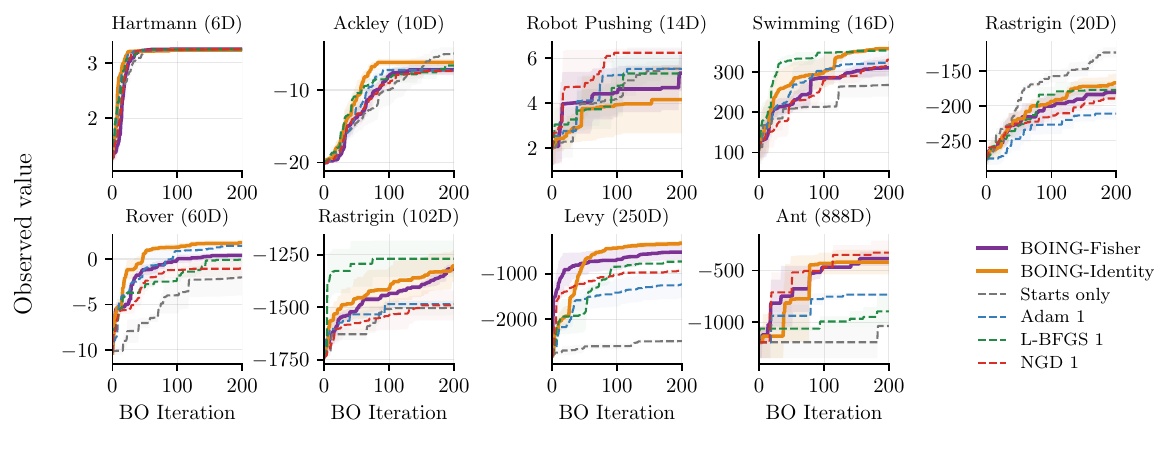}
\caption{BO performance with LogEI. Best observed objective, mean and standard error; higher is better.}
\label{fig:ablation_logei_best}
\end{figure}

\begin{figure}[p]
\centering
\includegraphics[width=\linewidth]{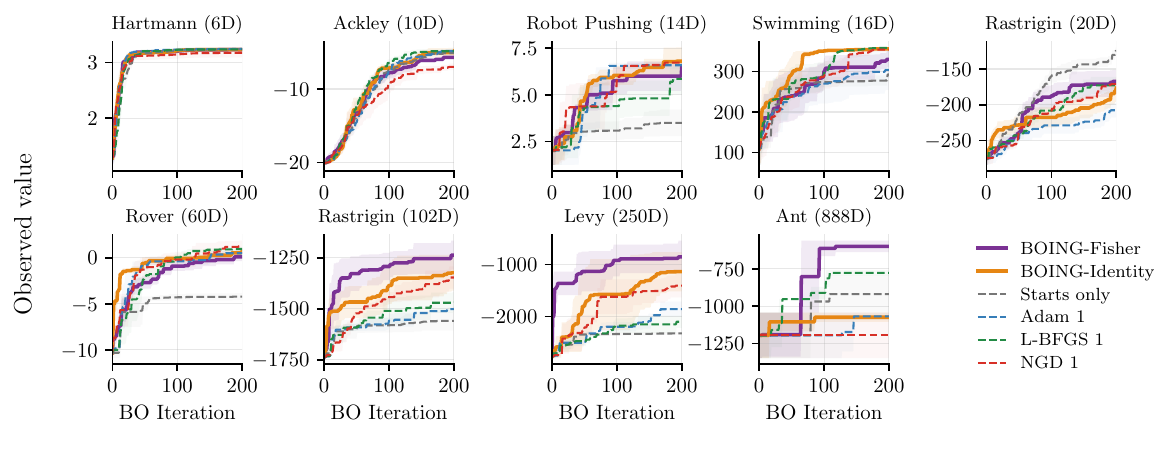}
\caption{BO performance with GIBBON. Best observed objective, mean and standard error; higher is better.}
\label{fig:ablation_gibbon_best}
\end{figure}

\begin{figure}[p]
\centering
\includegraphics[width=\linewidth]{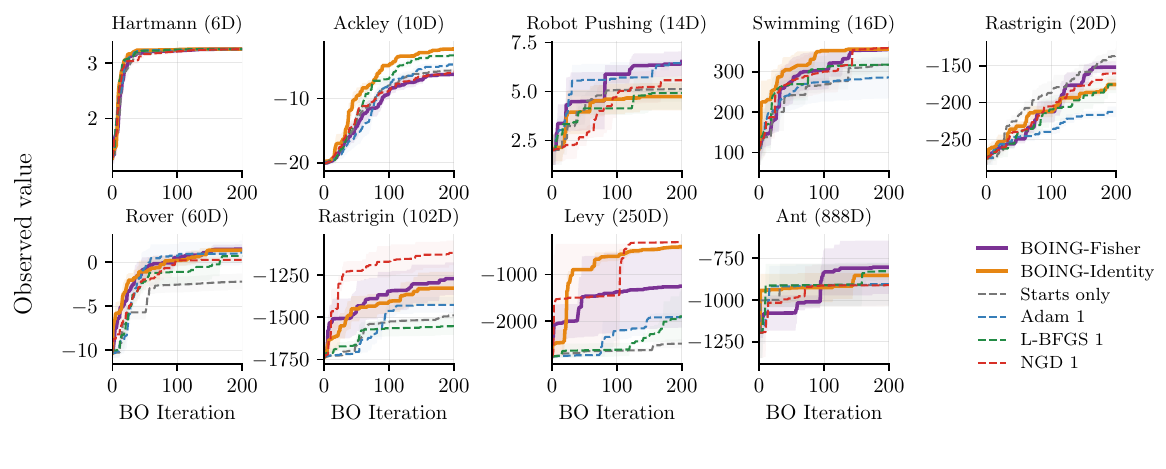}
\caption{BO performance with MES. Best observed objective, mean and standard error; higher is better.}
\label{fig:ablation_mes_best}
\end{figure}

\clearpage

\subsection{Grid vs Newton}
\label{apx:newton_ablation}
\begingroup
\captionsetup{skip=3pt}

For a given constraint, we compare grid search and Newton's method for 1-D simplex search. The comparison shows a substantial increase in computation time without consistent improvement in BO output (Table~\ref{tab:newton_bo_summary} and Figure~\ref{fig:newton_selection_time}). We therefore use grid search as the default.

\par\smallskip\noindent
\begin{minipage}{\linewidth}
\centering
\footnotesize
\setlength{\tabcolsep}{4pt}
\renewcommand{\arraystretch}{0.9}
\captionof{table}{Final BO output for grid and Newton search under each constraint. Values are mean $\pm$ standard deviation after 200 adaptive evaluations; higher is better.}
\label{tab:newton_bo_summary}
\begin{tabular}{lrrrr}
\toprule
 & \multicolumn{2}{c}{Fisher} & \multicolumn{2}{c}{Identity}\\
Problem & Grid & Newton & Grid & Newton\\
\midrule
\multicolumn{5}{l}{\textit{LogEI}}\\
Hartmann6 & $3.25\,\pm\,0.07$ & $3.25\,\pm\,0.06$ & $3.23\,\pm\,0.08$ & $3.24\,\pm\,0.08$\\
Ackley10 & $-7.20\,\pm\,1.64$ & $-7.45\,\pm\,1.95$ & $-6.19\,\pm\,1.10$ & $-5.12\,\pm\,0.21$\\
RobotPushing14 & $5.33\,\pm\,1.39$ & $5.75\,\pm\,1.51$ & $4.16\,\pm\,2.61$ & $5.01\,\pm\,1.08$\\
Swimming16 & $310\,\pm\,37.0$ & $317\,\pm\,28.0$ & $358\,\pm\,5.25$ & $348\,\pm\,17.8$\\
Rastrigin20 & $-181\,\pm\,20.1$ & $-174\,\pm\,19.8$ & $-167\,\pm\,29.7$ & $-175\,\pm\,28.8$\\
Rover60 & $0.39\,\pm\,0.50$ & $3.73\,\pm\,0.56$ & $1.80\,\pm\,0.39$ & $1.01\,\pm\,1.53$\\
Rastrigin102 & $-1318\,\pm\,35.4$ & $-1255\,\pm\,163$ & $-1304\,\pm\,130$ & $-1157\,\pm\,77.4$\\
Levy250 & $-525\,\pm\,298$ & $-579\,\pm\,212$ & $-326\,\pm\,94.0$ & $-719\,\pm\,699$\\
Ant888 & $-385\,\pm\,97.5$ & $-426\,\pm\,15.0$ & $-419\,\pm\,167$ & $-496\,\pm\,38.3$\\
\midrule
\multicolumn{5}{l}{\textit{GIBBON}}\\
Hartmann6 & $3.23\,\pm\,0.08$ & $3.25\,\pm\,0.06$ & $3.23\,\pm\,0.08$ & $3.25\,\pm\,0.07$\\
Ackley10 & $-5.70\,\pm\,0.24$ & $-6.32\,\pm\,1.03$ & $-4.90\,\pm\,1.26$ & $-4.14\,\pm\,0.46$\\
RobotPushing14 & $6.54\,\pm\,0.45$ & $6.21\,\pm\,1.74$ & $6.80\,\pm\,1.28$ & $5.60\,\pm\,1.86$\\
Swimming16 & $331\,\pm\,34.9$ & $358\,\pm\,1.00$ & $356\,\pm\,4.52$ & $336\,\pm\,24.1$\\
Rastrigin20 & $-167\,\pm\,36.2$ & $-164\,\pm\,24.6$ & $-177\,\pm\,38.6$ & $-177\,\pm\,7.74$\\
Rover60 & $0.09\,\pm\,0.80$ & $0.74\,\pm\,0.88$ & $0.66\,\pm\,0.27$ & $0.08\,\pm\,1.28$\\
Rastrigin102 & $-1237\,\pm\,123$ & $-1422\,\pm\,27.3$ & $-1324\,\pm\,152$ & $-1360\,\pm\,16.9$\\
Levy250 & $-854\,\pm\,440$ & $-428\,\pm\,162$ & $-1138\,\pm\,531$ & $-489\,\pm\,21.3$\\
Ant888 & $-599\,\pm\,54.6$ & $-857\,\pm\,221$ & $-1074\,\pm\,44.3$ & $-1035\,\pm\,6.76$\\
\midrule
\multicolumn{5}{l}{\textit{MES}}\\
Hartmann6 & $3.25\,\pm\,0.06$ & $3.24\,\pm\,0.08$ & $3.25\,\pm\,0.07$ & $3.25\,\pm\,0.07$\\
Ackley10 & $-6.22\,\pm\,0.64$ & $-6.34\,\pm\,0.99$ & $-2.26\,\pm\,0.56$ & $-2.52\,\pm\,0.50$\\
RobotPushing14 & $6.52\,\pm\,1.26$ & $6.11\,\pm\,0.35$ & $4.73\,\pm\,1.20$ & $5.31\,\pm\,1.12$\\
Swimming16 & $357\,\pm\,3.60$ & $332\,\pm\,23.4$ & $356\,\pm\,2.99$ & $356\,\pm\,4.30$\\
Rastrigin20 & $-152\,\pm\,17.2$ & $-168\,\pm\,31.8$ & $-175\,\pm\,16.8$ & $-183\,\pm\,24.5$\\
Rover60 & $1.49\,\pm\,0.90$ & $1.78\,\pm\,0.18$ & $1.38\,\pm\,0.53$ & $1.17\,\pm\,0.91$\\
Rastrigin102 & $-1271\,\pm\,167$ & $-1278\,\pm\,157$ & $-1327\,\pm\,168$ & $-1276\,\pm\,30.5$\\
Levy250 & $-1251\,\pm\,1258$ & $-1087\,\pm\,907$ & $-408\,\pm\,83.3$ & $-525\,\pm\,265$\\
Ant888 & $-803\,\pm\,225$ & $-1027\,\pm\,18.8$ & $-853\,\pm\,20.5$ & $-909\,\pm\,179$\\
\bottomrule
\end{tabular}

\end{minipage}

\par\smallskip\noindent
\begin{minipage}{\linewidth}
\centering
\includegraphics[width=0.95\linewidth]{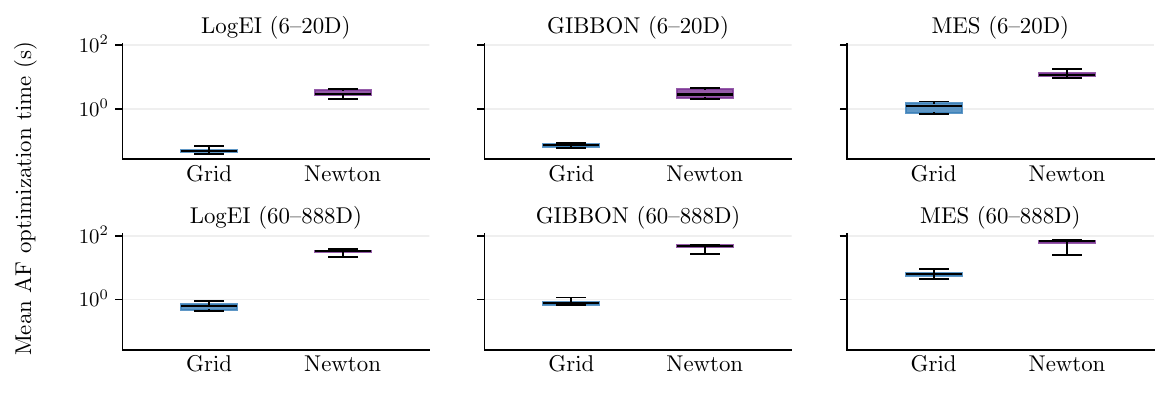}
\captionof{figure}{Mean AF optimization time for grid and Newton search, grouped by dimension and AF. Each benchmark and constraint contributes one trial-averaged time.}
\label{fig:newton_selection_time}
\end{minipage}
\endgroup

\clearpage
\subsection{Boundary Handling}
\label{apx:boundary_ablation}

Selected candidates frequently reach the input bounds, especially in higher dimensions (Figure~\ref{fig:clipping_overview}). Boundary-seeking behavior has also been reported by~\citet{doumont2025we}.
\par\smallskip\noindent
\begin{minipage}{\linewidth}
\centering
\captionsetup{skip=4pt}
\includegraphics[width=0.68\linewidth]{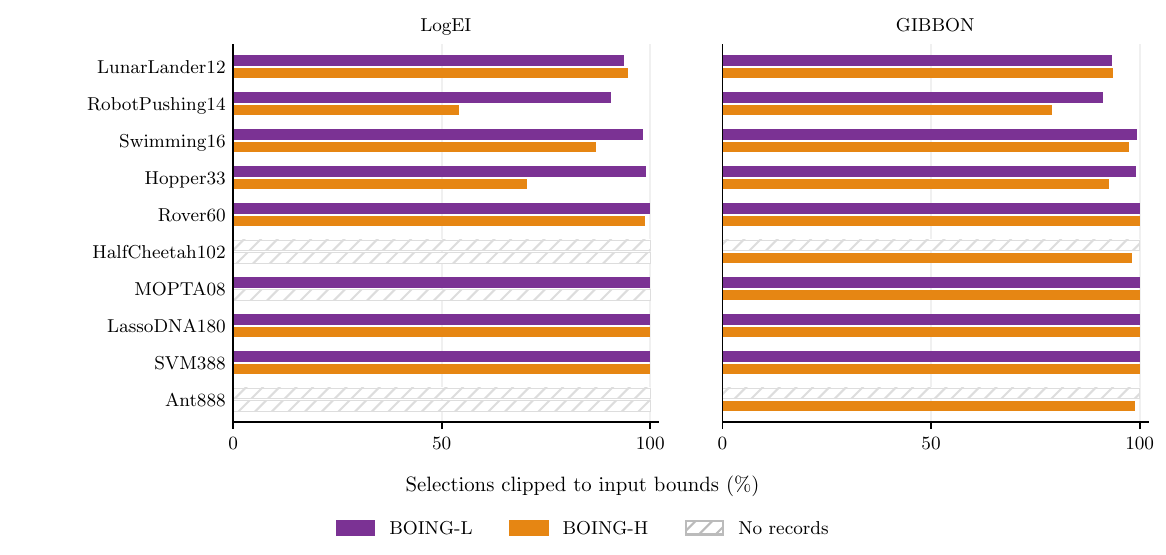}
\captionof{figure}{Original Fisher $\mathrm{BOING}$-L/H selections with at least one coordinate clipped to the input bounds.}
\label{fig:clipping_overview}
\end{minipage}

\begingroup
\setlength{\floatsep}{8pt}
\setlength{\textfloatsep}{10pt}
\setlength{\intextsep}{8pt}
\captionsetup{skip=4pt}
\captionsetup[subfigure]{skip=2pt}

\par\vspace{10pt}
\subsection{Starting-Location Configurations}
\label{apx:starting_locations_ablation}

The n2/n4 presets jointly change the starting budget, radius calibration and candidate handling (Figure~\ref{fig:starting_configuration_comparison}). The matched-start study above isolates the local step.

\par\smallskip\noindent
\begin{minipage}{\linewidth}
\centering
\includegraphics[width=0.88\linewidth]{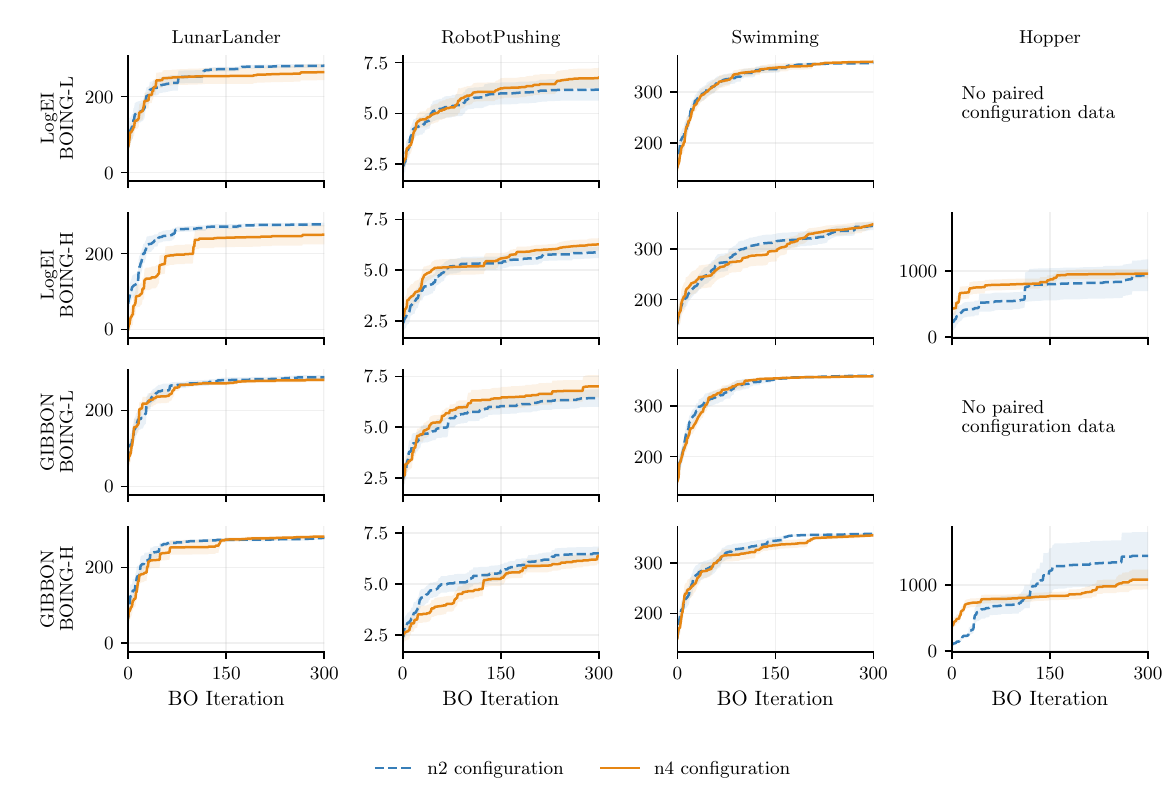}
\captionof{figure}{Best observed objective for the original n2/n4 configurations, with their stored uncertainty bands.}
\label{fig:starting_configuration_comparison}
\end{minipage}

\clearpage
\subsection{Choice of starting locations}
\label{apx:selected_starting_locations}

\paragraph{Starting locations.}
RAASP candidates contribute to most selected candidates under both methods (BOING-L and BOING-H) (Figure~\ref{fig:starting_source_composition}). Uniform starting locations contribute more under BOING-H, while the best observed location contributes more under BOING-L. For GIBBON-H, selections shift from uniform to perturbed starting locations as BO progresses. 

\begin{figure}[!htbp]
\centering
\begin{subfigure}{0.75\linewidth}
\centering
\includegraphics[width=\linewidth]{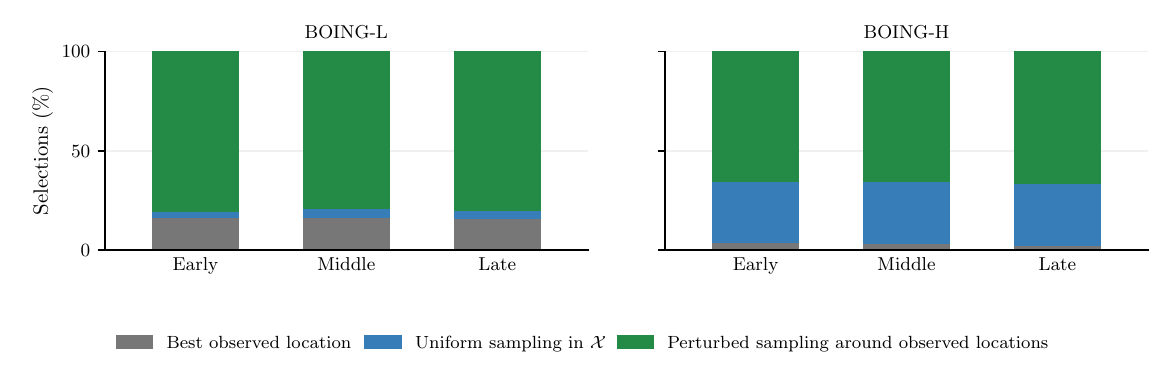}
\caption{LogEI}
\end{subfigure}
\par\vspace{2pt}
\begin{subfigure}{0.75\linewidth}
\centering
\includegraphics[width=\linewidth]{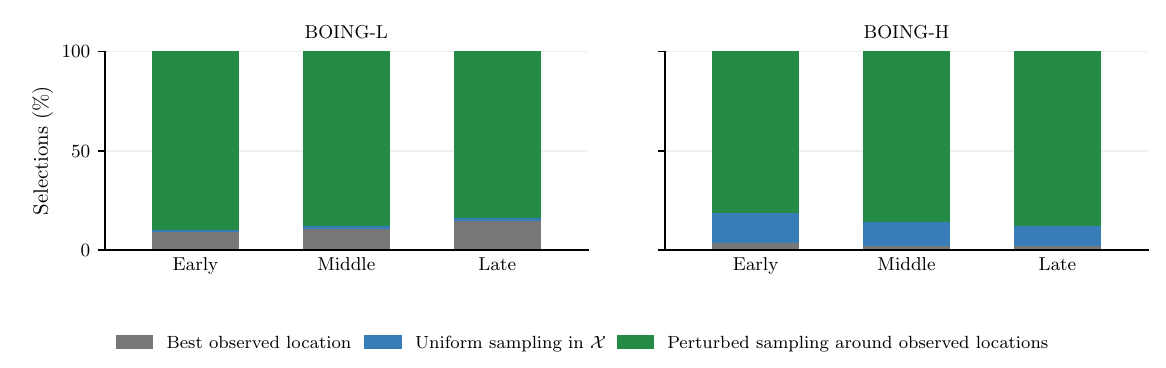}
\caption{GIBBON}
\end{subfigure}
\caption{Selected candidates grouped by their starting locations. Early, middle and late are thirds of the BO iterations.}
\label{fig:starting_source_composition}
\end{figure}

\clearpage
\subsection{Search choices}
\paragraph{Selected simplex coefficients.}
A simplex coefficient $\sweepweight$ closer to $1.0$ means a direction towards the mean gradient. In the later stage of BO, BOING chooses the mean gradient direction more. Suggesting a shift towards exploitation in the later stages. (Figure~\ref{fig:selected_weight_distributions}).

\begin{figure}[!htbp]
\centering
\begin{subfigure}{0.75\linewidth}
\centering
\includegraphics[width=\linewidth]{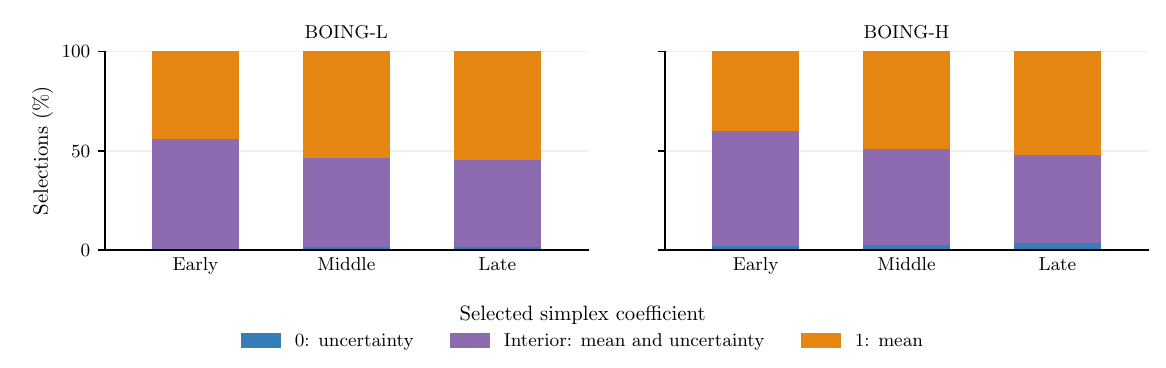}
\caption{LogEI}
\end{subfigure}
\par\vspace{2pt}
\begin{subfigure}{0.75\linewidth}
\centering
\includegraphics[width=\linewidth]{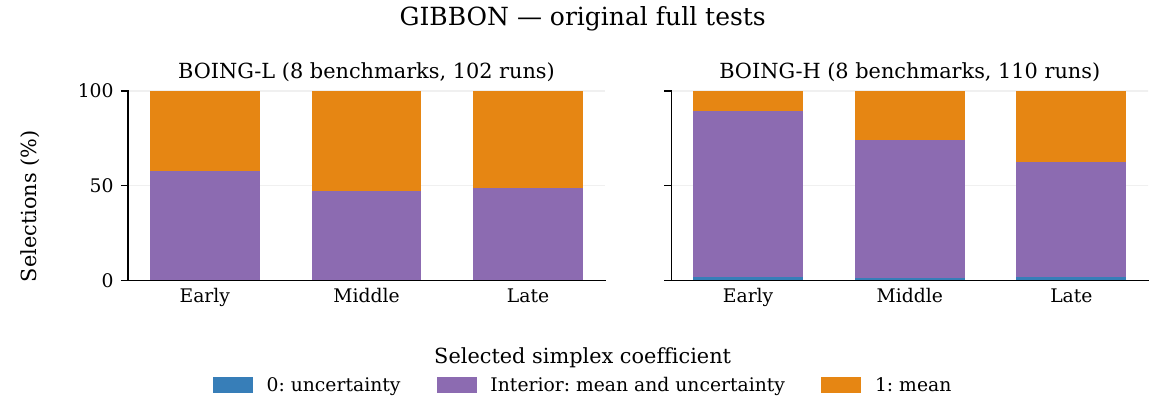}
\caption{GIBBON}
\end{subfigure}
\par\vspace{2pt}
\begin{subfigure}{0.75\linewidth}
\centering
\includegraphics[width=\linewidth]{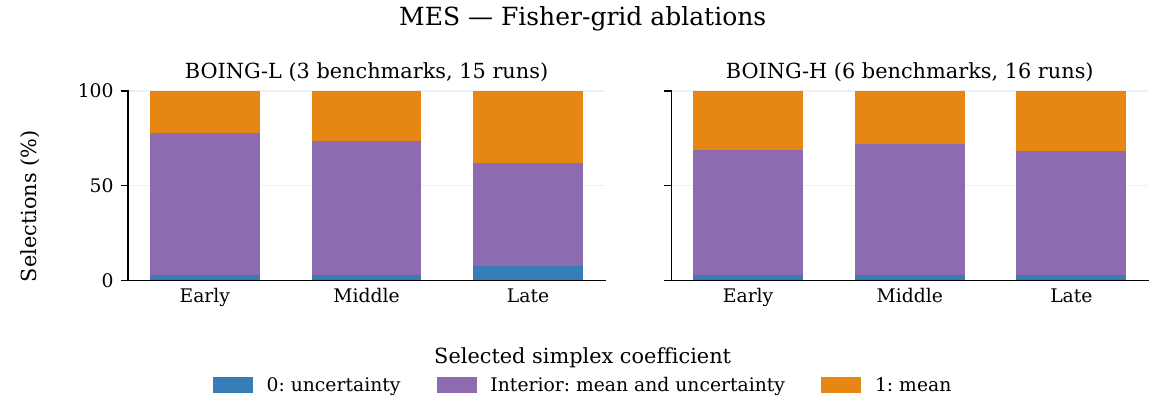}
\caption{MES}
\end{subfigure}
\caption{Selected simplex coefficients $\sweepweight$. A coefficient of 0 uses the uncertainty gradient, 1 uses the mean gradient, and interior coefficients mix both. LogEI and GIBBON use the original experiments; MES uses the Fisher-grid ablations. Frequencies are averaged across runs within each benchmark, then equally across benchmarks within each policy.}
\label{fig:selected_weight_distributions}
\end{figure}

\clearpage
\paragraph{Radius multipliers.}
The largest radius multiplier is selected most often for LogEI, while smaller multipliers support local exploration throughout BO (Figure~\ref{fig:radius_selection_distributions}). For LogEI, $\mathrm{BOING}$ is more exploitative for the larger TR radii $\TRlength$ than the smaller radii. Figures~\ref{fig:radius_selection_gibbon} and~\ref{fig:radius_selection_mes} show the corresponding selections for GIBBON and MES.

\begin{figure}[!htbp]
\centering
\includegraphics[width=0.74\linewidth]{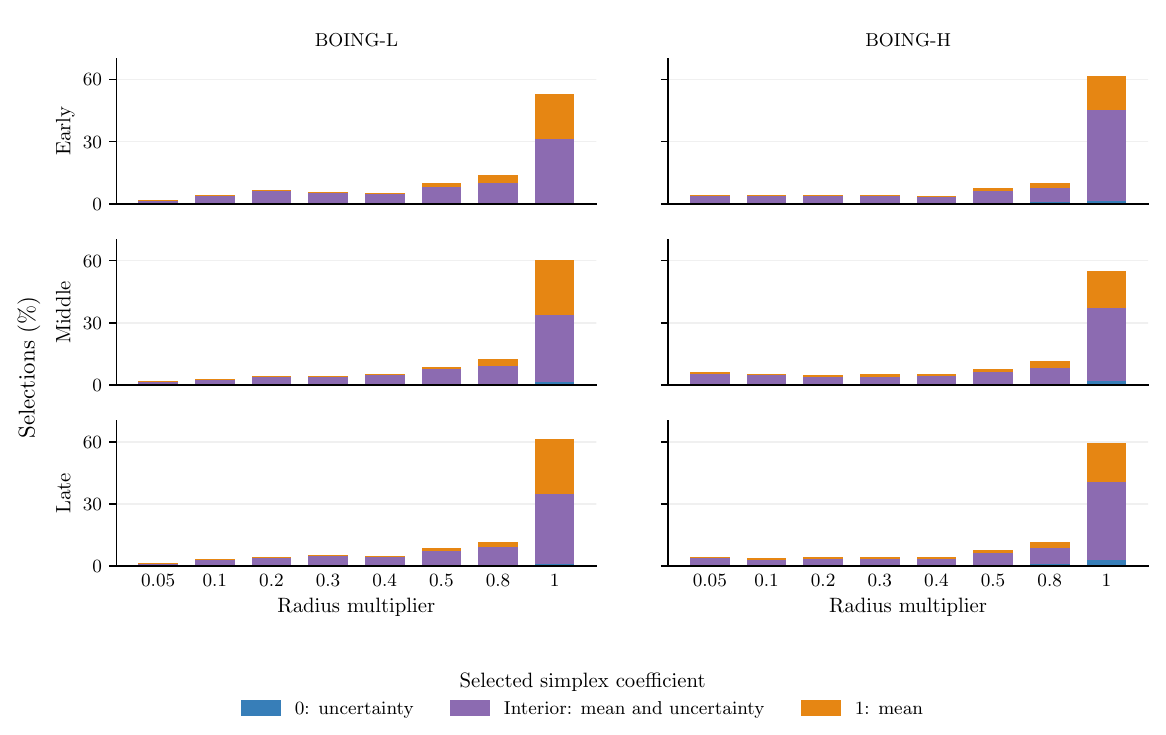}
\caption{Selected radius multipliers and simplex coefficients for LogEI. Bar heights show radius frequencies, with colors showing the selected coefficient. The plots show the data from the BO performance reported in Section~\ref{sec:experiments}.}
\label{fig:radius_selection_distributions}
\end{figure}

\begin{figure}[!htbp]
\centering
\includegraphics[width=0.80\linewidth]{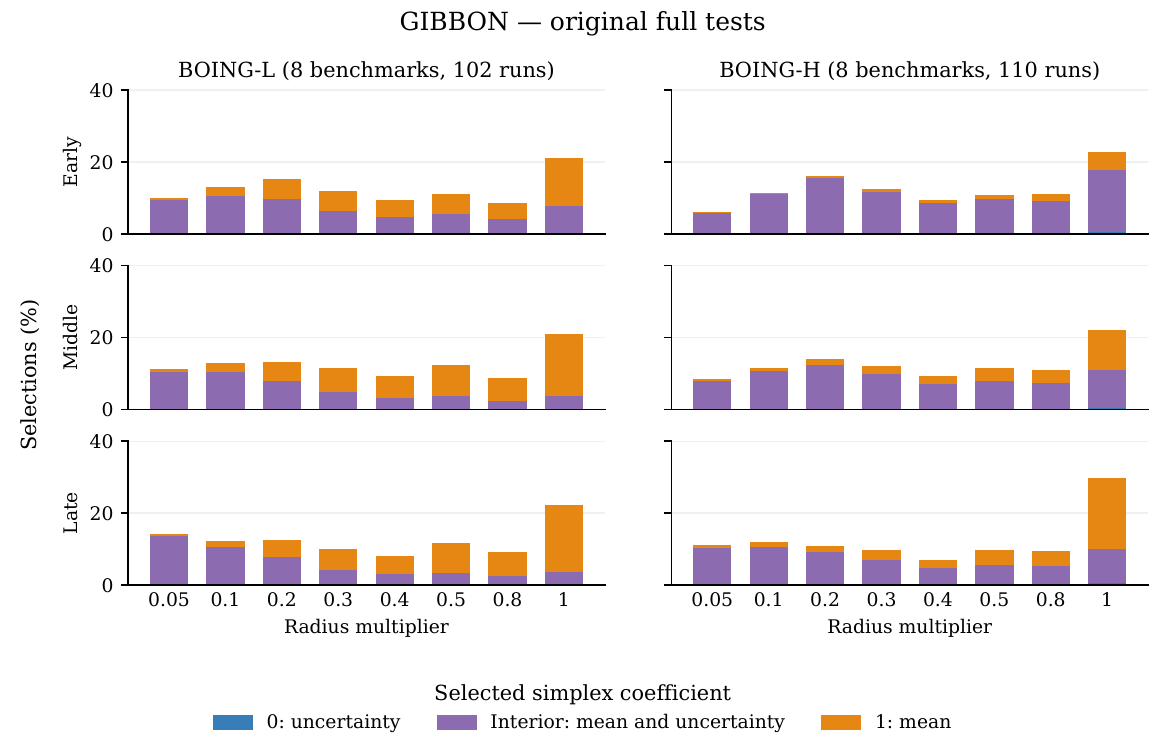}
\caption{Selected radius multipliers and simplex coefficients for GIBBON, averaged over all benchmarks. Each panel sums to 100\% of recorded paired choices, with the averaging of Figure~\ref{fig:selected_weight_distributions}.}
\label{fig:radius_selection_gibbon}
\end{figure}

\begin{figure}[!htbp]
\centering
\includegraphics[width=0.80\linewidth]{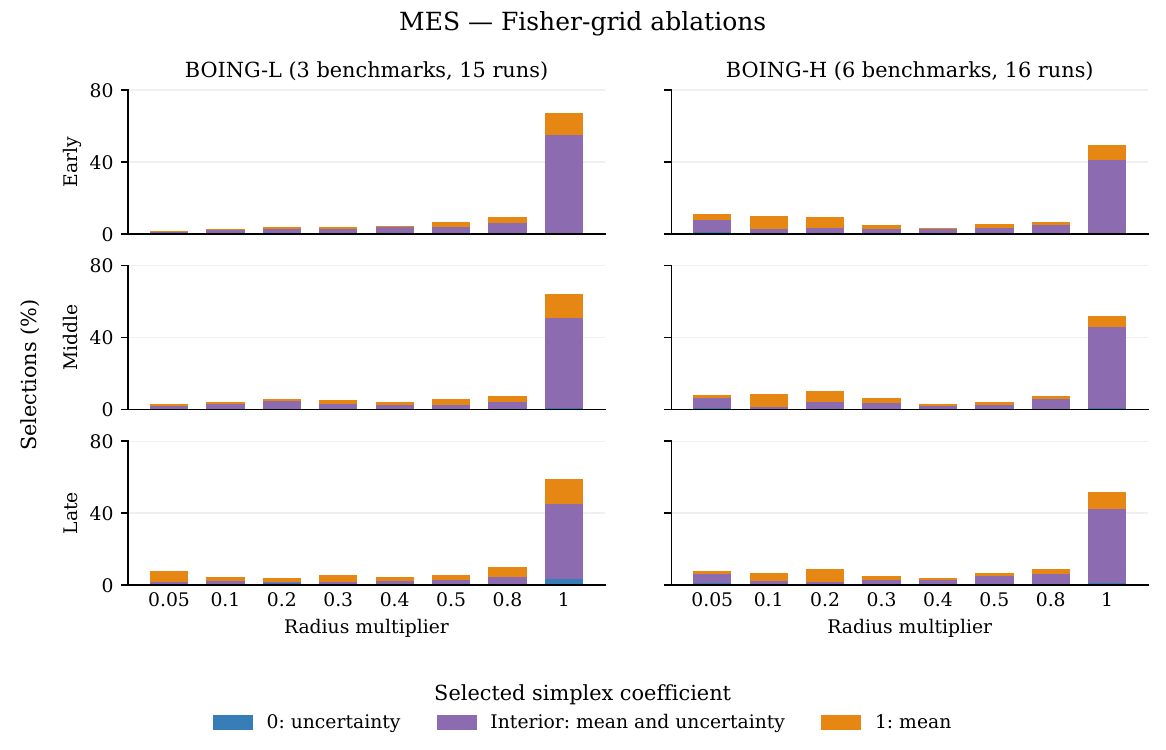}
\caption{Selected radius multipliers and simplex coefficients for MES from the 200-iteration Fisher-grid ablations, averaged over all benchmarks.}
\label{fig:radius_selection_mes}
\end{figure}
\endgroup

\clearpage
\subsection{Matched-Restart Iterative Baselines}
\label{apx:matched_restarts}

We also compare Adam and L-BFGS-B with 32 restarts on Hartmann6, Ackley10 and Rastrigin20 for all three AFs. Each method uses the same seeded uniform/RAASP starting policy, 20 initial observations and 200 adaptive evaluations, with five seeds per configuration. Adam uses learning rate $0.025$ and at most 200 updates. L-BFGS-B retains its line search and uses a 200-iteration cap. The cap does not certify convergence. As BO trajectories diverge, later starting locations can differ.

\begin{figure}[!htbp]
\centering
\includegraphics[width=\linewidth]{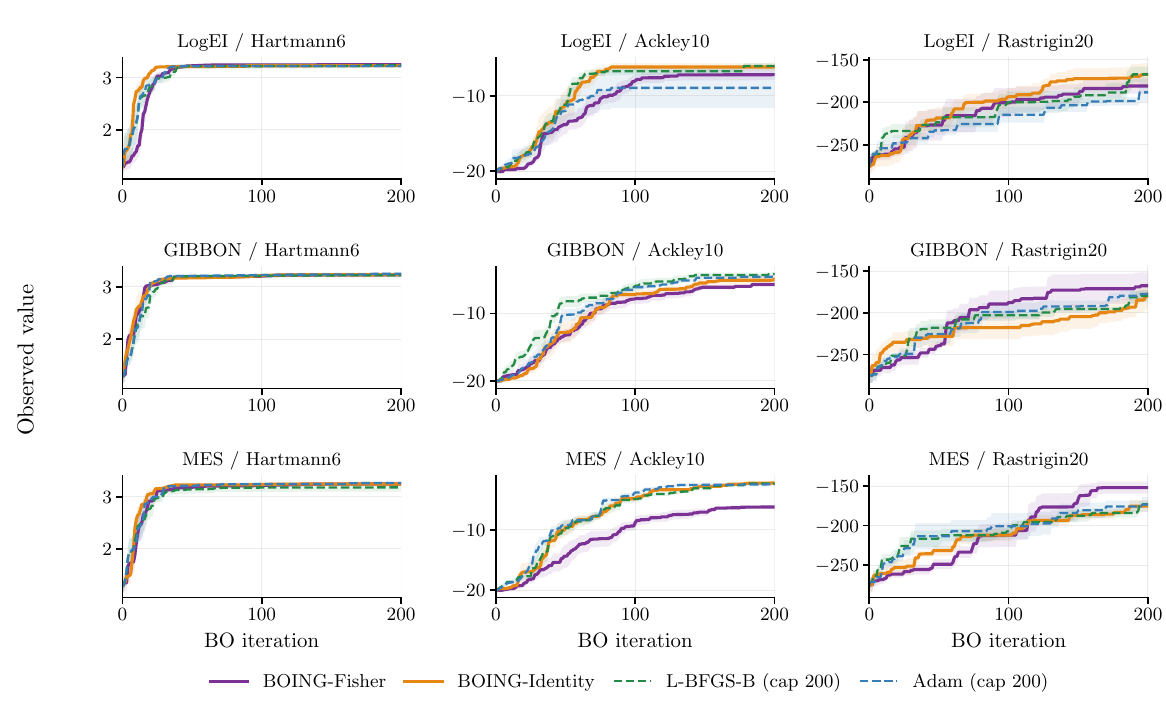}
\caption{BO performance with 32 starts per method. Curves and bands show mean and standard error across five trials. Rows show LogEI, GIBBON and MES; columns show the three benchmarks.}
\label{fig:matched_restart_bo_curves}
\end{figure}

\begin{figure}[!htbp]
\centering
\includegraphics[width=\linewidth]{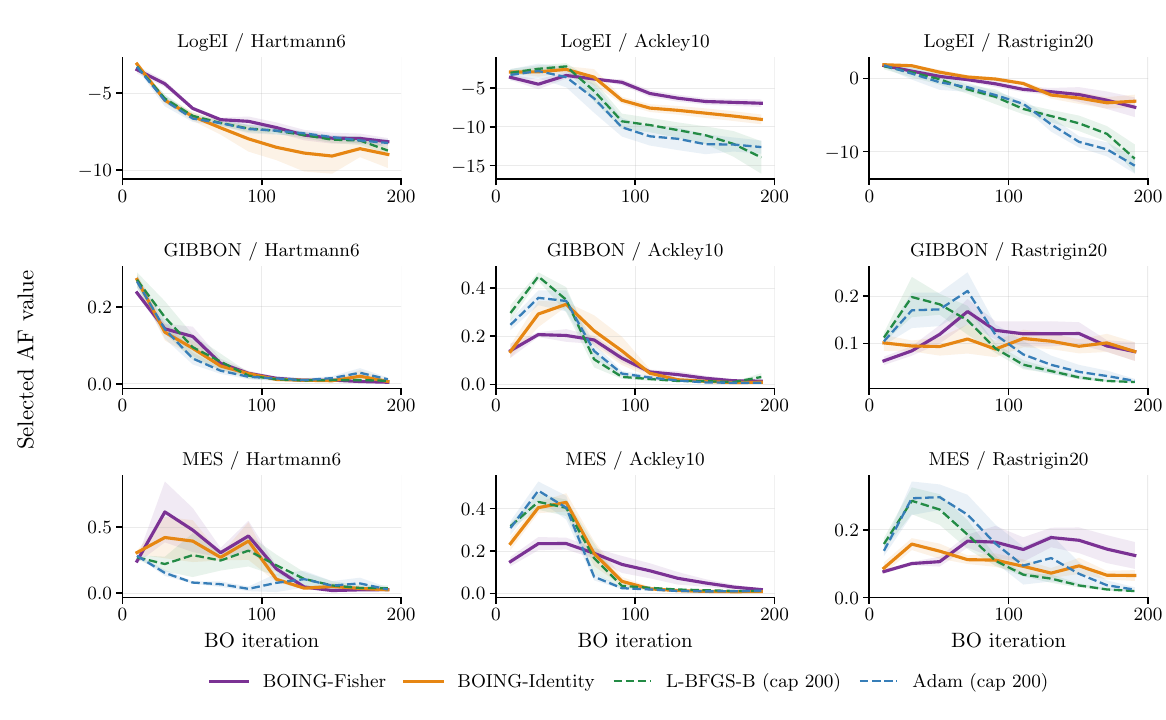}
\caption{Selected AF values for the same runs. Curves use nonoverlapping 20-iteration block means, with standard errors across trial-wise block means. Adam and L-BFGS-B have a 200-iteration cap for each AF optimization.}
\label{fig:matched_restart_af_curves}
\end{figure}

On Rastrigin20, the selected AF values decrease more for Adam and L-BFGS-B during BO, leaving BOING with higher values in the final block for LogEI, GIBBON and MES (Figure~\ref{fig:matched_restart_af_curves}). For GIBBON and MES, the Fisher variant also reaches a higher mean final BO objective (Figure~\ref{fig:matched_restart_bo_curves}, Table~\ref{tab:matched_restart_bo}). Together with the one-update AF gains in Figure~\ref{fig:one_step_af_gain}, this suggests that the predictive-space search can continue to find informative candidates while using less computation time (Table~\ref{tab:matched_restart_time}). Each method use its own updated posterior, so the selected AF curves describe the behavior of the complete BO procedure.

\setcounter{table}{10}
\begin{table}[!htbp]
\centering
\footnotesize
\setlength{\tabcolsep}{3pt}
\caption{Final BO output after 200 adaptive evaluations with 32 starting locations. Values are mean $\pm$ sample standard deviation across five seeds; higher is better. Adam and L-BFGS-B use a 200-iteration cap, while BOING uses one predictive-space search.}
\label{tab:matched_restart_bo}
\begin{tabular}{lrrrr}
\toprule
Problem & BOING-Fisher & BOING-Identity & L-BFGS-B & Adam\\
\midrule
\multicolumn{5}{l}{\textit{LogEI}}\\
Hartmann6 & $3.25\pm0.07$ & $3.23\pm0.08$ & $3.24\pm0.08$ & $3.22\pm0.09$\\
Ackley10 & $-7.20\pm1.64$ & $-6.19\pm1.10$ & $-6.07\pm0.87$ & $-8.96\pm5.89$\\
Rastrigin20 & $-180.81\pm20.14$ & $-167.15\pm29.66$ & $-167.11\pm20.49$ & $-188.30\pm25.54$\\
\midrule
\multicolumn{5}{l}{\textit{GIBBON}}\\
Hartmann6 & $3.23\pm0.08$ & $3.23\pm0.08$ & $3.22\pm0.09$ & $3.25\pm0.07$\\
Ackley10 & $-5.70\pm0.24$ & $-4.90\pm1.26$ & $-4.14\pm0.59$ & $-4.56\pm0.51$\\
Rastrigin20 & $-167.43\pm36.19$ & $-177.06\pm38.56$ & $-179.78\pm15.84$ & $-177.18\pm8.75$\\
\midrule
\multicolumn{5}{l}{\textit{MES}}\\
Hartmann6 & $3.25\pm0.06$ & $3.25\pm0.07$ & $3.18\pm0.19$ & $3.27\pm0.06$\\
Ackley10 & $-6.22\pm0.64$ & $-2.26\pm0.56$ & $-2.34\pm0.28$ & $-2.45\pm0.64$\\
Rastrigin20 & $-151.96\pm17.22$ & $-175.44\pm16.83$ & $-173.19\pm10.20$ & $-173.45\pm20.88$\\
\bottomrule
\end{tabular}

\end{table}

\begin{table}[!htbp]
\centering
\footnotesize
\setlength{\tabcolsep}{3pt}
\caption{AF optimization time per BO iteration in seconds for the runs in Table~\ref{tab:matched_restart_bo}. Values are mean $\pm$ sample standard deviation of trial-wise mean times. Times include line-search work and final candidate scoring. These are recorded campaign times, without an equal wall-clock limit.}
\label{tab:matched_restart_time}
\begin{tabular}{lrrrr}
\toprule
Problem & BOING-Fisher & BOING-Identity & L-BFGS-B & Adam\\
\midrule
\multicolumn{5}{l}{\textit{LogEI}}\\
Hartmann6 & $0.046\pm0.024$ & $0.054\pm0.018$ & $2.18\pm1.12$ & $11.07\pm2.05$\\
Ackley10 & $0.042\pm0.006$ & $0.051\pm0.022$ & $5.41\pm2.56$ & $12.17\pm3.48$\\
Rastrigin20 & $0.070\pm0.036$ & $0.048\pm0.021$ & $5.26\pm2.08$ & $14.41\pm2.72$\\
\midrule
\multicolumn{5}{l}{\textit{GIBBON}}\\
Hartmann6 & $0.059\pm0.029$ & $0.064\pm0.034$ & $5.97\pm3.46$ & $8.44\pm1.77$\\
Ackley10 & $0.088\pm0.040$ & $0.080\pm0.038$ & $9.59\pm3.71$ & $19.27\pm3.61$\\
Rastrigin20 & $0.081\pm0.032$ & $0.077\pm0.036$ & $9.72\pm5.69$ & $14.49\pm2.47$\\
\midrule
\multicolumn{5}{l}{\textit{MES}}\\
Hartmann6 & $1.28\pm0.42$ & $1.24\pm0.35$ & $12.33\pm8.08$ & $5.83\pm1.62$\\
Ackley10 & $1.66\pm0.34$ & $1.32\pm0.35$ & $8.64\pm3.71$ & $17.30\pm3.19$\\
Rastrigin20 & $1.73\pm0.32$ & $1.62\pm0.08$ & $12.24\pm5.34$ & $17.64\pm2.57$\\
\bottomrule
\end{tabular}

\end{table}

\clearpage
Figures~\ref{fig:matched_restart_bo_curves} and~\ref{fig:matched_restart_af_curves} show the BO and AF-value trajectories of the runs in Tables~\ref{tab:matched_restart_bo}--\ref{tab:matched_restart_time}. Each method follows its own BO trajectory and updated posterior.

\end{document}